%% file: main.tex
\pdfoutput=1
\documentclass[10pt,letterpaper]{article}

\usepackage{arxiv/recast_arxiv}
\input{arxiv/preamble}

\title{ReCAST-WAM: Rethinking Conditioning and Supervision Targets \\ for Robust World-Action Modeling}
\shorttitle{ReCAST-WAM: Rethinking Conditioning and Supervision Targets for Robust World-Action Modeling}
\reportbadge{PREPRINT \textbullet\ TECHNICAL REPORT}

\author{%
    \textbf{Shubin Chen}$^{*}$,\quad
    \textbf{Zhiyuan Liu}$^{*}$,\quad
    \textbf{Zhihao Zhan},\quad
    \textbf{Jianhao Lai},\quad
    \textbf{Guangrun Wang}$^{\dagger}$%
}

\affiliations{%
    Sun Yat-sen University \\[2pt]
    \texttt{\{chenshb26, liuzhy273\}@mail2.sysu.edu.cn},\quad \texttt{wanggrun@gmail.com}%
}

\authornotes{%
    $^{*}$Equal contribution \qquad $^{\dagger}$Corresponding author%
}

\begin{document}

\maketitle

\input{arxiv/sec/0_abstract}

\begin{figure}[!htbp]
    \centering
    \includegraphics[width=0.96\linewidth]{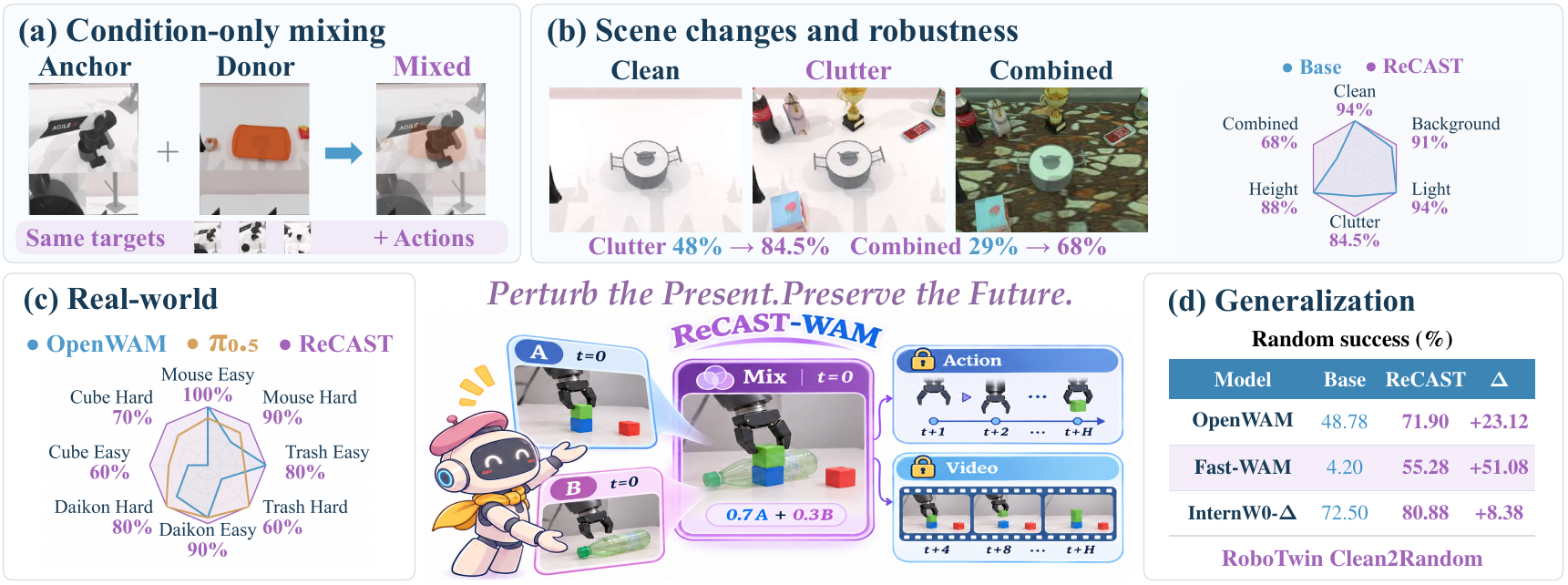}
    \caption{
        \textbf{ReCAST-WAM decouples perturbed visual conditioning from causal trajectory supervision.}
        \textbf{(a)} Condition-only mixing blends the current observation with an in-batch cross-scene donor before separate video-tokenizer encoding, keeping anchor future and action targets clean.
        \textbf{(b)} Scene-shift performance of OpenWAM and ReCAST-WAM under RoboTwin~2.0 background, lighting, clutter, and height shifts.
        \textbf{(c)} Real-world task completion rate across bimanual Dual-Piper and single-arm Franka under Easy and Hard settings.
        \textbf{(d)} Consistent Random-scene gains across three distinct WAM backbones (OpenWAM-$\alpha$, Fast-WAM, and InternW0-$\Delta$).
    }
    \label{fig:teaser}
\end{figure}

\input{arxiv/sec/1_intro}
\input{arxiv/sec/2_related}
\input{arxiv/sec/3_method}
\input{arxiv/sec/4_experiments}
\input{arxiv/sec/6_conclusion}

{\small
    \bibliographystyle{ieeenat_fullname}
    \bibliography{arxiv/main}
}

\input{arxiv/appendix}

\end{document}

%% file: arxiv/preamble.tex
\newcolumntype{Y}{>{\centering\arraybackslash}X}

%% file: arxiv/sec/0_abstract.tex
\begin{abstract}
    World-action models (WAMs) couple future world prediction with action generation to ground physical control, yet policies fine-tuned on clean demonstrations degrade sharply under visual scene shifts.
    Clean demonstrations contain few distractors, while spatially uniform video losses reconstruct static backgrounds alongside task-relevant motion.
    Online augmentation increases visual diversity without extra sensors or generative editors, but shared causal video tokenization entangles current conditioning with future supervision targets.
    Consequently, full-clip donor mixing injects action-irrelevant clutter into future targets, while single-pass initial-frame edits leak donor features into future latents through causal temporal convolutions.
    Addressing both failure modes requires asymmetric augmentation: future transitions must remain action-consistent even when conditioning observations vary in appearance.
    We introduce \textbf{ReCAST-WAM}, which applies clip-coherent appearance transforms to the anchor clip and mixes an in-batch cross-scene donor frame \emph{only} into the current observation.
    Separately encoding the mixed observation with the frozen video tokenizer eliminates temporal leakage ($0.00\%$ shift vs.\ up to $20.99\%$ under single-pass encoding) and keeps future video latents strictly donor-free.
    Theoretically, expected flow-matching loss over donor and weight draws fits clean anchor velocities while penalizing donor-induced variance.
    Across all 50 RoboTwin~2.0 tasks, ReCAST-WAM transfers directly across three distinct WAM backbones without architectural or inference changes, raising Random-scene success from 48.78\% to 71.90\% on OpenWAM-$\alpha$, from 4.20\% to 55.28\% on Fast-WAM, and from 72.50\% to 80.88\% on InternW0-$\Delta$.
    On InternW0-$\Delta$, it reaches 92.14\% Clean and 86.51\% Average success, surpassing comparably sized 4D, RGB-D, and teacher-aligned WAMs.
    Qualitative and region-stratified rollout audits confirm that ReCAST-WAM sharpens object-centric attention, filters randomized clutter out of predicted future frames, and improves dynamic robot-arm forecasting ($+4.75$\,dB PSNR).
    On physical bimanual Dual-Piper and single-arm Franka robots, ReCAST-WAM consistently outperforms OpenWAM and matches or surpasses $\pi_{0.5}$ under severe visual clutter, with negligible training overhead and zero test-time cost.
\end{abstract}

%% file: arxiv/sec/1_intro.tex
\section{Introduction}
\label{sec:intro}

World-action models (WAMs)~\cite{ye2026world,team2026e0,kim2026cosmos,10.1007/978-3-032-37553-7_18,guo2026unified,song2026learning,song2025physical} couple future world (typically video, as in this work) prediction with action generation to model how robot actions change the physical world.
Unlike vision-language-action (VLA) policies~\cite{kim2024openvla,pmlr-v305-black25a,rss2025_avisionlanguagea,zhan2026e0,liu2026one,song2026robotic,zhan2026stable,zhou2026tag,li2026vla} that map observations directly to controls, WAMs~\cite{zhu2025uwm,li2025uva,wang2026openwam,yuan2026fast} encode demonstration clips into latent trajectories where predicted world states guide action generation.
However, costly teleoperation restricts demonstrations to nominal workspaces~\cite{khazatsky2024droid,zhuang2025robosaga}, whereas deployment introduces unfamiliar clutter, surface textures, and lighting~\cite{xie2024decomposing,chen2026radar} (\cref{fig:teaser}b).
Under scene randomization across the 50-task RoboTwin~2.0 benchmark~\cite{chen2026robotwin}, clean-finetuned OpenWAM-$\alpha$~\cite{wang2026openwam} loses nearly half of its success rate and Fast-WAM~\cite{yuan2026fast} fails almost completely (\cref{tab:robotwin-main}).

Although WAMs model visual dynamics~\cite{wu2024unleashing,ye2026world}, future-frame prediction alone does not ensure scene-invariant control.
First, standard demonstrations are recorded in fixed setups with static backgrounds and few external distractors~\cite{khazatsky2024droid,chen2023genaug,yuan2025roboengine}.
Second, spatially uniform video losses force WAMs to reconstruct background surfaces and non-target objects alongside task motion~\cite{lyu2026dido,yuan2026dreamwam}.
Together, narrow scene coverage and full-scene reconstruction entangle action representations with spurious background cues~\cite{xie2024decomposing,zhuang2025robosaga,xin2026prismwam}.
Under unseen scene variations at deployment, this spurious reliance diverts cross-modal attention away from manipulated objects~\cite{zou2026pica}.
Task-irrelevant tokens then dominate visual grounding, causing future video rollouts to copy static clutter forward and triggering execution failures (\cref{fig:attention-paired,fig:main-future-hammer}).

To mitigate appearance sensitivity, recent WAMs introduce region-level supervision~\cite{lyu2026dido}, geometric targets~\cite{yuan2026dreamwam,xin2026prismwam,yang20264d}, or EMA-teacher feature alignment~\cite{zou2026pica}, which require auxiliary annotations, depth streams, or teacher models.
At the data level, offline scene editing relies on external generators or 3D rendering~\cite{yu2023rosie,yang2025robosplat,wang2023sparsenerf,chen2026style4d}, whereas online augmentation~\cite{laskin2020reinforcement,yarats2021image} operates directly on training images.
In single-step behavior cloning, online image blending~\cite{inoue2018data,zhuang2025robosaga} perturbs observations freely because visual inputs are separated from action labels.
However, WAMs break input--target separation through \emph{dual-role entanglement}, as each clip supplies both current conditioning and future targets via a shared causal tokenizer and joint denoiser.
Full-clip donor mixing injects action-irrelevant clutter into future targets, biasing velocity supervision toward donor content.
During joint attention, donor-corrupted future video tokens further couple action denoising to cross-scene distractors, even when action labels remain unchanged.
Perturbing only the initial RGB frame in a single causal video variational autoencoder (VAE) pass likewise leaks donor features into subsequent target latents via temporal convolutions---an effect we measure directly at up to $20.99\%$ relative $L_2$ shift on real RoboTwin clips (\cref{tab:vae-leakage}).

Addressing dual-role entanglement relies on a causal asymmetry in physical control: future states must remain consistent with robot actions, whereas the current observation tolerates synthetic appearance shifts and distractors.
Accordingly, \textbf{ReCAST-WAM} combines clip-coherent appearance transforms with separately encoded, condition-only in-batch mixing (\cref{fig:teaser}a).
Specifically, uniform photometric transforms, mild crops, and small rotations across the anchor clip vary illumination and framing while preserving short-horizon motion~\cite{cubuk2020randaugment}.
To diversify clutter and textures, ReCAST-WAM blends an in-batch donor frame only into the current observation, leaving instructions, proprioception, actions, and future frames unchanged~\cite{inoue2018data}.
Encoding the mixed current frame via an isolated frozen-VAE pass prevents temporal convolutions from leaking donor features into future target latents.
Theoretically (\cref{prop:variance-leakage}), donor-free flow matching aligns mean predictions with clean anchor velocities while penalizing variance across donor and weight samples.
In contrast, target contamination shifts mean velocity supervision and couples noisy future tokens to donor variations, favoring donor tracking over clutter invariance.

ReCAST-WAM modifies only how training frames enter the frozen tokenizer while preserving the model architecture, parameter count, loss functions, and inference latency (adding only $+3.8\%$--$4.2\%$ training wall-clock time and zero peak VRAM or test-time overhead).
Across all 50 RoboTwin~2.0 tasks, ReCAST-WAM consistently elevates three distinct WAM backbones (\cref{fig:teaser}d, \cref{tab:robotwin-main,fig:leaderboard}): it recovers most of the Random-scene degradation on OpenWAM-$\alpha$ ($48.78\% \to 71.90\%$), boosts Fast-WAM from near-zero failure to $55.28\%$ Random and $79.84\%$ Clean success, and lifts InternW0-$\Delta$~\cite{miao2026internw0} to $92.14\%$ Clean, $80.88\%$ Random, and $86.51\%$ Average success---outperforming published 4D, RGB-D, and teacher-aligned WAMs~\cite{yang20264d,xin2026prismwam,zou2026pica}.
Ablations identify tabletop clutter as the main bottleneck, directly quantify and ablate causal-VAE temporal leakage and mixing-weight distributions, and confirm that donor-free targets outperform full-clip mixing across WAMs with or without test-time video generation.
Matched-state attention audits and randomized-scene future-video rollouts show that ReCAST-WAM localizes cross-modal attention onto manipulated objects and actively strips background clutter out of predicted video frames while sharpening moving robot-arm trajectories.
On bimanual Dual-Piper and single-arm Franka robots (\cref{fig:teaser}c), ReCAST-WAM outperforms OpenWAM and matches or exceeds $\pi_{0.5}$~\cite{pmlr-v305-black25a} across all cluttered Hard settings.

In summary, our main contributions are threefold:
\begin{itemize}
    \item \textbf{Causal Condition--Target Decoupling (\cref{sec:method}).}
          ReCAST-WAM combines clip-coherent appearance transforms with separately encoded condition-only mixing to eliminate causal-VAE temporal leakage and keep future targets and joint-attention tokens donor-free, with zero architectural or inference changes.
    \item \textbf{Cross-Backbone Validation and Mechanism Attribution (\cref{sec:simulation,sec:ablations}).}
          Across OpenWAM-$\alpha$, Fast-WAM, and InternW0-$\Delta$ on all 50 RoboTwin~2.0 tasks, we demonstrate substantial leaderboard gains, directly measure causal-VAE leakage, and attribute visual robustness to scene clutter exposure, condition-only RGB mixing, and donor-free supervision.
    \item \textbf{Visual Grounding, De-Cluttered Rollouts, and Physical Evaluation (\cref{sec:physical,sec:vis-rollouts}).}
          Full-network attention audits and region-stratified future-video rollouts connect robustness gains to object-centric focus and clutter filtering, while real-world deployments on Piper and Franka robots confirm reliable manipulation under severe visual distractions.
\end{itemize}

%% file: arxiv/sec/2_related.tex
\section{Related Work}

\paragraph{World-Action Models and Predictive Supervision.}
Early video policies recover actions from visual plans via inverse dynamics~\cite{du2023learning}, whereas world-action models (WAMs) jointly predict future observations and actions~\cite{wu2024unleashing,ye2026world,kim2026cosmos}.
To couple both streams, Unified World Models~\cite{zhu2025uwm} pair video and action diffusion under independent timesteps, while PatchWAM~\cite{wang2026action} embeds actions as visual patch tokens.
Scaling this joint design, X-WAM~\cite{guo2026unified} denoises multi-view RGB-D and actions asynchronously, and GigaBrain-0.7~\cite{team2026gigabrain} coordinates vision-language planning, world-value prediction, and control in a three-system design.
While OpenWAM~\cite{wang2026openwam} modularizes visual tokenizers for joint cross-expert flow matching and InternW0-$\Delta$~\cite{miao2026internw0} combines future-delta video prediction with a frozen VLM stream, Unified Video Action~\cite{li2025uva} uses separate diffusion heads and Fast-WAM~\cite{yuan2026fast} retains video co-training for video-free inference.
ReCAST-WAM operates at the training tokenizer input across joint-denoising, future-delta, and video-free regimes while preserving native architectures and test-time latency.

\paragraph{Mitigating Appearance Sensitivity in WAMs.}
Clean-finetuned WAMs~\cite{chen2026robotwin} degrade sharply under scene shifts because demonstrations lack foreign clutter and uniform video losses reconstruct static backgrounds alongside task motion~\cite{zou2026pica}.
To curb this background focus, DIDO~\cite{lyu2026dido} supervises bounding-box tokens over the gripper, manipulated object, and their interaction.
Other works add structured targets, as DreamWAM~\cite{yuan2026dreamwam} supervises training-only motion, geometry, and semantics while 4D-WAM~\cite{yang20264d} aligns features with 3D trajectory fields.
In latent space, PrismWAM~\cite{xin2026prismwam} separates RGB context from depth dynamics, and PICA-WAM~\cite{zou2026pica} aligns clean and perturbed action features via an EMA teacher.
ReCAST-WAM instead operates strictly within RGB trajectory tokenization, where separate VAE encoding decouples perturbed conditioning from donor-free targets without depth, box labels, or teachers.

\paragraph{Data Augmentation in Robotic Manipulation.}
Offline pipelines diversify demonstrations via text- or depth-guided generative editing and background synthesis~\cite{yu2023rosie,chen2023genaug,yuan2025roboengine}, or transfer embodiments through appearance synthesis~\cite{chen2024roviaug} and simulated robot compositing~\cite{ji2026oxeauge}.
Beyond image editing, trajectory synthesis produces rollouts via simulation retargeting~\cite{mandlekar2023mimicgen,jiang2025dexmimicgen}, 3D point-cloud or Gaussian splatting edits~\cite{xue2025demogen,yang2025robosplat}, and action-labeled world models~\cite{jang2025dreamgen}.
Whereas these offline approaches require external generators, simulators, or 3D assets, online methods perturb views directly via pixel-control regularizers RAD~\cite{laskin2020reinforcement} and DrQ~\cite{yarats2021image} or shared-magnitude RandAugment~\cite{cubuk2020randaugment}.
For cross-sample composition, mixup~\cite{zhang2018mixup} interpolates inputs and labels, CutMix~\cite{Yun_2019_ICCV} pastes patches with area-weighted labels, and SamplePairing~\cite{inoue2018data} blends image pairs while retaining the anchor target.
RoboSaGA~\cite{zhuang2025robosaga} extends anchor-target blending to behavior cloning via saliency-guided external-image mixing, as single-step policies already separate visual inputs from action labels.
WAMs instead entangle conditioning and future targets in one causally tokenized clip, so naive donor mixing corrupts future supervision.
ReCAST-WAM resolves this entanglement on in-batch RGB clips via clip-coherent transforms and decoupled condition-only encoding, without saliency passes or external image pools.

%% file: arxiv/sec/3_method.tex
\section{Method}
\label{sec:method}

\begin{figure}[!htbp]
    \centering
    \includegraphics[width=0.96\linewidth]{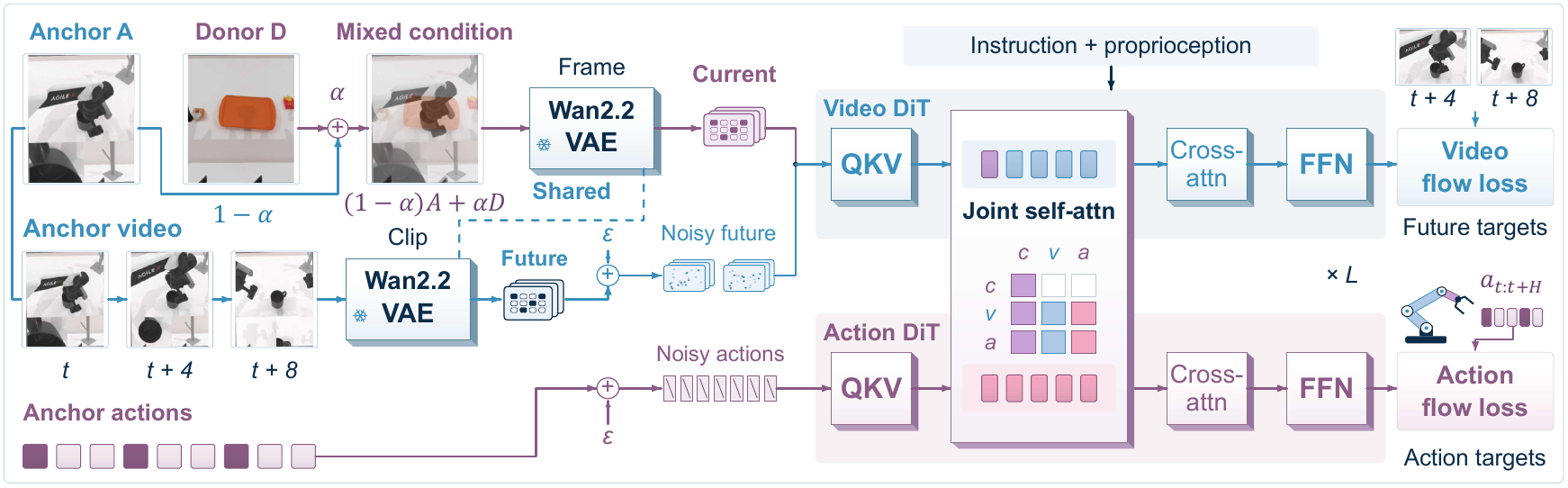}
    \caption{
        \textbf{Overview of ReCAST-WAM.}
        Clip-coherent transforms diversify appearance across the anchor clip, while cross-scene donor mixing perturbs \emph{only} the current observation ($A, D$: anchor and donor views, $H$: action chunk horizon).
        Separate frozen-VAE passes prevent first-frame donor edits from leaking into future latent targets and pair cluttered conditions with donor-free trajectory supervision.
    }
    \label{fig:method}
\end{figure}

Given multi-view RGB clips, proprioception, and language instructions, ReCAST-WAM trains a world-action policy to predict donor-free future trajectories and action chunks from perturbed current observations (\cref{fig:method}).
To preserve short-horizon causality, clip-coherent transforms act across the full clip, whereas cross-scene donor mixing perturbs only the current observation in a separate frozen-VAE pass.
We formulate the method on OpenWAM~\cite{wang2026openwam}, and it applies identically to Fast-WAM~\cite{yuan2026fast} and InternW0-$\Delta$~\cite{miao2026internw0} under their native co-training objectives.

\subsection{Problem Setup and Dual-Role Entanglement}

Following OpenWAM~\cite{wang2026openwam}, we represent each demonstration window $i$ with proprioception $p_i \in \mathbb{R}^{d_a}$ and language instruction $\ell_i$ as:
\begin{equation}
    \mathcal{D}_i = (X_i, U_i, p_i, \ell_i), \qquad
    X_i = (x_{i,0}, \ldots, x_{i,T-1}) \in \mathbb{R}^{T\times 3\times H_{\mathrm{img}}\times W_{\mathrm{img}}}.
    \label{eq:recast-example}
\end{equation}
Each frame $x_{i,t}$ tiles $V=3$ camera views onto an $H_{\mathrm{img}}\times W_{\mathrm{img}}$ RGB image across $T=9$ subsampled frames.
The action chunk $U_i \in \mathbb{R}^{H\times d_a}$ spans $H=32$ control steps with $d_a=14$ bimanual or $d_a=8$ single-arm DoF.

Within each window in \cref{eq:recast-example}, $X_i$ serves two coupled roles: $x_{i,0}$ conditions current perception, whereas future frames $x_{i,1:T-1} = (x_{i,1},\ldots,x_{i,T-1})$ supervise visual dynamics.
In clean demonstrations, layouts stay static across $X_i$ without foreign distractors, so uniform video losses reconstruct nominal appearance alongside object motion.
Blending cross-scene donors across the full clip $X_i$ breaks this static shortcut, yet injects unactuated clutter unrelated to $U_i$ into future targets $x_{i,1:T-1}$.
Such target corruption forces video losses to reconstruct donor content, biases velocity targets, and couples action generation to donor-tainted future tokens during joint attention.

\subsection{Causal Decoupling of Appearance Perturbations}

\paragraph{Clip-Coherent Appearance Transforms.}
Ambient lighting, color tone, and camera framing remain nearly constant over a short manipulation horizon.
We therefore apply clip-coherent transforms $\bar{X}_i = \mathcal{T}_{\omega_i}(X_i) = (\bar{x}_{i,0},\ldots,\bar{x}_{i,T-1})$ with shared parameters $\omega_i$ across all anchor frames to preserve action-consistent motion.
The operator $\mathcal{T}_{\omega_i}$ combines color jitter, ClipAug (gamma, exposure, sensor noise, $[0.95,1.0]$ crop, and $\pm 3^\circ$ rotation), and photometric RandAugment (\cref{sec:ablations}, \cref{sec:supp-appearance}).

\paragraph{Anchor-Dominant Condition-Only Mixing.}
Clip-wide photometric transforms still introduce no foreign objects or tabletop layouts.
Within each shuffled multi-task microbatch ($B>1$), we therefore blend \emph{only} the conditioning frame $\bar{x}_{i,0}$ of sample $i\in\{0,\ldots,B-1\}$ with a pre-mix donor frame via bounded convex interpolation~\cite{inoue2018data,zhang2018mixup}:
\begin{equation}
    d(i) = (i-1)\bmod B, \qquad
    \alpha_i \sim \mathcal{U}(0,0.4), \qquad
    \widetilde{x}_{i,0} = (1-\alpha_i)\bar{x}_{i,0} + \alpha_i\bar{x}_{d(i),0}.
    \label{eq:mix}
\end{equation}
From donor $d(i)$, objects, containers, and layouts act as out-of-context foreground distractors relative to $\ell_i$.
Bounding $\alpha_i \le 0.4$ keeps the anchor view dominant ($1-\alpha_i \ge 0.6$), so anchored $p_i$ and $\ell_i$ disambiguate the active arm and target object from fainter donor overlays.
Future frames $\bar{x}_{i,1:T-1}$ and actions $U_i$ stay unmixed, and episode-tail padded current frames bypass mixing (\cref{sec:supp-protocol}).
Convex RGB blending scales anchor cues uniformly across spatial frequencies and channels without smoothing, masking, or grayscale projection.

\subsection{Decoupled Encoding}

Restricting donor mixing (\cref{eq:mix}) to $\widetilde{x}_{i,0}$ in pixel space still leaks donor features when a causal spatiotemporal tokenizer encodes the clip.
In OpenWAM, a frozen 3D causal VAE compresses $T=9$ frames into three temporal latents through causal convolutions whose receptive fields cross frame boundaries.
Feeding $(\widetilde{x}_{i,0}, \bar{x}_{i,1:T-1})$ into one clip pass creates an artificial frame-$0\to 1$ disappearance transient and propagates frame-$0$ donor features into future latent targets.

We eliminate temporal leakage by encoding the unmixed anchor clip and mixed current frame in separate passes of the shared frozen VAE:
\begin{equation}
    Z_i^{+} = \mathcal{S}_{+}\!\left(E_{\mathrm{video}}(\bar{X}_i)\right), \qquad
    \widetilde{c}_i = E_{\mathrm{current}}(\widetilde{x}_{i,0}).
    \label{eq:encode}
\end{equation}
Here, $E_{\mathrm{video}}$ and $E_{\mathrm{current}}$ denote clip and single-frame VAE passes, adding only one frozen single-frame pass under \texttt{no\_grad()} during training (PyTorch-style pseudocode in \cref{fig:supp-pseudocode}).
The operator $\mathcal{S}_{+}$ removes the initial latent to retain future targets $Z_i^{+}$, while $\widetilde{c}_i$ provides the mixed conditioning latent across OpenWAM, Fast-WAM, and InternW0-$\Delta$.
Varying the donor sample $(\bar{x}_{d(i),0}, \alpha_i)$ perturbs $\widetilde{c}_i$ while keeping $Z_i^{+}$ strictly invariant, and test-time inference uses the same single-frame encoder $E_{\mathrm{current}}$.

\subsection{Flow Matching and Perturbation Variance}

For OpenWAM, let $q_i^a = \phi_a(U_i)$ denote normalized actions ($\phi_a$: normalizer) and $q_i^v = Z_i^{+}$ future video latents, conditioned on $h_i = (\widetilde{c}_i, p_i, \ell_i)$ from \cref{eq:encode}.
For each stream $s\in\{a,v\}$, conditional flow matching~\cite{lipman2023flow,wang2026openwam} samples timestep $\tau_s\in[0,1]$ and Gaussian noise $\varepsilon_i^s\sim\mathcal{N}(0,I)$ to form noisy states $q^s_{i,\tau_s} = (1-\tau_s)q_i^s + \tau_s\varepsilon_i^s$.
A diffusion transformer (DiT~\cite{peebles2023scalable}, parameters $\theta$) with joint attention then predicts stream velocity $\widehat{v}_i^s = v_\theta^s(q_{i,\tau_a}^a, q_{i,\tau_v}^v, \tau_a, \tau_v, h_i)$ toward target velocity $v_i^{s,\star} = \varepsilon_i^s - q_i^s$:
\begin{equation}
    \mathcal{L} = \mathbb{E}\!\left[\sum_{s\in\{a,v\}} w_s(\tau_s)\left\|\widehat{v}_i^s-v_i^{s,\star}\right\|^2 \right],
    \label{eq:recast-loss}
\end{equation}
where $w_s(\tau_s)>0$ weights each timestep and $\mathbb{E}$ averages over $(i, \omega_i, d(i), \alpha_i, \tau_s, \varepsilon_i^s)$.
We analyze \cref{eq:recast-loss} via mean--variance decomposition~\cite{dao2019kernel}.

\begin{propbox}{Variance and Target Leakage}\label{prop:variance-leakage}%
Fix $\theta$, the anchor window $i$, timesteps, and Gaussian noise in \cref{eq:recast-loss}, and let only the donor draw $\eta=(\bar{x}_{d(i),0},\alpha_i)$ vary (suppressing index $i$ below).
For stream $s\in\{a,v\}$ (further suppressing $s$), an additive latent target shift $\xi(\eta)$ yields contaminated target $\widetilde{q}(\eta)=q+\xi(\eta)$, shifting the noisy state to $\widetilde{q}_\tau = q_\tau + (1-\tau)\xi(\eta)$ and target velocity to $v^\star-\xi(\eta)$.
With prediction $\widehat{v}(\eta)$ conditioned on $\widetilde{c}(\eta)$, $\mu_{\widehat{v}}=\mathbb{E}_\eta[\widehat{v}]$, and $\mu_\xi=\mathbb{E}_\eta[\xi]$,
\begin{equation}
    \mathbb{E}_\eta\big\|\widehat{v}-(v^\star-\xi)\big\|^2
    = \big\|\mu_{\widehat{v}}-(v^\star-\mu_\xi)\big\|^2
    + \mathbb{E}_\eta\big\|(\widehat{v}-\mu_{\widehat{v}})+(\xi-\mu_\xi)\big\|^2.
    \label{eq:variance-leakage}
\end{equation}
\emph{Proof and extensions in \cref{sec:supp-variance}.}
\end{propbox}

While action targets remain anchored ($\xi\equiv 0$ for $s=a$), full-clip mixing or single-pass VAE leakage contaminates future video latents ($\xi(\eta)\neq 0$ for $s=v$).
Under squared error, corrupted targets preserve the clean optimum only when target shifts have zero conditional mean given network inputs~\cite{lehtinen2018noise2noise}.
Here, convex blending ($\mathbb{E}_\eta[\alpha]>0$) biases the mean video target to $v^\star-\mu_\xi$ in \cref{eq:variance-leakage}, whereas shared $\eta$ across $\widetilde{c}(\eta)$, $\widetilde{q}_{\tau_v}^v(\eta)$, and $-\xi(\eta)$ rewards $\widehat{v}-\mu_{\widehat{v}}$ for tracking donor clutter $-(\xi-\mu_\xi)$.
During joint attention, donor-shifted video tokens $\widetilde{q}_{\tau_v}^v(\eta)$ further propagate into action denoising.
In contrast, separate encoding in ReCAST-WAM enforces $\xi\equiv 0$ across both streams and keeps joint-attention tokens donor-free, fitting clean anchor velocities $v^\star$ while penalizing donor-induced prediction variance $\mathbb{E}_\eta\|\widehat{v}-\mu_{\widehat{v}}\|^2$.

Both condition-only mixing and the extra single-frame VAE pass occur strictly during training.
At deployment, OpenWAM, Fast-WAM, and InternW0-$\Delta$ retain their native architectures, loss weights, and inference samplers with zero added parameters or test-time latency.

%% file: arxiv/sec/4_experiments.tex
\section{Experiments}
\label{sec:exp}

\subsection{Experimental Setup}

\paragraph{Training and Deployment.}
We evaluate ReCAST-WAM across three pretrained WAM backbones on clean demonstrations from RoboTwin~2.0~\cite{chen2026robotwin} (50 clean episodes per task across 50 tasks, 2,500 demonstrations total) with global batch size 256.
Within each backbone, all compared variants share identical initialization, action normalization, and optimization schedules (\cref{sec:supp-protocol}).
\emph{OpenWAM-$\alpha$}~\cite{wang2026openwam} runs 5-epoch full-parameter BF16 fine-tuning with DeepSpeed ZeRO-2 and applies joint video--action denoising during both training and inference.
\emph{Fast-WAM}~\cite{yuan2026fast} runs 5-epoch fine-tuning from its native checkpoint under 14-DoF joint-space control and ZeRO-1 sharding, combining video co-supervision during training with action-only denoising at inference.
\emph{InternW0-$\Delta$}~\cite{miao2026internw0} matches its official 10-epoch schedule (21,480 updates) on the same 2,500 clean demonstrations with its native future-delta prediction and frozen \texttt{RynnBrain1.1-2B} VLM stream, where ReCAST-WAM replaces only the single-frame current video-condition latent via a separate frozen-VAE pass while keeping historical memory frames, VLM features, and all supervision targets unmixed (\cref{sec:supp-protocol}).
In simulation, all models perform 10 denoising steps to predict a 32-step action chunk, executing the first 24 steps on OpenWAM-$\alpha$ and Fast-WAM and the first 10 steps on InternW0-$\Delta$ per its official protocol.

\paragraph{Evaluation Protocol.}
We evaluate all 50 RoboTwin~2.0 tasks in both \emph{Clean} and \emph{Random} modes and report unweighted mean success rates (\%).
Each mode runs 100 episodes per task on OpenWAM-$\alpha$ and InternW0-$\Delta$ (10,000 rollouts per model) and 50 episodes per task on Fast-WAM.
The Clean mode varies object poses, whereas the Random mode perturbs backgrounds, lighting, tabletop clutter, and table height simultaneously.

\subsection{Simulation Benchmark, Cross-Backbone Transfer, and Factor Attribution}
\label{sec:simulation}

\input{arxiv/data/table_robotwin_main}

\begin{figure}[!htbp]
    \centering
    \includegraphics[width=0.98\linewidth]{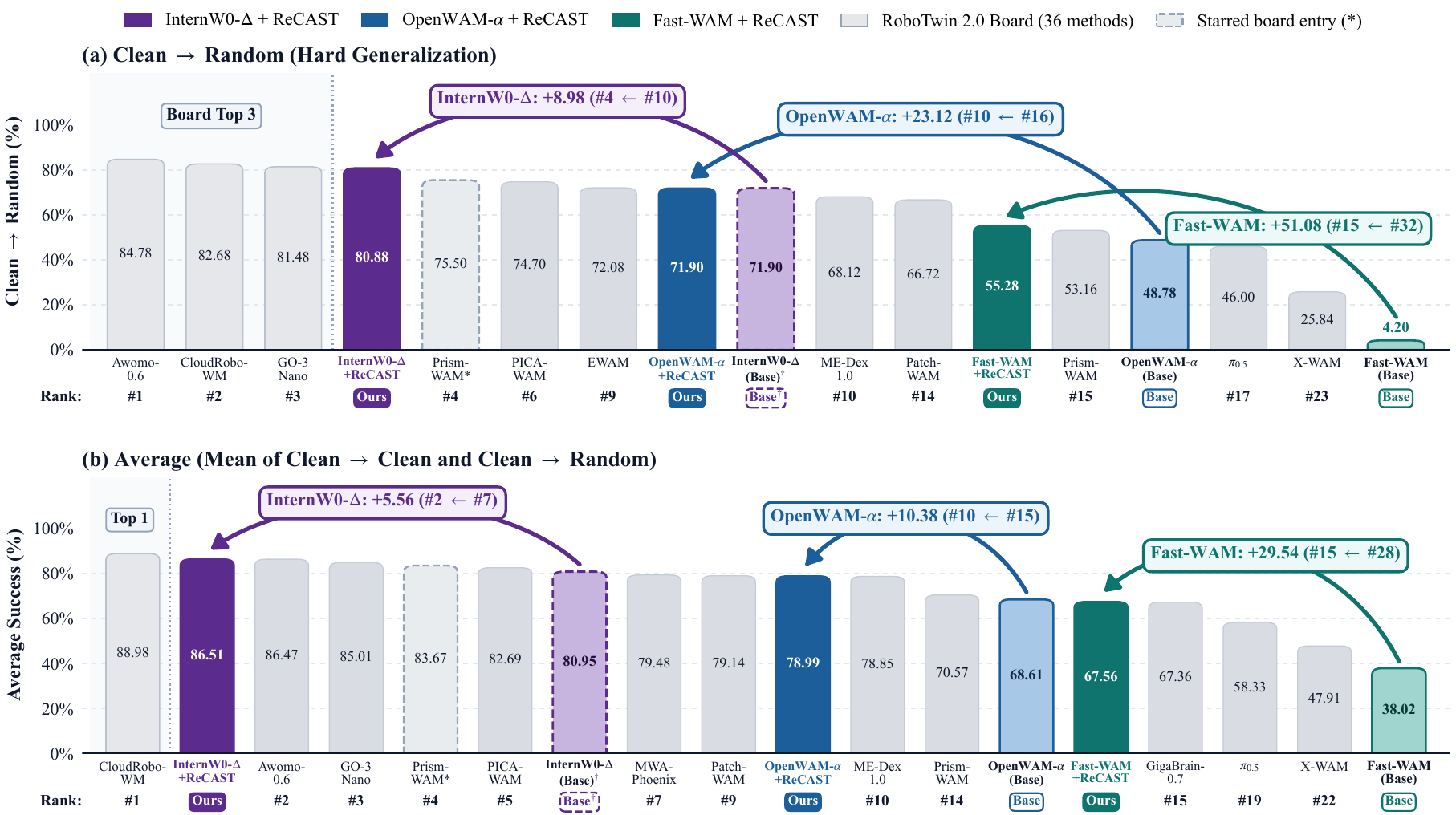}
    \caption{\textbf{Cross-backbone RoboTwin~2.0 leaderboard jumps under clean-only training} (50 clean demos/task, 50 tasks).
        Fast-WAM, OpenWAM-$\alpha$, and InternW0-$\Delta$ before (\texttt{Base}) and after ReCAST-WAM (\texttt{Ours}, implied rank jumps shown on arcs) are placed on the 36-method RoboTwin~2.0 Leaderboard~\cite{chen2026robotwin,chen2026xpolicylab,robotwin2026leaderboard}, with InternW0-$\Delta$ (\texttt{Base}$^{\dagger}$) and gray entries (including PICA-WAM) as published~\cite{miao2026internw0,zou2026pica,chen2026xpolicylab} and the other two \texttt{Base} entries reproduced locally.
        The dashed $^{*}$ entry marks \texttt{PrismWAM}$^{*}$ (15B backbone with extra video-only pretraining for a depth VAE).
        Corresponding to \cref{tab:robotwin-main}, InternW0-$\Delta$+ReCAST-WAM reaches implied ranks \#4 (Clean$\to$Random) and \#2 (Average).}
    \label{fig:leaderboard}
\end{figure}

\paragraph{Cross-Backbone Robustness and Leaderboard Gains.}
Across all 50 RoboTwin~2.0 tasks, ReCAST-WAM narrows the clean-to-random gap substantially across all three backbones without modifying their architectures (\cref{tab:robotwin-main,fig:leaderboard}).
On OpenWAM-$\alpha$, random-scene success climbs from 48.78\% to 71.90\% ($+23.12\%$), improving on 43 of 50 tasks, while the final photometric stage trades slight clean-scene accuracy for peak randomized robustness (\cref{sec:ablations}).
On Fast-WAM, random-scene success improves on all 50 tasks (from 4.20\% to 55.28\%, $+51.08\%$) and clean-scene success also rises markedly to 79.84\%, surpassing its officially reported 77.76\%.
This clean-scene gain reflects regularization of the baseline: because Fast-WAM omits native color jitter, 5-epoch fine-tuning overfits nominal task layouts until conditioning perturbations regularize unseen clean placements.

Extending to the stronger \emph{InternW0-$\Delta$} initialization, evaluating the official released RoboTwin checkpoint under the exact same local 100-episode protocol reproduces its published performance closely (90.18\% Clean, 72.50\% Random, and 81.34\% Average vs.\ published 90.00\% / 71.90\% / 80.95\%).
Relative to this matched local baseline, ReCAST-WAM improves \emph{both} Clean and Random success, climbing to \textbf{92.14\%} Clean ($+1.96\%$, 22/11/17), \textbf{80.88\%} Random ($+8.38\%$, winning on 38 of 50 tasks; 38/8/4, paired $t_{49}=5.71$, $p=6.4{\times}10^{-7}$), and \textbf{86.51\%} Average ($+5.17\%$; $+2.14\%$ Clean / $+8.98\%$ Random / $+5.56\%$ Average over published figures), elevating the backbone across the 36-method leaderboard (\cref{fig:leaderboard}).
Across \cref{tab:robotwin-main}, RGB-only ReCAST-WAM$^{\ddagger}$ on OpenWAM-$\alpha$ already surpasses GigaBrain-0.7~\cite{team2026gigabrain}, PatchWAM~\cite{wang2026action}, RGB-D PrismWAM-6B~\cite{xin2026prismwam}, 4D-WAM~\cite{yang20264d}, and X-WAM~\cite{guo2026unified} in random scenes and matches unaugmented InternW0-$\Delta$ pretrained on 23K hours of data.
Comparing directly against PICA-WAM~\cite{zou2026pica} (which uses an EMA teacher and feature-alignment head) across two shared initializations highlights ReCAST-WAM's strong clutter generalization: on Fast-WAM, ReCAST-WAM$^{\dagger}$ outperforms PICA-WAM$^{\dagger}$ by $+15.68\%$ Random ($55.28\%$ vs.\ $39.60\%$) and $+3.76\%$ Average; on InternW0-$\Delta$ under matched 5.50M sample exposure ($21{,}480{\times}256 = 5{,}370{\times}1{,}024$), ReCAST-WAM$^{\S}$ surpasses PICA-WAM$^{*\S}$ across every metric ($+1.46\%$ Clean, $+6.18\%$ Random, and $+3.82\%$ Average) without teacher networks or auxiliary alignment heads.

\input{arxiv/data/factor_results}

\paragraph{Scene-Factor Attribution.}
Because RoboTwin's random mode perturbs several scene factors simultaneously, we isolate each factor across ten tasks on OpenWAM-$\alpha$ (\cref{tab:factors}, 2,400 rollouts; strictly seed-matched pairs and per-task breakdowns in \cref{sec:supp-factors}).
Native color jitter and multi-view geometry sustain baseline success under lighting (93.50\%) and table-height (87.50\%) shifts, whereas failures concentrate under altered backgrounds (80.00\%), tabletop clutter (48.00\%), and combined shifts (29.00\%).
Unfamiliar foreground objects thus form the primary bottleneck in randomized scenes.
ReCAST-WAM closes the background gap ($+11.00\%$) and concentrates its largest gains on tabletop clutter ($+36.50\%$) and combined shifts ($+39.00\%$) by superposing cross-task objects and surface textures onto the conditioning view.

\subsection{Real-World Evaluation}
\label{sec:physical}

\begin{figure}[!htbp]
    \centering
    \includegraphics[width=0.96\linewidth]{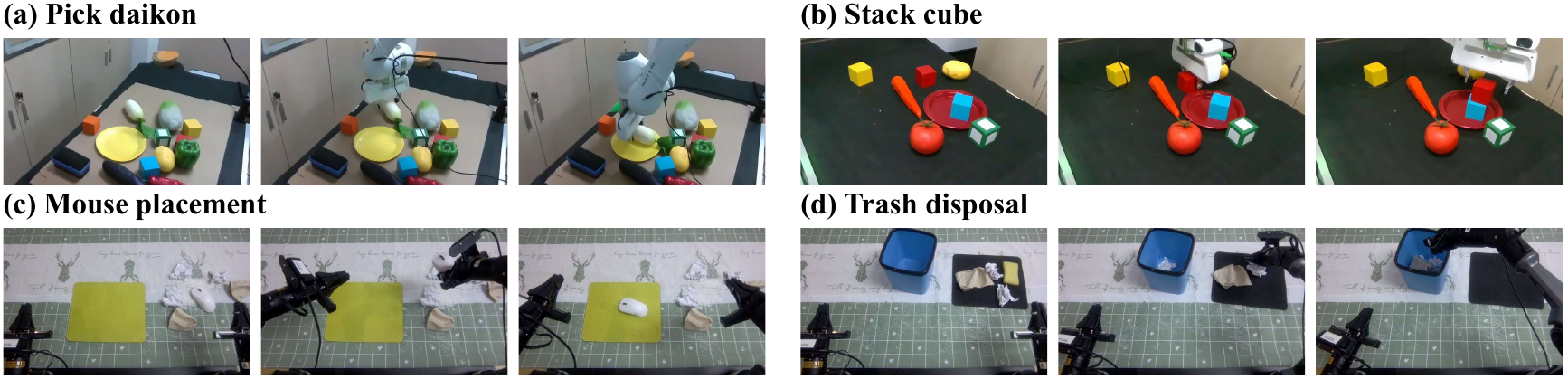}
    \caption{\textbf{Physical manipulation amid clutter and appearance shifts.}
        \textbf{(a,b)} Franka daikon picking and cube stacking amid distractors.
        \textbf{(c,d)} Bimanual Piper mouse placement amid crumpled paper and trash disposal with a swapped bin and mat (hard rollouts, left to right). Additional full trajectories for all methods appear in \cref{sec:supp-rollout-comparisons}.}
    \label{fig:realworld}
\end{figure}

To test physical transfer, we co-train multi-task OpenWAM and ReCAST-WAM policies per platform under identical initialization, demonstrations, and training budgets, which supplies diverse in-batch donors (\cref{sec:supp-physical-attn}).
We evaluate both alongside $\pi_{0.5}$~\cite{pmlr-v305-black25a} on bimanual Dual-Piper (14 DoF) and single-arm Franka (8 DoF) across four tasks with matched layouts and three-view RGB inputs (\cref{tab:physical,fig:realworld}).
Tasks span Easy nominal scenes and Hard settings with unseen distractors, swapped containers, and altered surfaces; policies execute 16 of 32 predicted steps per cycle.
In Easy scenes, ReCAST-WAM matches or exceeds both baselines across all tasks and improves on precision-sensitive Franka \emph{stack cube} (\cref{tab:physical}).
Under Hard clutter and surface changes, OpenWAM drops sharply across Piper tasks and fails all ten trials on Franka \emph{stack cube}.
ReCAST-WAM instead sustains high completion rates on both embodiments, outperforming OpenWAM across all tasks and matching or exceeding $\pi_{0.5}$ across all four Hard settings.

\input{arxiv/data/physical_results}

\begin{figure}[!htbp]
    \centering
    \includegraphics[width=0.88\linewidth]{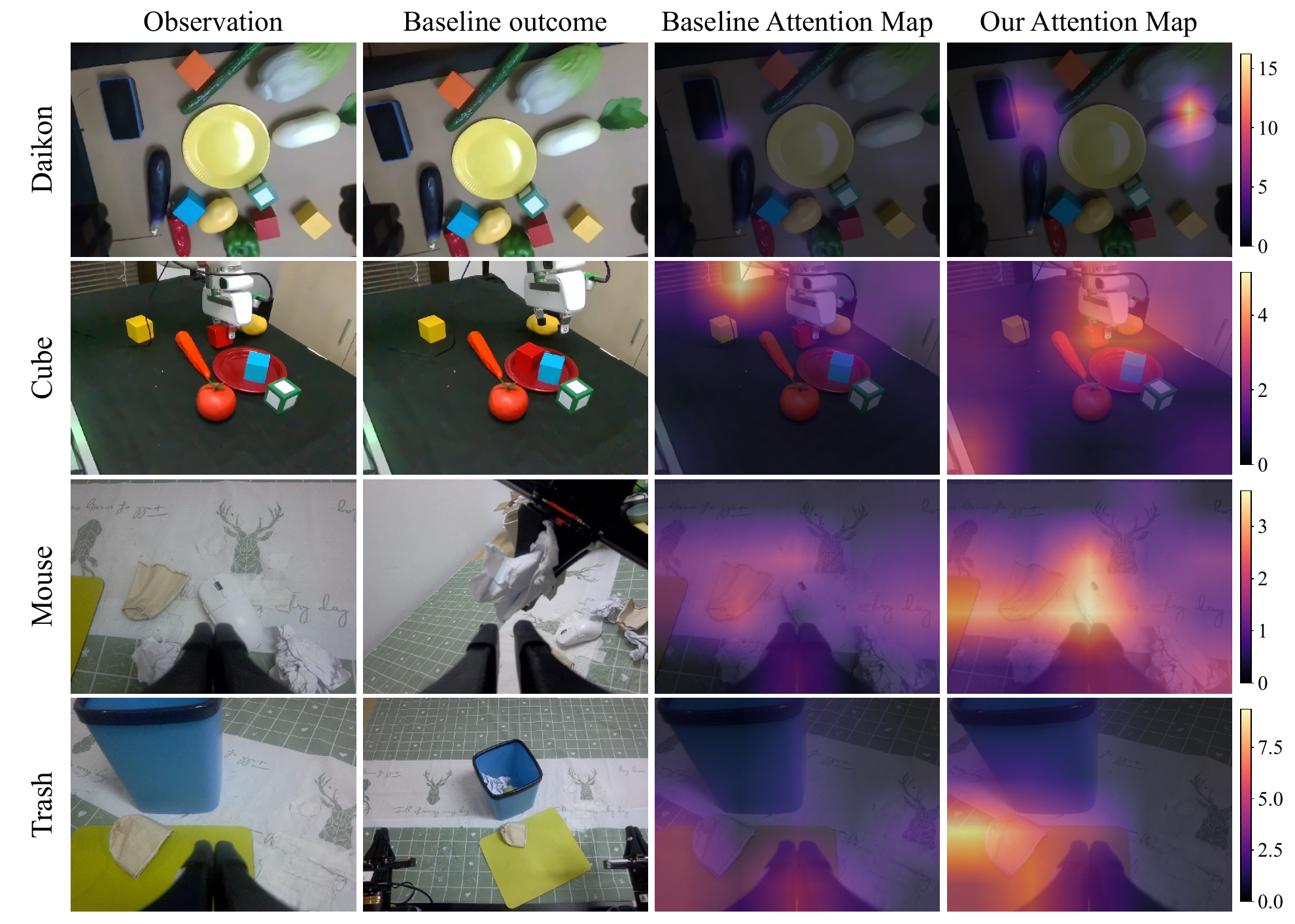}
    \caption{\textbf{Attention patterns on hard real-robot tasks.}
        In each camera observation, diluted or off-target cross-modal attention in OpenWAM aligns with its task failures, whereas ReCAST-WAM (ours) focuses sharply on task-relevant objects.}
    \label{fig:real-attention}
\end{figure}

\paragraph{Attention Patterns Across Physical Failure Modes.}
Cross-modal attention maps on representative Hard rollouts connect these execution failures to distractor-induced perceptual drift (\cref{fig:real-attention}).
On Franka \emph{pick daikon}, surrounding produce and blocks diffuse OpenWAM's attention away from the target root until the arm stalls mid-descent, whereas ReCAST-WAM stays locked onto the daikon.
In \emph{stack cube}, a red plate beneath the base cube pulls OpenWAM's attention onto the rim before premature release, whereas ReCAST-WAM tracks the target cube interface.
On Dual-Piper, OpenWAM's wrist-view attention spreads onto crumpled paper during \emph{mouse placement}, causing the gripper to grasp a paper ball, and overlooks the flattened cup on an added mouse pad during \emph{trash disposal}; ReCAST-WAM isolates each target object and completes both tasks.
Replacing the reference state with recorded 8-DoF Franka proprioception confirms these trends across all 720 attention heads (\cref{sec:supp-physical-attn}).

\subsection{Mechanism and Component Ablations}
\label{sec:ablations}

\input{arxiv/data/full50_ablations}
\tabFullFiftyCombined

\paragraph{Perturbation Taxonomy and Task-Cue Preservation.}
Across all 50 RoboTwin~2.0 tasks, condition-only RGB mixing drives most of OpenWAM's random-scene gain and reaches 67.46\% alone while closely preserving clean accuracy (87.64\% vs.\ 88.44\%; \cref{tab:full50-appearance}).
ClipAug and photometric RandAugment (\emph{Photo}) lift random success to 71.90\% with a slight clean-scene accuracy trade-off (detailed per-stage analysis in \cref{sec:supp-limitations}).
On Fast-WAM, color jitter and \emph{Photo} yield larger gains atop RGB + ClipAug without lowering clean success (\cref{tab:full50-supervision}, \cref{sec:supp-appearance}), as its unjittered baseline is sensitive to illumination shifts.

Cue-degrading operators instead hurt generalization: adding Gaussian blur, patch erasing, or grayscale conversion atop RGB + ClipAug lowers random-scene success in every case (\cref{tab:full50-appearance}).
Blurring softens gripper and object edges, erasing occludes small targets, and grayscale discards task-defining colors, whereas convex RGB blending superposes clutter while preserving scaled anchor cues.
\emph{Latent mixing} perturbs current-frame VAE latents with scheduled signed coefficients (\cref{tab:full50-appearance}, \cref{sec:supp-appearance}).
It trails RGB mixing ($51.04\%$ vs.\ $67.46\%$) because linear combinations of compressed latents leave the frozen tokenizer's valid latent manifold and lack realistic cross-scene object boundaries.
\emph{Mean-calibrated mixing} modulates pixel weights around mean $\alpha_i$ via start-to-end frame differences (\cref{tab:full50-supervision}, \cref{sec:supp-structural}).
This weighting also trails uniform blending ($68.88\%$ vs.\ $71.90\%$) because frame differences conflate stationary receptacles and placement goals with static background and weaken distractor invariance near targets.

\paragraph{Direct Measurement of Causal 3D VAE Temporal Leakage.}
A central claim of \cref{sec:method} is that mixing only frame~0 in RGB space still leaks donor features into future latent targets $Z^{+}$ when encoded through a single causal 3D VAE pass.
To verify this directly, we pass 256 real 9-frame RoboTwin~2.0 clips across all 50 tasks through the frozen Wan2.2 3D VAE (BF16) and measure the relative $L_2$ target shift $\|\xi_{\mathrm{v}}\|_2 / \|Z^{+}\|_2$ alongside \cref{prop:variance-leakage}'s conditional mean bias $\|\mu_\xi\|_2/\|Z^{+}\|_2$ and fluctuation standard deviation (\cref{tab:vae-leakage}).
Even when all eight future RGB frames remain completely unmixed, single-pass joint encoding leaks substantial donor shift into future latent $t{=}1$ (up to $20.99\%$ at $\alpha=0.40$) and $t{=}2$ ($4.19\%$), yielding $14.40\%$ combined $L_2$ shift, $8.10\%$ conditional mean bias, and $7.36\%$ donor-driven fluctuation under $\alpha_i\sim\mathcal{U}(0,0.4)$ (versus $16.68\%$ bias and $29.26\%$ fluctuation under full-clip mixing).
Isolating frame-0 encoding in ReCAST-WAM eliminates both leakage terms identically ($0.00\%$), directly validating \cref{prop:variance-leakage}.

\begin{table}[!htbp]
    \centering
    \footnotesize
    \caption{\textbf{Direct measurement of causal 3D VAE temporal leakage into future latent targets $Z^{+}$.} Using the frozen Wan2.2 3D VAE on 256 real 9-frame RoboTwin~2.0 clips across all 50 tasks (BF16), we measure the relative $L_2$ target shift $\|\xi_{\mathrm{v}}\|_2 / \|Z^{+}\|_2$ (\%) across fixed $\alpha$, and estimate \cref{prop:variance-leakage}'s conditional mean bias $\|\mu_{\xi}\|_2 / \|Z^{+}\|_2$, fluctuation standard deviation $\sqrt{\mathbb{E}_\eta\|\xi_{\mathrm{v}}-\mu_\xi\|^2}/\|Z^{+}\|_2$, and cosine similarity over 64 anchors $\times$ 16 cross-task draws with $\alpha_i\sim\mathcal{U}(0,0.4)$. Even with completely unmixed future RGB frames, single-pass joint encoding leaks up to $20.99\%$ shift into latent $t{=}1$, whereas separate encoding enforces strictly zero leakage.}
    \label{tab:vae-leakage}
    \renewcommand{\arraystretch}{1.02}
    \setlength{\tabcolsep}{5.5pt}
    \begin{tabular}{lcccccccc}
        \toprule
        & \multicolumn{5}{c}{\textbf{Rel.\ $L_2$ Shift $\|\xi_{\mathrm{v}}\|_2/\|Z^{+}\|_2$ (\%) by $\alpha$}} & \multicolumn{3}{c}{\textbf{Prop.~1 ($\alpha{\sim}\mathcal{U}(0,0.4)$)}} \\
        \cmidrule(lr){2-6}\cmidrule(l){7-9}
        \textbf{Encoding Regime (Target)} & \textbf{0.05} & \textbf{0.10} & \textbf{0.20} & \textbf{0.30} & \textbf{0.40} & \textbf{Bias (\%)} & \textbf{Fluct.\ (\%)} & \textbf{Cos.} \\
        \midrule
        \rowcolor{ReCASTMauveBg}
        Separate encoding ($Z^{+}$, ReCAST-WAM)          & \textbf{0.00} & \textbf{0.00} & \textbf{0.00} & \textbf{0.00} & \textbf{0.00} & \textbf{0.00} & \textbf{0.00} & \textbf{1.0000} \\
        Single-pass joint (latent $t{=}1$ only)          & 7.41          & 10.99         & 15.44         & 18.51         & 20.99         & 11.88         & 10.75         & 0.9866          \\
        Single-pass joint (latent $t{=}2$ only)          & 1.62          & 2.30          & 3.15          & 3.73          & 4.19          & 2.37          & 2.21          & 0.9995          \\
        Single-pass joint (combined $Z^{+}$)             & 5.11          & 7.56          & 10.60         & 12.70         & 14.40         & 8.10          & 7.36          & 0.9937          \\
        Full-clip mixing (combined $Z^{+}$)              & 17.69         & 24.09         & 32.67         & 39.20         & 44.84         & 16.68         & 29.26         & 0.9406          \\
        \bottomrule
    \end{tabular}
\end{table}

\paragraph{Separate Encoding, Mixing Law, and Weight Ceiling $\alpha_{\max}$.}
Consistent with \cref{tab:vae-leakage}, eliminating temporal leakage via separate encoding yields $+2.08\%$ higher Random success than single-pass joint encoding across all 50 tasks (71.90\% vs.\ 69.82\%, winning on 32 of 50 tasks; two-sided sign test $p=0.019$, paired $t_{49}=1.92$, $p=0.061$; \cref{tab:encoding-weight}), while adding only $+3.8\%$--$4.2\%$ wall-clock training time and zero peak VRAM or test-time overhead (\cref{sec:supp-limitations}).
Comparing mixing-weight laws on the same support $[0,0.4]$ and mean $0.2$, uniform sampling $\alpha_i \sim \mathcal{U}(0,0.4)$ outperforms an endpoint-heavy scaled $\mathrm{Beta}(0.5,0.5)$ distribution ($+1.76\%$ Random, 29/17/4, $p=0.030$; \cref{sec:supp-structural}) because uniform sampling covers intermediate blending ratios evenly where target and distractor textures coexist with intact object geometry.
Finally, lowering the uniform ceiling to $\alpha_{\max}\in\{0.1,0.2,0.3\}$ leaves donor overlays too faint to suppress clutter shortcuts, plateauing at $63.12\%$--$65.72\%$ Random, whereas $\alpha_{\max}=0.4$ delivers a broad $+6.18\%$ to $+8.78\%$ jump (winning on 34--37 of 50 tasks, all $p<10^{-4}$) while preserving anchor dominance ($1-\alpha_i \ge 0.6$).

\begin{table}[!htbp]
    \centering
    \footnotesize
    \caption{\textbf{Separate causal-VAE encoding, uniform mixing weights, and $\alpha_{\max}=0.4$ yield the highest randomized and overall accuracy among tested OpenWAM configurations.} Each variant modifies one component of ReCAST-WAM across all 50 RoboTwin~2.0 tasks (100 episodes per task and mode). Avg.\ is the arithmetic mean of Clean and Random; the last two columns report across-task win/loss/tie counts and paired $t$-statistics ($df=49$) for ReCAST-WAM over each ablation in Random mode.}
    \label{tab:encoding-weight}
    \renewcommand{\arraystretch}{1.02}
    \setlength{\tabcolsep}{7pt}
    \begin{tabular}{lccccc}
        \toprule
        \textbf{Variant}                                               & \textbf{Clean (\%)} & \textbf{Random (\%)} & \textbf{Avg.\ (\%)} & \textbf{W/L/T} & \textbf{Paired $t_{49}$ ($p$)} \\
        \midrule
        \rowcolor{ReCASTMauveBg}
        ReCAST-WAM (default, $\alpha_i\sim\mathcal{U}(0,0.4)$)         & 86.08               & \textbf{71.90}       & \textbf{78.99}      & ---            & ---                            \\
        Joint causal-VAE encoding                                      & 86.72               & 69.82                & 78.27               & 32/15/3        & 1.92 ($0.061$)                 \\
        Scaled $\mathrm{Beta}(0.5,0.5)$ on $[0,0.4]$                   & 85.92               & 70.14                & 78.03               & 29/17/4        & 2.24 ($0.030$)                 \\
        \midrule
        Uniform $\alpha_i\sim\mathcal{U}(0,0.1)$ ($\alpha_{\max}=0.1$) & \textbf{87.90}      & 65.72                & 76.81               & 34/13/3        & 4.27 ($8.9{\times}10^{-5}$)    \\
        Uniform $\alpha_i\sim\mathcal{U}(0,0.2)$ ($\alpha_{\max}=0.2$) & 87.08               & 63.12                & 75.10               & 35/10/5        & 6.09 ($1.7{\times}10^{-7}$)    \\
        Uniform $\alpha_i\sim\mathcal{U}(0,0.3)$ ($\alpha_{\max}=0.3$) & 87.64               & 64.88                & 76.26               & 37/11/2        & 4.64 ($2.6{\times}10^{-5}$)    \\
        \bottomrule
    \end{tabular}
\end{table}

\paragraph{Necessity of Donor-Free Future Targets.}
To isolate donor-free supervision (\cref{eq:mix,eq:encode}), we compare \emph{anchor/uniform} and \emph{anchor video targets} against \emph{mixed video targets} (\cref{tab:full50-supervision}).
Mixed targets blend the same donor frame with weight $\alpha_i$ across the full clip before causal VAE encoding while keeping anchor actions.
Clip-wide mixing improves over unaugmented baselines via cross-scene exposure, yet donor-free supervision outperforms it in both clean and random modes across both backbones ($+4.66\%$ Random on OpenWAM, $t_{49}=4.14$, $p=1.4{\times}10^{-4}$; $+5.36\%$ Random and $+3.16\%$ Clean on Fast-WAM).
Per \cref{prop:variance-leakage} (\cref{eq:variance-leakage}), contaminating future latents ($\xi(\eta)\neq 0$) biases mean velocity targets by $-\mu_\xi$ and lowers clean accuracy on both backbones.
It also couples target shifts with $\widetilde{c}_i$ and $\widetilde{q}_{i,\tau_v}^v$, so shared features preserve donor clutter rather than suppressing it.
In OpenWAM's joint attention, donor-shifted tokens $\widetilde{q}_{i,\tau_v}^v$ further inject cross-scene interference directly into action denoising.

\paragraph{Synergy with Joint Future-Video Prediction.}
To test interaction with future prediction, we compare joint OpenWAM against a \emph{current-only} action variant without future video tokens, video flow loss, or test-time video denoising (\cref{tab:full50-supervision}).
Removing future-video prediction sharply lowers baseline clean and random success ($48.78\% \to 28.52\%$ Random), confirming that predicting upcoming states grounds visuomotor control in object dynamics.
ReCAST-WAM improves both variants and yields a larger random-scene gain under joint modeling ($+23.12\%$ vs.\ $+17.52\%$), where its gain exceeds \emph{current-only} on 31 of 50 tasks (\cref{sec:supp-structural}).
Paired with Fast-WAM's gains under training-only video co-supervision (\cref{tab:full50-supervision}), this shows that donor-free video variance regularization (\cref{prop:variance-leakage}) strengthens both joint denoising and shared visuomotor features.

\subsection{Visual Grounding and Future-Video Rollouts Under Scene Randomization}
\label{sec:vis-rollouts}

To understand \emph{how} decoupled supervision transforms internal representations and closed-loop rollouts under unseen scene shifts, we inspect both cross-modal attention allocation and predicted future video frames on randomized RoboTwin~2.0 episodes.

\begin{figure}[!htbp]
    \centering
    \includegraphics[width=0.96\linewidth]{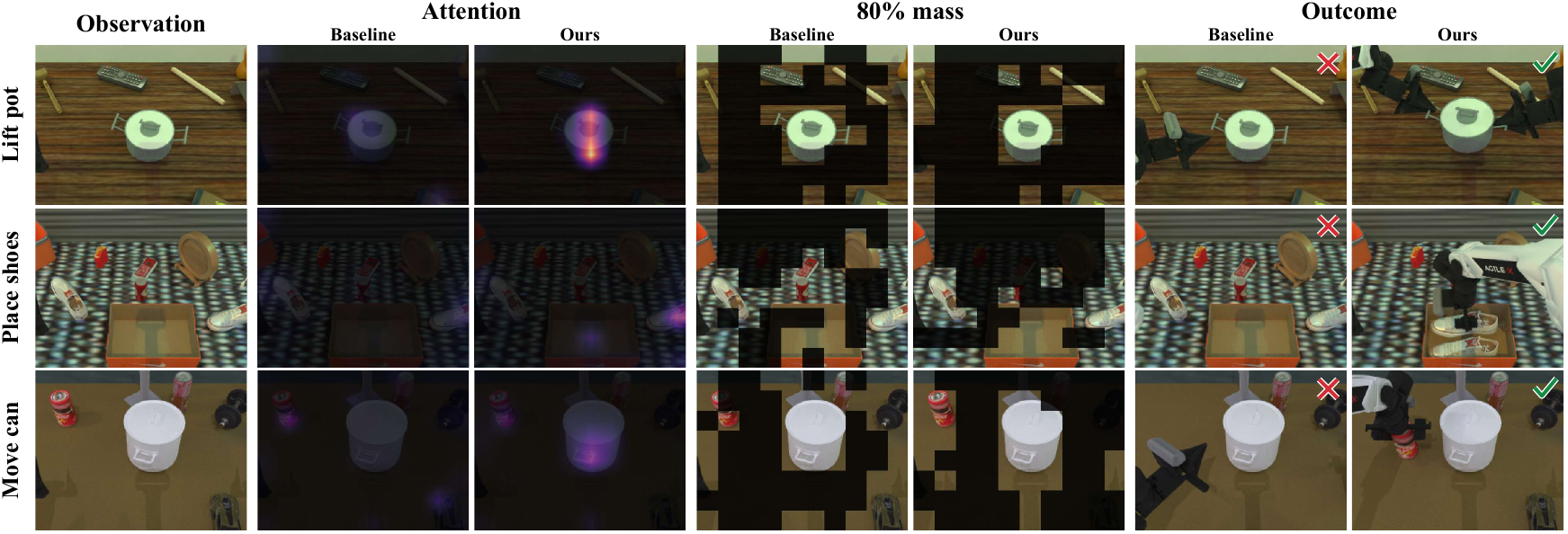}
    \caption{\textbf{Object-centric attention at matched random-scene simulation states.}
        Under identical random-scene observations, proprioception, instructions, and noise seeds (layer~7, head~14, step~9), OpenWAM spreads attention over distractors and times out, whereas ReCAST-WAM focuses cross-modal attention on manipulated objects and receptacles.}
    \label{fig:attention-paired}
\end{figure}

\paragraph{Object-Centric Attention Grounding.}
At matched random-scene states (\cref{fig:attention-paired}, layer~7, head~14, step~9; per-case counts in \cref{tab:attention-support}, \cref{sec:supp-physical-attn}), OpenWAM spreads 80\% of head-camera cross-modal attention mass across 36 to 43 tokens over background clutter and fails all three matched rollouts by horizon timeout, whereas ReCAST-WAM concentrates it onto 22 to 37 tokens localized on target objects and receptacles and completes every episode.
To confirm this is a network-wide shift rather than a single-head effect, our full-network GT-mask audit across all $30 \times 24 = 720$ attention heads and 100 matched randomized episodes (\cref{tab:supp-multitask-attn}) shows that ReCAST-WAM raises task-object attention mass by $+36.1\%$ relative ($4.71\% \to 6.41\%$, 97/100 episodes), reduces clutter mass ($14.79\% \to 13.45\%$, 90/100), and increases the area-normalized object-to-clutter density ratio from $1.00$ (no preference over clutter) to $1.52$ ($t_{95}=18.56$, $p=2.3{\times}10^{-33}$), holding consistently across early, middle, and late DiT layers.

\begin{figure}[!htbp]
    \centering
    \includegraphics[width=0.98\linewidth]{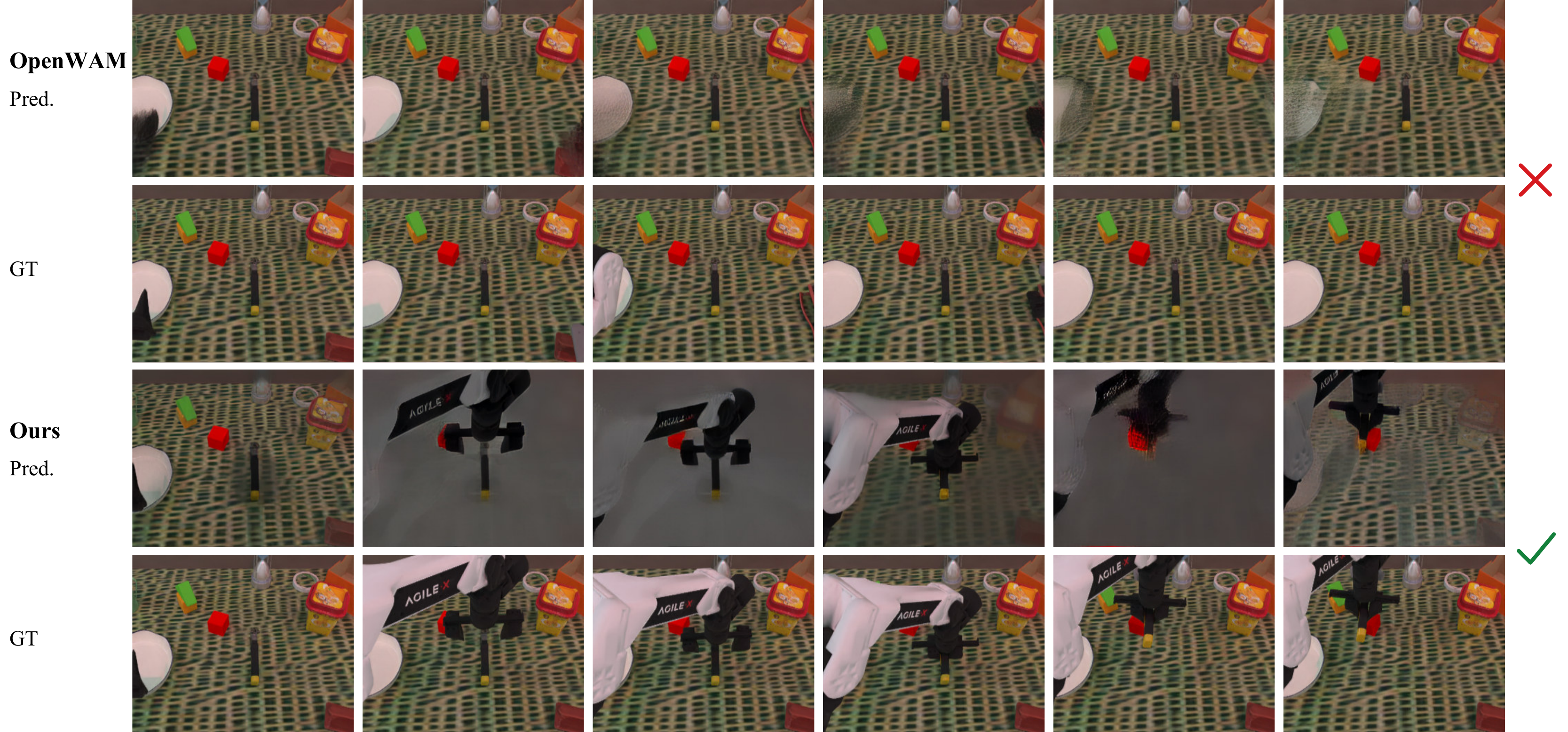}
    \caption{\textbf{Future-video rollout in a randomized scene: strike a block with a hammer (seed 100005).}
        Each policy predicts 32 actions and executes 24 per cycle; panels show predicted head-camera frames paired with ground-truth (GT) observations at target steps $t_B=(4,84,164,244,324,396)$ for OpenWAM and $t_O=(4,36,44,76,108,132)$ for ReCAST-WAM.
        OpenWAM copies the patterned woven mat and clutter forward and stalls (fails at 400 steps), whereas ReCAST-WAM washes distractors into a smooth canonical tabletop while sharply forecasting the arm, hammer, and red block through impact (succeeds in 135 steps).}
    \label{fig:main-future-hammer}
\end{figure}

\begin{figure}[!htbp]
    \centering
    \includegraphics[width=0.98\linewidth]{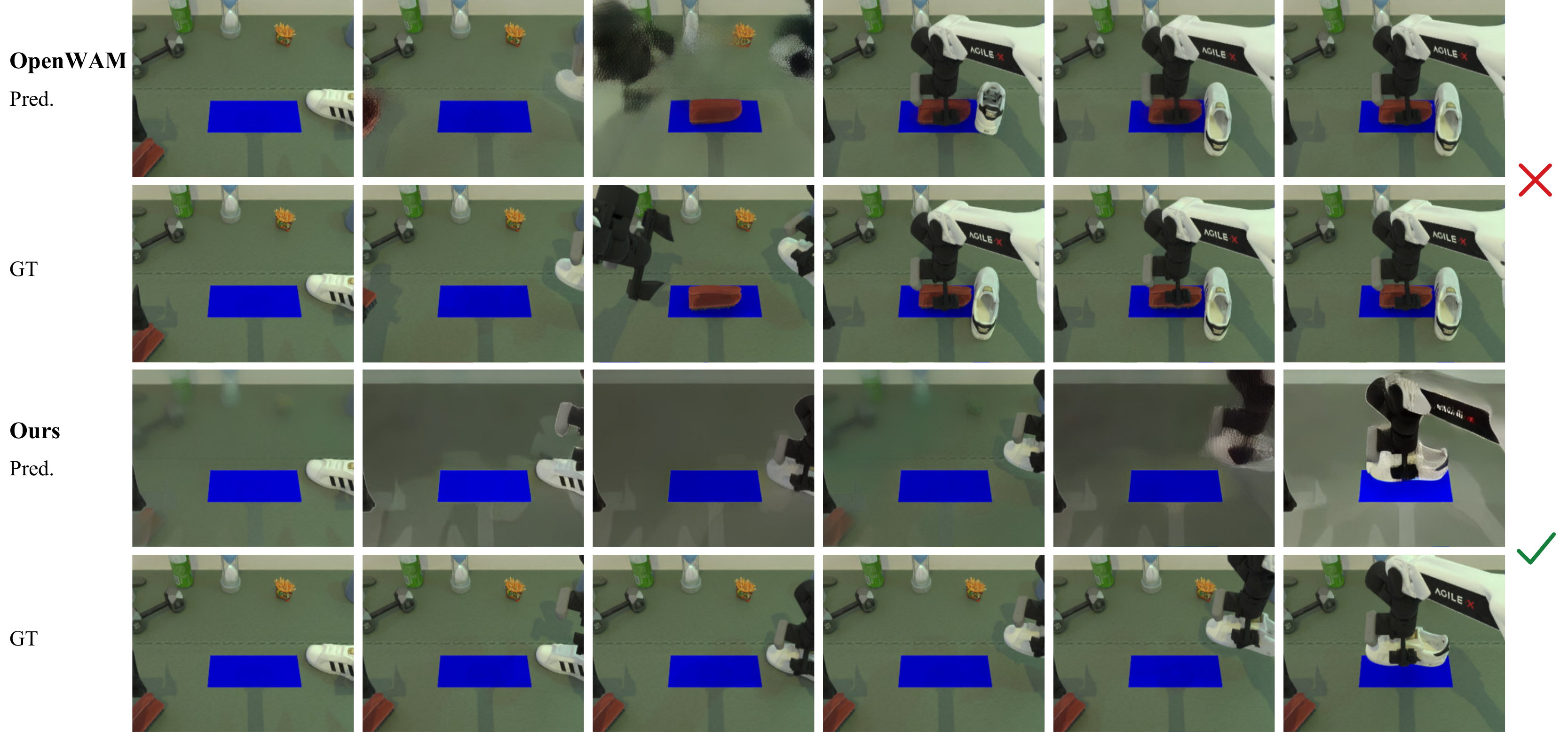}
    \caption{\textbf{Future-video rollout in a randomized scene: place a shoe (seed 100003).}
        Target steps $t_B=(4,108,212,292,396,492)$ for OpenWAM and $t_O=(4,36,68,100,108,132)$ for ReCAST-WAM.
        ReCAST-WAM suppresses randomized tabletop textures, bottles, and clutter to forecast clean shoe placement onto the blue mat (152 steps), whereas OpenWAM preserves background clutter and fails at 500 steps.}
    \label{fig:main-future-shoe}
\end{figure}

\paragraph{De-Cluttered Future-Video Prediction in Randomized Scenes.}
Comparing each policy's generated future head-camera frames against ground-truth rollout observations along complete randomized episodes reveals a striking qualitative contrast (\cref{fig:main-future-hammer,fig:main-future-shoe}; clean-scene references and four additional randomized tasks in \cref{sec:supp-episode-predictions}).
In clean scenes, both OpenWAM and ReCAST-WAM forecast sharp, ground-truth-aligned trajectories and finish in comparable steps.
Under scene randomization, however, OpenWAM copies unseen woven mats, textures, and tabletop clutter forward into its predicted frames and stalls before completing the task (timing out at 400 and 500 steps in \cref{fig:main-future-hammer,fig:main-future-shoe}).
In contrast, ReCAST-WAM washes away patterned tabletops and surrounding clutter into a smooth canonical workspace while sharply forecasting the moving robot arms, manipulated target objects, and goal receptacles, finishing reliably in 135 and 152 steps.

\paragraph{Mechanism and Region-Stratified Quantitative Audit.}
This selective clutter filtering follows directly from asymmetric supervision and \cref{prop:variance-leakage}.
Because condition-only mixing injects unrelated donor scenes into frame~0 while separate encoding keeps future targets $Z_i^{+}$ strictly donor-free ($\xi_{\mathrm{v}}\equiv 0$), copying static distractors from $\widetilde{c}_i$ into future frames increases the video flow loss.
Under $\xi_{\mathrm{v}}\equiv 0$, the population minimizer $\widehat{v}_{\mathrm{v},\mathrm{opt}}(z_{\mathrm{clean}}) = \mathbb{E}[v_{\mathrm{v}}^\star \mid z_{\mathrm{clean}}]$ (\cref{sec:supp-variance}) uses $(\ell_i, p_i)$ to retain task-correlated elements (arms matching $p_i$, target objects, and named receptacles) while projecting statistically independent textures and clutter toward the clean-tabletop prior; through mutual self-attention, this de-cluttered video rollout supplies \texttt{ActionDiT} with an in-distribution visual context.

To quantify this behavior beyond qualitative rollouts, \cref{tab:video-metrics} evaluates matched-state single-chunk future forecasts ($t=4,8,\ldots,32$) across 50 clean and 100 randomized episodes spanning the ten \cref{tab:factors} tasks, stratified by pixel-exact simulator segmentation masks.
In \emph{Clean} scenes, ReCAST-WAM closely matches OpenWAM on full-frame SSIM ($0.931$ vs.\ $0.934$), background PSNR ($24.09$ vs.\ $24.11$\,dB, $p=0.93$), and target-object SSIM ($0.924$ vs.\ $0.924$, $p=0.84$).
In \emph{Random} scenes, stratifying by motion exposes the dichotomy predicted by \cref{prop:variance-leakage}: static regions (background, clutter, ungrasped object) yield high PSNR even for a trivial frame-0 copy (\emph{Copy-$f_0$}, $33.5$--$37.0$\,dB), whereas only the reaching robot arm moves substantially.
OpenWAM inflates pixel similarity on static clutter ($24.49$\,dB) by copying frame~0 forward yet collapses on the dynamically moving robot arm ($13.15$\,dB, $2.43$\,dB below static copy).
ReCAST-WAM exhibits the exact complementary behavior: it consistently suppresses tabletop clutter ($12.39$\,dB, lower pixel copy on 96/96 episodes) and canonicalizes randomized illumination toward the clean prior, while improving dynamic robot-arm forecasting by \textbf{+4.75\,dB PSNR} ($17.90$ vs.\ $13.15$\,dB, 90/100 episodes, $t_{99}=11.94$, $p=6.8{\times}10^{-21}$), $+0.102$ SSIM, and $-41\%$ L1 error.

\begin{table}[!htbp]
    \centering
    \footnotesize
    \caption{\textbf{Region-stratified future-video prediction metrics on matched Clean ($N{=}50$) and Random ($N{=}100$) RoboTwin~2.0 trajectories (10 tasks).} Both checkpoints forecast eight future head-camera frames ($t=4,\ldots,32$) from identical initial states. \emph{Copy-$f_0$} repeats the conditioning frame as a static-pixel reference. On Clean scenes, ReCAST-WAM matches OpenWAM's nominal fidelity. On Random scenes, OpenWAM inflates static-region scores by copying frame~0 while failing on the moving robot arm (below \emph{Copy-$f_0$}), whereas ReCAST-WAM strips clutter and canonicalizes randomized lighting while significantly improving moving robot-arm dynamics ($+4.75$\,dB PSNR, $+0.102$ SSIM, $-41\%$ L1, all $p<10^{-10}$).}
    \label{tab:video-metrics}
    \renewcommand{\arraystretch}{1.02}
    \setlength{\tabcolsep}{6.2pt}
    \begin{tabular}{llccccccc}
        \toprule
        & & \textbf{Copy-$f_0$} & \multicolumn{2}{c}{\textbf{PSNR (dB)}} & \multicolumn{2}{c}{\textbf{SSIM}} & \multicolumn{2}{c}{\textbf{L1 Error}} \\
        \cmidrule(lr){4-5}\cmidrule(lr){6-7}\cmidrule(l){8-9}
        \textbf{Mode} & \textbf{GT Mask Region} & \textbf{PSNR} & \textbf{Base} & \textbf{Ours} & \textbf{Base} & \textbf{Ours} & \textbf{Base} & \textbf{Ours} \\
        \midrule
        Clean & Full head frame          & 17.77 & 20.93 & 20.38 & 0.934 & 0.931 & 0.027 & 0.030 \\
        ($N{=}50$) & Background          & 27.46 & 24.11 & 24.09 & 0.959 & 0.958 & 0.017 & 0.018 \\
        & Task object (static, $t{\le}32$)& 34.01 & 29.45 & 28.54 & 0.924 & 0.924 & 0.020 & 0.024 \\
        & Moving robot arm               & 6.45  & 10.37 & 9.62  & 0.565 & 0.546 & 0.191 & 0.223 \\
        \midrule
        Random & Full head frame         & 26.04 & 23.00 & 15.11 & 0.883 & 0.569 & 0.035 & 0.146 \\
        ($N{=}100$)& Background + clutter& 34.78 & 25.80 & 15.47 & 0.908 & 0.571 & 0.027 & 0.144 \\
        & Clutter only ($N{=}96$)        & 36.98 & 24.49 & 12.39 & 0.859 & 0.412 & 0.032 & 0.197 \\
        & Task object (static, $t{\le}32$)& 33.45 & 27.81 & 15.47 & 0.897 & 0.639 & 0.027 & 0.156 \\
        \rowcolor{ReCASTMauveBg}
        & Moving robot arm               & 15.58 & 13.15 & \textbf{17.90} & 0.415 & \textbf{0.517} & 0.173 & \textbf{0.102} \\
        \bottomrule
    \end{tabular}
\end{table}

%% file: arxiv/data/table_robotwin_main.tex
\begin{table}[!htbp]
    \centering
    \caption{\textbf{RoboTwin 2.0 comparison under clean-only task adaptation} (50 clean demonstrations per task across 50 tasks).
        We report unweighted mean success rates (\%) in nominal (Clean$\to$Clean) and randomized (Clean$\to$Random) scenes and their arithmetic mean (Average), with differences from each matched baseline in parentheses; column best and second-best are \textbf{bolded} and \underline{underlined}.}
    \label{tab:robotwin-main}

    \begingroup
    \small
    \renewcommand{\arraystretch}{1.06}

    \begin{tabularx}{\textwidth}{@{}>{\hsize=1.45\hsize\raggedright\arraybackslash}X
            >{\hsize=0.80\hsize\centering\arraybackslash}X
            >{\hsize=0.92\hsize\centering\arraybackslash}X
            >{\hsize=0.92\hsize\centering\arraybackslash}X
            >{\hsize=0.91\hsize\centering\arraybackslash}X@{}}
        \toprule
                                                                                     &                       & \multicolumn{3}{c}{\textbf{Success rate (\%) $\uparrow$}}                                                                                                          \\
        \cmidrule(l){3-5}
        \textbf{Method}                                                              & \textbf{Visual input} &
        \multicolumn{1}{c}{\textbf{Clean$\to$Clean}}                                 &
        \multicolumn{1}{c}{\textbf{Clean$\to$Random}}                                &
        \multicolumn{1}{c}{\textbf{Average}}                                                                                                                                                                                                                                      \\
        \midrule
        $\pi_{0.5}^{*}$~\cite{pmlr-v305-black25a}                                    & RGB                   & 70.66                                                     & 46.00                                                   & 58.33                                        \\
        GigaBrain-0.7$^{*}$~\cite{team2026gigabrain}                                 & RGB                   & 66.80                                                     & 67.92                                                   & 67.36                                        \\
        X-WAM$^{*}$~\cite{guo2026unified}                                            & RGB                   & 69.98                                                     & 25.84                                                   & 47.91                                        \\
        4D-WAM$^{*}$~\cite{yang20264d}                                               & RGB                   & 81.50                                                     & 41.80                                                   & 61.65                                        \\
        Fast-WAM$^{*}$~\cite{yuan2026fast}                                           & RGB                   & 77.76                                                     & 1.92                                                    & 39.84                                        \\
        OpenWAM-$\alpha^{*}$~\cite{wang2026openwam}                                  & RGB                   & 89.40                                                     & 48.70                                                   & 69.05                                        \\
        PatchWAM$^{*}$~\cite{wang2026action}                                         & RGB                   & \underline{91.56}                                         & 66.72                                                   & 79.14                                        \\
        PICA-WAM$^{\dagger}$~\cite{zou2026pica}                                      & RGB                   & 88.00                                                     & 39.60                                                   & 63.80                                        \\
        PICA-WAM$^{*\S}$~\cite{zou2026pica}                                          & RGB                   & 90.68                                                     & \underline{74.70}                                       & \underline{82.69}                            \\
        PrismWAM-6B$^{*}$~\cite{xin2026prismwam}                                     & RGB-D                 & 87.98                                                     & 53.16                                                   & 70.57                                        \\
        InternW0-$\Delta$~\cite{miao2026internw0}                                    & RGB                   & 90.00                                                     & 71.90                                                   & 80.95                                        \\
        \midrule
        Fast-WAM (reproduced)                                                        & RGB                   & 71.84                                                     & 4.20                                                    & 38.02                                        \\
        \rowcolor{ReCASTMauveBg}
        \textcolor{ReCASTTableMauve}{\quad \textbf{+ ReCAST-WAM$^{\dagger}$ (ours)}} & RGB                   & \textcolor{ReCASTTableMauve}{79.84 (+8.00)}               & \textcolor{ReCASTTableMauve}{55.28 (+51.08)}            & \textcolor{ReCASTTableMauve}{67.56 (+29.54)} \\
        OpenWAM-$\alpha$ (reproduced)                                                & RGB                   & 88.44                                                     & 48.78                                                   & 68.61                                        \\
        \rowcolor{ReCASTNavyBg}
        \textcolor{ReCASTTableNavy}{\quad \textbf{+ ReCAST-WAM$^{\ddagger}$ (ours)}} & RGB                   & 86.08 ($-$2.36)                                           & \textcolor{ReCASTTableNavy}{71.90 (+23.12)}             & \textcolor{ReCASTTableNavy}{78.99 (+10.38)}  \\
        InternW0-$\Delta$ (official ckpt, local)                                     & RGB                   & 90.18                                                     & 72.50                                                   & 81.34                                        \\
        \rowcolor{ReCASTNavyBg}
        \textcolor{ReCASTTableNavy}{\quad \textbf{+ ReCAST-WAM$^{\S}$ (ours)}}       & RGB                   & \textcolor{ReCASTTableNavy}{\textbf{92.14 (+1.96)}}       & \textcolor{ReCASTTableNavy}{\textbf{80.88 (+8.38)}}     & \textcolor{ReCASTTableNavy}{\textbf{86.51 (+5.17)}} \\
        \bottomrule
    \end{tabularx}

    \begin{minipage}{\textwidth}
        \vspace{3pt}
        \footnotesize\raggedright\color{ReCASTMuted}
        $^{*}$Reported by XPolicyLab~\cite{chen2026xpolicylab}; other prior results from their cited papers. $^{\dagger}$Fast-WAM~\cite{yuan2026fast}, $^{\ddagger}$OpenWAM-$\alpha$~\cite{wang2026openwam}, and $^{\S}$InternW0-$\Delta$~\cite{miao2026internw0} initialization.
    \end{minipage}

    \endgroup
\end{table}

%% file: arxiv/data/factor_results.tex
\begin{table}[!htbp]
\centering
\small
\caption[Ten-task scene-factor attribution on OpenWAM-$\alpha$.]{\textbf{Ten-task scene-factor attribution on OpenWAM-$\alpha$.} Success rates (\%) and differences from OpenWAM-$\alpha$ over 200 rollouts per condition (20 per task; seed-matched pairs in \cref{sec:supp-factors}); the combined setting shifts background, lighting, clutter, and height simultaneously. \input{arxiv/data/factor_task_list}}
\label{tab:factors}
\renewcommand{\arraystretch}{1.06}
\begin{tabularx}{\textwidth}{@{}
>{\hsize=1.18\hsize\raggedright\arraybackslash}X
>{\hsize=0.97\hsize\centering\arraybackslash}X
>{\hsize=0.97\hsize\centering\arraybackslash}X
>{\hsize=0.97\hsize\centering\arraybackslash}X
>{\hsize=0.97\hsize\centering\arraybackslash}X
>{\hsize=0.97\hsize\centering\arraybackslash}X
>{\hsize=0.97\hsize\centering\arraybackslash}X@{}}
\toprule
\textbf{Method} & \textbf{Clean} & \textbf{Background} & \textbf{Light} & \textbf{Clutter} & \textbf{Height} & \textbf{Combined} \\
\midrule
OpenWAM-$\alpha$ & 93.00 & 80.00 & 93.50 & 48.00 & 87.50 & 29.00 \\
\rowcolor{ReCASTMauveBg}
\textbf{ReCAST-WAM} & \textbf{94.00} (+1.00) & \textbf{91.00} (+11.00) & \textbf{94.00} (+0.50) & \textbf{84.50} (+36.50) & \textbf{88.00} (+0.50) & \textbf{68.00} (+39.00) \\
\bottomrule
\end{tabularx}
\end{table}

%% file: arxiv/data/factor_task_list.tex
The ten tasks are pot lifting, can relocation, pill bottle placement, QR code rotation, roller grasping, block hammering, card deck relocation, stapler placement, seal stamping, and placing an object to the right of another.

%% file: arxiv/data/physical_results.tex
\begin{table}[!htbp]
\centering
\small
\caption{\textbf{Real-world evaluation under easy and hard settings.} Piper reports stage progress / task completion (\%), and Franka reports task completion (\%). Each policy is evaluated over 10 rollouts per task and setting.}
\label{tab:physical}
\renewcommand{\arraystretch}{1.06}
\begin{tabularx}{0.86\textwidth}{@{}
>{\hsize=1.24\hsize\raggedright\arraybackslash}X
>{\hsize=0.94\hsize\centering\arraybackslash}X
>{\hsize=0.94\hsize\centering\arraybackslash}X
>{\hsize=0.94\hsize\centering\arraybackslash}X
>{\hsize=0.94\hsize\centering\arraybackslash}X@{}}
\toprule
\textbf{Dual-Piper (bimanual)} & \multicolumn{2}{c}{\textbf{Mouse placement}} & \multicolumn{2}{c}{\textbf{Trash disposal}} \\
\cmidrule(lr){2-3}\cmidrule(l){4-5}
Method & Easy & Hard & Easy & Hard \\
\midrule
OpenWAM & \textbf{100}/\textbf{100} & 50/50 & 92/\textbf{80} & 64/20 \\
$\pi_{0.5}$ & 80/80 & 70/70 & 84/50 & 88/\textbf{60} \\
\rowcolor{ReCASTMauveBg}
\textbf{ReCAST-WAM (ours)} & \textbf{100}/\textbf{100} & \textbf{90}/\textbf{90} & \textbf{96}/\textbf{80} & \textbf{90}/\textbf{60} \\
\midrule
\textbf{Franka (single-arm)} & \multicolumn{2}{c}{\textbf{Pick daikon}} & \multicolumn{2}{c}{\textbf{Stack cube}} \\
\cmidrule(lr){2-3}\cmidrule(l){4-5}
Method & Easy & Hard & Easy & Hard \\
\midrule
OpenWAM & 80 & 60 & 20 & 0 \\
$\pi_{0.5}$ & 80 & \textbf{80} & 40 & 50 \\
\rowcolor{ReCASTMauveBg}
\textbf{ReCAST-WAM (ours)} & \textbf{90} & \textbf{80} & \textbf{60} & \textbf{70} \\
\bottomrule
\end{tabularx}
\end{table}

%% file: arxiv/data/full50_ablations.tex
\newcommand{\tabFullFiftyCombined}{%
\begin{table}[!htbp]
\centering
\begin{minipage}[t]{0.485\textwidth}
    \centering\footnotesize
    \caption{\textbf{Appearance and mixing-space ablations across all 50 RoboTwin 2.0 tasks.} Clean- and random-scene success rates (\%) on OpenWAM across cumulative recipe stages, cue-degrading operators, and latent-space mixing variants.}
    \label{tab:full50-appearance}
    \renewcommand{\arraystretch}{1.02}
    \begin{tabularx}{\linewidth}{@{}Xrr@{}}
        \toprule
        \textbf{Variant} & \textbf{Clean} & \textbf{Random} \\
        \midrule
        \multicolumn{3}{@{}l}{\emph{Cumulative appearance recipe}} \\
        OpenWAM baseline & \textbf{88.44} & 48.78 \\
        RGB mixing & 87.64 & 67.46 \\
        RGB + ClipAug & 87.62 & 68.74 \\
        \rowcolor{ReCASTMauveBg}
        RGB + ClipAug + Photo (ours) & 86.08 & \textbf{71.90} \\
        \midrule
        \multicolumn{3}{@{}l}{\emph{Independent additions to RGB + ClipAug}} \\
        + Blur & 86.64 & 66.48 \\
        + Erasing & 87.92 & 66.68 \\
        + Grayscale & 87.06 & 67.02 \\
        \midrule
        \multicolumn{3}{@{}l}{\emph{Latent-space mixing variants}} \\
        Latent mixing & 87.44 & 51.04 \\
        Latent + ClipAug & 87.70 & 59.02 \\
        \bottomrule
    \end{tabularx}
\end{minipage}%
\hfill
\begin{minipage}[t]{0.485\textwidth}
    \centering\footnotesize
    \caption{\textbf{Supervision and predictive configuration ablations across all 50 RoboTwin 2.0 tasks.} Clean- and random-scene success rates (\%) across visual-target choices, spatial weighting, joint future prediction, and Fast-WAM configurations.}
    \label{tab:full50-supervision}
    \renewcommand{\arraystretch}{1.02}
    \begin{tabularx}{\linewidth}{@{}Xrr@{}}
        \toprule
        \textbf{Variant} & \textbf{Clean} & \textbf{Random} \\
        \midrule
        \multicolumn{3}{@{}l}{\emph{OpenWAM visual-target / spatial choices}} \\
        \rowcolor{ReCASTMauveBg}
        Anchor / Uniform (ours) & \textbf{86.08} & \textbf{71.90} \\
        Mixed video targets & 84.78 & 67.24 \\
        Mean-calibrated mixing & 85.96 & 68.88 \\
        \midrule
        \multicolumn{3}{@{}l}{\emph{Predictive configurations (OpenWAM)}} \\
        Joint, unaugmented & \textbf{88.44} & 48.78 \\
        \rowcolor{ReCASTMauveBg}
        Joint + ReCAST-WAM (ours) & 86.08 & \textbf{71.90} \\
        Current-only, unaugmented & 77.74 & 28.52 \\
        Current-only + ReCAST-WAM & 77.10 & 46.04 \\
        \midrule
        \multicolumn{3}{@{}l}{\emph{Fast-WAM recipe and target choices}} \\
        Fast-WAM baseline & 71.84 & 4.20 \\
        RGB + ClipAug & \textbf{79.84} & 40.64 \\
        Mixed video targets (full) & 76.68 & 49.92 \\
        \rowcolor{ReCASTMauveBg}
        Anchor video targets (full, ours) & \textbf{79.84} & \textbf{55.28} \\
        \bottomrule
    \end{tabularx}
\end{minipage}
\end{table}%
}

%% file: arxiv/sec/6_conclusion.tex
\section{Conclusion}
\label{sec:conclusion}

Visual robustness in world-action models hinges on how scene diversity enters training, as naive mixing corrupts future targets or leaks donor features through causal video encoding.
\textbf{ReCAST-WAM} resolves this dual-role entanglement by pairing clip-coherent appearance transforms with condition-only in-batch RGB mixing.
A separate frozen-VAE pass encodes the mixed observation while keeping future latent tokens and velocity targets strictly donor-free, introducing negligible training overhead and zero extra parameters or inference latency.
Across 50 RoboTwin~2.0 tasks on three distinct WAM backbones (OpenWAM-$\alpha$, Fast-WAM, and InternW0-$\Delta$) and cluttered real-world Dual-Piper and Franka deployments, this decoupling sharpens object-centric attention, strips background distractors out of predicted future video rollouts, and substantially strengthens visual generalization.
ReCAST-WAM establishes a simple, general design principle for world-action learning: diversify visual conditioning while preserving action-consistent future supervision.

%% file: arxiv/appendix.tex
\recastappendixheader

\begingroup
\begin{tcolorbox}[
    enhanced,
    colback=ReCASTCardBg,
    colframe=ReCASTBorder,
    arc=4pt,
    boxrule=0.5pt,
    left=10pt, right=10pt, top=6pt, bottom=7pt,
    before skip=0pt, after skip=8pt
]
{\footnotesize\sffamily\bfseries\color{ReCASTNavy}Appendix Contents}\par\vspace{3pt}
\footnotesize
\renewcommand{\arraystretch}{1.08}
\begin{tabularx}{\linewidth}{@{}lXr@{}}
    \textbf{Appendix~\ref{sec:supp-protocol}}            & Training and Evaluation Protocol (OpenWAM, Fast-WAM, and InternW0-$\Delta$) & \pageref{sec:supp-protocol} \\
    \textbf{Appendix~\ref{sec:supp-variance}}            & Proof of \cref{prop:variance-leakage} and Theoretical Extensions            & \pageref{sec:supp-variance} \\
    \textbf{Appendix~\ref{sec:supp-appearance}}          & Appearance Perturbation Hyperparameters and PyTorch Pseudocode              & \pageref{sec:supp-appearance} \\
    \textbf{Appendix~\ref{sec:supp-structural}}          & Additional Ablation Details, Compute Overhead, and Limitations              & \pageref{sec:supp-structural} \\
    \textbf{Appendix~\ref{sec:supp-physical-attn}}       & Physical Training Protocol and Full-Network (720-Head) Attention Audit      & \pageref{sec:supp-physical-attn} \\
    \textbf{Appendix~\ref{sec:supp-factors}}             & Scene-Factor Per-Task and Strictly Seed-Matched Results                     & \pageref{sec:supp-factors} \\
    \textbf{Appendix~\ref{sec:supp-rollout-comparisons}} & Real-World Rollout Comparisons (Franka and Dual-Piper)                      & \pageref{sec:supp-rollout-comparisons} \\
    \textbf{Appendix~\ref{sec:supp-episode-predictions}} & Additional Rolling Predictions over Complete Simulation Episodes            & \pageref{sec:supp-episode-predictions} \\
    \textbf{Appendix~\ref{sec:supp-clean}}               & Per-Task Clean Results (All 24 Evaluated Configurations)                    & \pageref{sec:supp-clean} \\
    \textbf{Appendix~\ref{sec:supp-random}}              & Per-Task Random Results (All 24 Evaluated Configurations)                   & \pageref{sec:supp-random} \\
\end{tabularx}
\end{tcolorbox}
\endgroup

\section{Training and Evaluation Protocol}
\label{sec:supp-protocol}

Across \cref{sec:exp}, we evaluate 24 configurations in total on the 50-task RoboTwin~2.0 benchmark~\cite{chen2026robotwin}---18 OpenWAM~\cite{wang2026openwam}, 4 Fast-WAM~\cite{yuan2026fast}, and 2 InternW0-$\Delta$~\cite{miao2026internw0} configurations (the official released RoboTwin checkpoint and our ReCAST-WAM transfer)---in both Clean and Random modes (with cross-backbone leaderboard gains in \cref{fig:leaderboard} and full per-task breakdowns in \cref{tab:per-task-clean-primary,tab:per-task-clean-additional,tab:per-task-random-primary,tab:per-task-random-additional}).
OpenWAM and InternW0-$\Delta$ run 100 episodes per task and mode and Fast-WAM runs 50.
Because every task uses the same episode count within a backbone, the unweighted 50-task mean equals the pooled episode success rate.
All variants within a backbone share the same foundation checkpoint, action parameterization, normalization statistics, and optimization schedule (\cref{tab:supp-protocol}), without low-rank adapters (LoRA) or auxiliary geometry heads.
OpenWAM runs full-parameter bfloat16 (BF16) fine-tuning under DeepSpeed ZeRO-2 on all 2,500 clean demonstrations and applies joint video--action flow matching at both training and inference.
Fast-WAM (official commit \texttt{7faa711}) runs full-parameter BF16 fine-tuning with FP32 loss reductions under DeepSpeed ZeRO-1 on its official 2,475-episode training split (with 25 episodes reserved for validation from the same 2,500 demonstrations).
It operates in 14-degrees-of-freedom (14-DoF) joint space, pairing video supervision during training with action-only denoising at inference.
All Fast-WAM ablations share this controlled 5-epoch, 50-episode protocol on commit \texttt{7faa711} (accounting for the lower clean baseline relative to XPolicyLab's published 77.76\% / 1.92\% evaluation), while ReCAST-WAM (79.84\% clean, 55.28\% random) surpasses both our controlled baseline and the published benchmark.

\begin{table}[!htbp]
    \centering
    \caption{\textbf{Controlled simulation training and deployment protocol across OpenWAM, Fast-WAM, and InternW0-$\Delta$ on RoboTwin~2.0.}
        Within each backbone, all compared variants share identical initialization, normalization, optimization, and rollout budgets, isolating the visual conditioning and target-encoding recipe. Updates count optimizer steps after gradient accumulation; OpenWAM's current-only ablation omits the video flow loss and test-time video path, and InternW0-$\Delta$ retains its native future-delta ($\Delta$, weight 0.5) and semantic alignment (sem., weight 0.1) objectives with frozen \texttt{RynnBrain1.1-2B} VLM conditioning.}
    \label{tab:supp-protocol}
    \footnotesize
    \renewcommand{\arraystretch}{1.12}
    \setlength{\tabcolsep}{4pt}
    \begin{tabular}{@{}lccc@{}}
        \toprule
        \textbf{Parameter}                        & \textbf{OpenWAM}                      & \textbf{Fast-WAM}                             & \textbf{InternW0-$\Delta$}                               \\
        \midrule
        Initialization                            & OpenWAM-$\alpha$ (step 154k)          & \texttt{Wan2.2-TI2V-5B} + \texttt{ActionDiT}  & InternW0-$\Delta$ + \texttt{RynnBrain1.1-2B}             \\
        Clean demos / windows                     & 2,500 train / 549,787                 & 2,475 train (25 val) / 545,062                & 2,500 train / 549,787                                    \\
        Training budget                           & 5 epochs (10,740 upd.)                & 5 epochs (10,650 upd.)                        & 10 epochs (21,480 upd.)                                  \\
        GPUs / micro-bs / grad.\ accum.           & 8 / 4 / 8                             & 8 / 8 / 4                                     & 8 / 32 / 1                                               \\
        Effective global batch / seed             & 256 / 42                              & 256 / 42                                      & 256 / 42                                                 \\
        \midrule
        Optimizer / LR schedule                   & AdamW, $10^{-4}\!\to\!10^{-6}$ cos.   & AdamW, $10^{-4}\!\to\!10^{-6}$ cos.           & AdamW, $5{\times}10^{-5}\!\to\!5{\times}10^{-7}$ cos.    \\
        Linear warm-up / weight decay             & 5\% (537 upd.) / 0.01                 & 5\% (532 upd.) / 0.01                         & 5\% (1,074 upd.) / 0.01                                  \\
        Adam ($\beta_1, \beta_2$) / grad.\ clip   & (0.9, 0.95) / 1.0                     & (0.9, 0.95) / 1.0                             & (0.9, 0.95) / 1.0                                        \\
        Loss weights (vid., act., aux.)           & 1.0, 1.0 / ---                        & 1.0, 1.0 / ---                                & 0.5, 1.0 / 0.5 ($\Delta$), 0.1 (sem.)                    \\
        Flow shift (video, action)                & 5.0, 5.0                              & 5.0, 1.0                                      & 6.0, 1.0                                                 \\
        Precision / distributed sharding          & BF16 / DeepSpeed ZeRO-2               & BF16 (FP32 loss) / ZeRO-1                     & BF16 / DeepSpeed ZeRO-2                                  \\
        Action space / normalization              & 20-D EEF (80-D) / min--max            & 14-DoF joint / z-score (train)                & 14-DoF joint (80-D) / z-score                            \\
        Tiled canvas ($H_{\mathrm{img}}{\times}W_{\mathrm{img}}$) & $384\times 320$       & $384\times 320$                               & $384\times 256$                                          \\
        Test-time video path                      & Joint denoising                       & Omitted (action-only)                         & Action-only (+ $\Delta$ queries)                         \\
        \midrule
        Eval.\ tasks $\times$ episodes / mode     & $50 \times 100$                       & $50 \times 50$                                & $50 \times 100$                                          \\
        Pred.\ / exec.\ / ODE steps               & 32 / 24 / 10                          & 32 / 24 / 10                                  & 32 / 10 / 10                                             \\
        \bottomrule
    \end{tabular}
\end{table}

\paragraph{Dual-Stream Architecture and Joint Objective.}
Across simulation and physical platforms, OpenWAM couples a \texttt{Wan2.2-TI2V-5B} video diffusion transformer (DiT) with a dedicated \texttt{ActionDiT} via layer-wise mutual self-attention and causal first-frame masking in the video stream.
Fine-tuning updates the video DiT, \texttt{ActionDiT}, and proprioceptive encoder (about 6.02B trainable parameters), while the text encoder and Wan causal 3D variational autoencoder (VAE) stay frozen.
Both flow-matching losses use constant unit timestep weights ($w_{\mathrm{v}}(\tau_{\mathrm{v}}) = w_{\mathrm{a}}(\tau_{\mathrm{a}}) = 1.0$) and supervise clean-to-noise target velocities at independently sampled flow timesteps with noise-schedule shift $5.0$.
During RoboTwin training, language conditioning $\ell_i$ samples a task instruction from each episode's \texttt{seen} set and wraps it in OpenWAM's unified video-instruction prompt format.
Fast-WAM pairs the 30-layer \texttt{Wan2.2-TI2V-5B} video backbone (hidden size 3,072, 24 heads) with a 30-layer \texttt{ActionDiT} (hidden size 1,024, FFN size 4,096, initialized from \texttt{ActionDiT\_\allowbreak{}linear\_\allowbreak{}interp\_\allowbreak{}Wan22\_\allowbreak{}alphascale\_\allowbreak{}1024hdim.pt}).
Training updates both DiT branches and the proprioceptive encoder with gradient checkpointing off, freezes the VAE, and reads precomputed T5 text embeddings (context length 128).
Both streams sample continuous timesteps over 1,000 steps with unit loss weights, flow shift $5.0$ for video and $1.0$ for actions, and exclude the conditioning frame from the video loss.

\paragraph{Window Sampling, Camera Tiling, and Action Mapping.}
Each OpenWAM training window spans 33 raw timesteps: the first step gives proprioception, and the next 32 native-rate steps form the action targets ($H=32$).
The video stream subsamples every four steps into $T=9$ RGB frames and tiles $V=3$ views onto a $384\times 320$ ($H_{\mathrm{img}}\times W_{\mathrm{img}}$) canvas, placing the head camera across the top two-thirds ($256\times 320$) and the left and right wrist cameras in the bottom-row quadrants ($128\times 160$ each).
The frozen causal 3D VAE maps these frames to three temporal latents on a $24\times 20$ grid with 48 channels ($1\times 2\times 2$ patch size), producing $12\times 10 = 120$ spatial tokens per temporal latent (80 head-camera tokens on an $8\times 10$ grid and 20 tokens per wrist view), for 360 video tokens in joint modeling or 120 tokens in the current-only variant alongside 32 action tokens.
OpenWAM packs proprioception and actions into a unified 80-dimensional vector ($\mathbb{R}^{80}$ and $\mathbb{R}^{32\times 80}$) under dataset-level per-dimension min--max normalization.
While RoboTwin's physical bimanual embodiment has $d_a=14$ DoF (used directly in joint space by Fast-WAM, InternW0-$\Delta$, and real-world Dual-Piper), OpenWAM parameterizes RoboTwin dual-arm control in 20-dimensional absolute end-effector (EEF) coordinates (3D position, 6D continuous rotation, and 1D gripper per arm, mapped to indices 0--9 for the left arm and 34--43 for the right arm).
Fast-WAM resizes raw $480\times 640$ views via its native $240\times 320$ preprocessing and tiles the three views onto the same $384\times 320$ ($H_{\mathrm{img}}\times W_{\mathrm{img}}$) canvas ($256\times 320$ top head view and $128\times 160$ bottom wrist quadrants), operating directly in 14-DoF joint space (with 14-D proprioception) under z-score statistics computed solely on the 2,475 training episodes.

\paragraph{Boundary Padding and Separate Condition Encoding.}
Episode tails repeat the terminal frame and robot state, while binary masks exclude inactive action channels and padded steps from masked 32-bit floating-point (FP32) loss reductions.
Cross-scene donor mixing requires valid current observations for both anchor and donor samples, so single-element microbatches and padded boundary frames skip mixing.
During training on both OpenWAM and Fast-WAM, the clip-transformed anchor window $\bar{X}_i$ passes through $E_{\mathrm{video}}$ first to produce donor-free future targets $Z_i^{+}$, and the donor-mixed current image $\widetilde{x}_{i,0}$ then passes through a separate single-frame call $E_{\mathrm{current}}$ of the shared frozen VAE.
Because $\bar{x}_{i,0}$ inside $\bar{X}_i$ stays unmixed before temporal encoding, donor blending leaves future-latent targets, action labels, proprioception, and validity masks invariant.
At deployment, incoming observations query the same single-frame encoder $E_{\mathrm{current}}$.

\paragraph{InternW0-$\Delta$ Transfer Protocol.}
For the InternW0-$\Delta$ transfer in \cref{tab:robotwin-main,fig:leaderboard}, we initialize from the official pretrained InternW0-$\Delta$ checkpoint (\texttt{Wan2.2-TI2V-5B} 30-layer video DiT and 30-layer 1024-d \texttt{ActionDiT} with future-delta prediction and a frozen \texttt{RynnBrain1.1-2B} VLM stream) and train on the same 50 RoboTwin tasks and 2,500 clean demonstrations (14-DoF joint space packed into 80-D under z-score normalization, tiled onto a $384\times 256$ canvas).
Training matches InternW0-$\Delta$'s 10-epoch budget of 21,480 optimizer updates at global batch size 256 (8 GPUs, microbatch 32, accumulation 1) under BF16, DeepSpeed ZeRO-2, seed 42, AdamW cosine LR $5\times 10^{-5}$, weight decay 0.01, max grad norm 1.0, native loss weights ($\lambda_{\mathrm{v}}=0.5$, $\lambda_{\mathrm{a}}=1.0$, future-delta $0.5$, semantic alignment $0.1$), and flow shifts $6.0$ (video) and $1.0$ (action).
Retaining InternW0-$\Delta$'s native clip-level color, domain, and camera jitter, we add ReCAST-WAM's clip-coherent ClipAug ($p=0.8$), photometric RandAugment (\emph{Photo}), and separately encoded condition-only RGB mixing ($\alpha_i\sim\mathcal{U}(0,0.4)$).
All clip-level appearance transforms are synchronized across InternW0-$\Delta$'s historical video-memory conditioning frames (one episode-start anchor frame and one previous-decision recent frame at offset 32), the current/future video window, and the VLM input images.
Cross-scene RGB mixing is applied solely to the current observation frame via a separate frozen-VAE pass that replaces only the current-frame condition latent (masking donor pairs whose camera validity layouts differ).
The historical memory frames, frozen \texttt{RynnBrain1.1-2B} VLM features, and all supervision targets---including window video latents, future-delta targets, semantic alignment targets, actions, and proprioception---remain computed from the unmixed clip-augmented anchor sample.
We evaluate both the official released InternW0-$\Delta$ RoboTwin checkpoint (\texttt{robotwin.pt}) and our final ReCAST-WAM checkpoint (step 21,480) over 100 episodes per task in each mode (10,000 rollouts per model, 10 ODE steps, 10 executed steps per chunk, all augmentations disabled) under the exact same local simulator, normalization statistics, and unseen-instruction evaluation pipeline, alongside official published numbers from InternW0-$\Delta$~\cite{miao2026internw0} (Table~10) and XPolicyLab/PICA-WAM~\cite{zou2026pica,chen2026xpolicylab}.

\section{Proof of \texorpdfstring{\cref{prop:variance-leakage}}{Proposition 1}}
\label{sec:supp-variance}

Label-preserving data augmentation admits a mean-fit and output-variance decomposition that holds to second order for smooth losses and holds exactly under squared error~\cite{dao2019kernel}.
Here we prove \cref{prop:variance-leakage} step by step for joint video--action flow matching, extend it to the full training objective, and derive its optimality consequences under donor-free and contaminated targets.

\paragraph{Setup and Conditioning.}
For an anchor demonstration window $i$, clip-coherent transforms with sampled parameters $\omega_i$ produce the transformed clip $\bar{X}_i = (\bar{x}_{i,0},\ldots,\bar{x}_{i,T-1})$, paired with action chunk $U_i$, proprioception $p_i$, and language instruction $\ell_i$.
Suppressing sample index $i$ on stream quantities, the donor-free targets are normalized actions $q_{\mathrm{a}} = \phi_a(U_i)$ ($\phi_a$: action normalizer) and future video latents $q_{\mathrm{v}} = Z_i^{+} = \mathcal{S}_{+}(E_{\mathrm{video}}(\bar{X}_i))$, where $\mathcal{S}_{+}$ drops the initial latent frame.
For each stream $s\in\{\mathrm{a},\mathrm{v}\}$, flow matching samples timestep $\tau_s\in[0,1]$ with weight $w_s(\tau_s) > 0$ and Gaussian noise $\varepsilon_s\sim\mathcal{N}(0,I)$, forming the donor-free noisy state $q_{s,\tau_s} = (1-\tau_s)q_s + \tau_s\varepsilon_s$ and anchor target velocity $v_s^\star = \varepsilon_s - q_s$.
Within a shuffled microbatch of size $B > 1$, cyclic donor pairing $d(i)=(i-1)\bmod B$ and mixing weight $\alpha_i\sim\mathcal{U}(0,0.4)$ form the donor draw $\eta = (\bar{x}_{d(i),0}, \alpha_i)$, yielding mixed current frame $\widetilde{x}_{i,0} = (1-\alpha_i)\bar{x}_{i,0} + \alpha_i\bar{x}_{d(i),0}$, single-frame condition latent $\widetilde{c}_i = E_{\mathrm{current}}(\widetilde{x}_{i,0})$, and conditioning tuple $h = (\widetilde{c}_i, p_i, \ell_i)$.

Allowing an additive latent target shift $\xi_s(\eta)$ gives contaminated target $\widetilde{q}_s(\eta) = q_s + \xi_s(\eta)$, shifted noisy state $\widetilde{q}_{s,\tau_s}(\eta) = q_{s,\tau_s} + (1-\tau_s)\xi_s(\eta)$, and shifted target velocity $v_s^\star - \xi_s(\eta)$.
The DiT (parameters $\theta$) outputs velocity predictions $\widehat{v}_s = v_{\theta,s}(\widetilde{q}_{\mathrm{a},\tau_{\mathrm{a}}}, \widetilde{q}_{\mathrm{v},\tau_{\mathrm{v}}}, \tau_{\mathrm{a}}, \tau_{\mathrm{v}}, h)$ under the joint flow-matching objective
\begin{equation}
    \mathcal{L}
    = \mathbb{E}\!\left[\sum_{s\in\{\mathrm{a},\mathrm{v}\}} w_s(\tau_s)\left\|\widehat{v}_s - \big(v_s^\star - \xi_s\big)\right\|^2\right],
    \label{eq:supp-obj}
\end{equation}
where $\mathbb{E}$ averages over $(i, \omega_i, d(i), \alpha_i, \tau_{\mathrm{a}}, \tau_{\mathrm{v}}, \varepsilon_{\mathrm{a}}, \varepsilon_{\mathrm{v}})$.
Fix $\theta$, the anchor window $i$ and $\omega_i$, timesteps $(\tau_{\mathrm{a}}, \tau_{\mathrm{v}})$, and noise $(\varepsilon_{\mathrm{a}}, \varepsilon_{\mathrm{v}})$, so only the donor draw $\eta$ varies.
Because active action channels and non-initial video tokens are fixed by the anchor window and stay independent of $\eta$, we let $\|\cdot\|^2$ and $\langle \cdot,\cdot\rangle$ denote the Euclidean squared norm and inner product over those active coordinates, with square-integrable $\widehat{v}_s$ and $\xi_s$ under $\mathbb{E}_\eta$.

\paragraph{Target Leakage Across Encoding Regimes.}
Action targets $q_{\mathrm{a}} = \phi_a(U_i)$ are never visually mixed, so $\xi_{\mathrm{a}}(\eta) \equiv 0$ in all regimes.
For future video targets $q_{\mathrm{v}} = Z_i^{+} = \mathcal{S}_{+}(E_{\mathrm{video}}(\bar{X}_i))$, the shift $\xi_{\mathrm{v}}(\eta)$ depends on how the frozen VAE encodes the clip:
\begin{itemize}
    \item \emph{Separate encoding (ReCAST-WAM).} The anchor clip $\bar{X}_i$ is encoded before mixing, so $Z_i^{+}$ does not depend on $\eta$ and $\xi_{\mathrm{v}}(\eta) \equiv 0$.
    \item \emph{Full-clip mixing (mixed video targets).} In both OpenWAM and Fast-WAM, the mixed-target ablation applies frame-aligned full-clip mixing, pairing each valid anchor frame $\bar{x}_{i,t}$ with the corresponding donor frame $\bar{x}_{d(i),t}$ using the same donor index $d(i)$ and scalar weight $\alpha_i$, written as $\widetilde{x}_{i,t}(\eta) = (1-\alpha_i)\bar{x}_{i,t} + \alpha_i\bar{x}_{d(i),t}$ (or $\widetilde{X}_i(\eta) = (1-\alpha_i)\bar{X}_i + \alpha_i\bar{X}_{d(i)}$ on valid frames, where the donor draw is $\eta = (\bar{X}_{d(i)}, \alpha_i)$). The single-frame condition latent stays identical at $\widetilde{c}_i = E_{\mathrm{current}}(\widetilde{x}_{i,0})$, so only future targets change. This yields $\xi_{\mathrm{v}}(\eta) = \mathcal{S}_{+}(E_{\mathrm{video}}(\widetilde{X}_i(\eta))) - Z_i^{+}$, where $\mathbb{E}_\eta[\alpha_i] > 0$ blends future frames toward donor content so $\xi_{\mathrm{v}}(\eta)$ varies with $\eta$ and introduces a nonzero mean shift $\mathbb{E}_\eta[\xi_{\mathrm{v}}]$.
    \item \emph{Single-pass joint encoding.} Passing $(\widetilde{x}_{i,0}(\eta), \bar{x}_{i,1:T-1})$ through one causal VAE call yields
    \[\xi_{\mathrm{v}}(\eta) = \mathcal{S}_{+}\!\left(E_{\mathrm{video}}\!\left(\widetilde{x}_{i,0}(\eta), \bar{x}_{i,1:T-1}\right)\right) - Z_i^{+}.\]
    Causal 3D convolutions propagate frame-$0$ donor features into later latent frames despite unmixed future RGB pixels, yielding $\xi_{\mathrm{v}}(\eta) \neq 0$ (quantified directly in \cref{tab:vae-leakage}).
\end{itemize}

\paragraph{Proof of the Decomposition.}
Following \cref{prop:variance-leakage}, we now suppress stream index $s\in\{\mathrm{a},\mathrm{v}\}$ and omit the argument $(\eta)$ inside expectations when clear.
Let $q$ be the donor-free anchor target, $q_\tau = (1-\tau)q + \tau\varepsilon$ the donor-free noisy state, and $v^\star = \varepsilon - q$ the anchor target velocity.
With an additive latent shift $\xi(\eta)$, the contaminated target $\widetilde{q}(\eta) = q + \xi(\eta)$ shifts the noisy flow state and target velocity to
\begin{equation}
    \widetilde{q}_\tau(\eta) = (1-\tau)\widetilde{q}(\eta) + \tau\varepsilon = q_\tau + (1-\tau)\xi(\eta), \qquad
    \varepsilon - \widetilde{q}(\eta) = (\varepsilon - q) - \xi(\eta) = v^\star - \xi(\eta).
    \label{eq:supp-leaked-state}
\end{equation}
Let $\widehat{v}(\eta)$ be the resulting DiT velocity prediction conditioned on $\widetilde{c}(\eta)$ (and on the noisy stream states through joint attention), with conditional means $\mu_{\widehat{v}} = \mathbb{E}_\eta[\widehat{v}]$ and $\mu_\xi = \mathbb{E}_\eta[\xi]$.
Adding and subtracting both means splits the prediction error into an $\eta$-independent mean residual $b$ and a fluctuation term $e(\eta)$:
\begin{equation}
    \widehat{v}(\eta) - \big(v^\star - \xi(\eta)\big)
    = \underbrace{\mu_{\widehat{v}} - (v^\star - \mu_\xi)}_{b}
    + \underbrace{(\widehat{v}(\eta)-\mu_{\widehat{v}}) + (\xi(\eta)-\mu_\xi)}_{e(\eta)}.
    \label{eq:supp-split}
\end{equation}
By linearity of expectation, $e$ has zero mean:
\begin{equation}
    \mathbb{E}_\eta[e]
    = (\mathbb{E}_\eta[\widehat{v}] - \mu_{\widehat{v}})
    + (\mathbb{E}_\eta[\xi] - \mu_\xi)
    = 0.
    \label{eq:supp-zero-mean}
\end{equation}
Expanding the squared norm pointwise gives $\|b + e\|^2 = \|b\|^2 + 2\,\langle b, e\rangle + \|e\|^2$.
Taking $\mathbb{E}_\eta[\cdot]$ and pulling the $\eta$-independent vector $b$ out of the inner product eliminates the cross-term via \cref{eq:supp-zero-mean}, because $\mathbb{E}_\eta[\langle b, e\rangle] = \langle b, \mathbb{E}_\eta[e]\rangle = 0$:
\begin{equation}
    \mathbb{E}_\eta\big\|\widehat{v}-(v^\star-\xi)\big\|^2
    = \|b\|^2 + 2\,\langle b, \mathbb{E}_\eta[e] \rangle + \mathbb{E}_\eta\|e\|^2
    = \big\|\mu_{\widehat{v}} - (v^\star - \mu_\xi)\big\|^2 + \mathbb{E}_\eta\big\|(\widehat{v}-\mu_{\widehat{v}}) + (\xi-\mu_\xi)\big\|^2,
    \label{eq:supp-decomp}
\end{equation}
which proves \cref{prop:variance-leakage}.
Expanding the fluctuation term further separates prediction variance, target-shift variance, and their covariance:
\begin{equation}
    \mathbb{E}_\eta\big\|(\widehat{v}-\mu_{\widehat{v}}) + (\xi-\mu_\xi)\big\|^2
    = \mathbb{E}_\eta\|\widehat{v}-\mu_{\widehat{v}}\|^2 + \mathbb{E}_\eta\|\xi-\mu_\xi\|^2
    + 2\,\mathbb{E}_\eta\big\langle \widehat{v}-\mu_{\widehat{v}},\, \xi-\mu_\xi\big\rangle.
    \label{eq:supp-cov}
\end{equation}
Restoring stream index $s\in\{\mathrm{a},\mathrm{v}\}$, each weight $w_s(\tau_s) > 0$ is independent of $\eta$.
Multiplying \cref{eq:supp-decomp} by $w_s(\tau_s)$, summing over $s\in\{\mathrm{a},\mathrm{v}\}$, and averaging over $(i, \omega_i, \tau_{\mathrm{a}}, \tau_{\mathrm{v}}, \varepsilon_{\mathrm{a}}, \varepsilon_{\mathrm{v}})$ via the tower property extends \cref{prop:variance-leakage} to the full objective \cref{eq:supp-obj}:
\begin{equation}
    \mathcal{L}
    = \mathbb{E}\!\left[\sum_{s\in\{\mathrm{a},\mathrm{v}\}} w_s(\tau_s)\Big(
        \big\|\mu_{\widehat{v}_s} - (v_s^\star - \mu_{\xi_s})\big\|^2
        + \mathbb{E}_\eta\big\|(\widehat{v}_s-\mu_{\widehat{v}_s}) + (\xi_s-\mu_{\xi_s})\big\|^2
        \Big)\right].
    \label{eq:supp-full-obj}
\end{equation}

\paragraph{Donor-Free Decoupling ($\xi\equiv 0$, ReCAST-WAM).}
Returning to stream-generic notation, separate VAE encoding enforces $\xi \equiv 0$ in both streams, so $\mu_\xi = 0$ and $\xi-\mu_\xi \equiv 0$.
Both the target-shift variance and covariance terms in \cref{eq:supp-cov} vanish, reducing \cref{eq:supp-decomp} to
\begin{equation}
    \mathbb{E}_\eta\|\widehat{v} - v^\star\|^2
    = \|\mu_{\widehat{v}} - v^\star\|^2 + \mathbb{E}_\eta\|\widehat{v} - \mu_{\widehat{v}}\|^2.
    \label{eq:supp-donor-free}
\end{equation}
Both terms are nonnegative, so zero conditional loss is attained if and only if $\mu_{\widehat{v}} = v^\star$ and $\widehat{v}(\eta) = \mu_{\widehat{v}}$ almost surely, meaning $\widehat{v}(\eta) = v^\star$ almost surely across donor draws.
Minimizing \cref{eq:supp-obj} fits the donor-free anchor velocity $v^\star$ while directly penalizing donor-induced prediction variance~\cite{dao2019kernel}.
Under squared error, \cref{eq:supp-donor-free} is exact and enforces this variance penalty within a single flow-matching forward pass.

\paragraph{Contaminated Targets ($\xi\neq 0$): Mean Bias and Donor Tracking.}
When target encoding leaks donor features ($\xi\neq 0$, as in the video stream under full-clip mixing or single-pass joint encoding), \cref{eq:supp-decomp,eq:supp-cov} produce two failure modes.
First, the mean-fit term $\|\mu_{\widehat{v}} - (v^\star - \mu_\xi)\|^2$ pulls the average prediction away from $v^\star$ toward $v^\star - \mu_\xi$, introducing a squared mean bias $\|\mu_\xi\|^2$ relative to the anchor target velocity $v^\star$.
Second, the covariance term in \cref{eq:supp-cov} rewards tracking the donor shift.
On this fixed-anchor conditional slice, let $r(\eta) = \mathbb{E}_\eta[\xi - \mu_\xi \mid \widetilde{c}(\eta), \widetilde{q}_\tau(\eta)]$ denote the part of the centered target shift predictable from the $\eta$-dependent inputs.
By the tower property, $\mathbb{E}_\eta[r] = 0$ and $\mathbb{E}_\eta\langle r, \xi - \mu_\xi\rangle = \mathbb{E}_\eta\|r\|^2$.
A donor-invariant predictor ($\widehat{v}(\eta) = \mu_{\widehat{v}}$ almost surely) leaves the fluctuation term at $\mathbb{E}_\eta\|\xi - \mu_\xi\|^2$.
Setting $\widehat{v}(\eta) = \mu_{\widehat{v}} - r(\eta)$ keeps the same mean $\mu_{\widehat{v}}$ while reducing the fluctuation term in \cref{eq:supp-cov} to
\begin{equation}
    \mathbb{E}_\eta\big\|-r + (\xi - \mu_\xi)\big\|^2
    = \mathbb{E}_\eta\|\xi - \mu_\xi\|^2 - \mathbb{E}_\eta\|r\|^2.
    \label{eq:supp-anti-inv}
\end{equation}
Whenever $\xi$ is not mean-independent of $(\widetilde{c}(\eta), \widetilde{q}_\tau(\eta))$ so that $\mathbb{E}_\eta\|r\|^2 > 0$, \cref{eq:supp-anti-inv} upper-bounds the minimum achievable fluctuation loss strictly below $\mathbb{E}_\eta\|\xi - \mu_\xi\|^2$, establishing a suboptimality lower bound of $\mathbb{E}_\eta\|r\|^2 > 0$ against donor invariance on the fixed-anchor slice and driving the model to retain donor clutter.

\paragraph{Population Minimizer and Noise2Noise Condition.}
Across the full training distribution, let $z = (q_{\mathrm{a},\tau_{\mathrm{a}}},\allowbreak \widetilde{q}_{\mathrm{v},\tau_{\mathrm{v}}},\allowbreak \tau_{\mathrm{a}},\allowbreak \tau_{\mathrm{v}},\allowbreak h)$ denote the DiT input with $h = (\widetilde{c}, p, \ell)$, and let $z_{\mathrm{clean}} = (q_{\mathrm{a},\tau_{\mathrm{a}}},\allowbreak q_{\mathrm{v},\tau_{\mathrm{v}}},\allowbreak \tau_{\mathrm{a}},\allowbreak \tau_{\mathrm{v}},\allowbreak h)$ denote the corresponding donor-free flow input.
For either stream (suppressing $s$), because $w_s(\tau_s) > 0$ is measurable with respect to $z$, the weighted and unweighted $L^2$ objectives share the same unconstrained minimizer. By $L^2$ orthogonality of conditional expectation,
\begin{equation}
    \mathbb{E}\big\|\widehat{v}(z) - (v^\star - \xi)\big\|^2
    = \mathbb{E}\big\|\widehat{v}(z) - \mathbb{E}[v^\star - \xi \mid z]\big\|^2
    + \mathbb{E}\big\|(v^\star - \xi) - \mathbb{E}[v^\star - \xi \mid z]\big\|^2.
    \label{eq:supp-bayes}
\end{equation}
Because the second term does not depend on $\widehat{v}$, the unconstrained population minimizer given $z$ is $\widehat{v}_{\mathrm{opt}}(z) = \mathbb{E}[v^\star \mid z] - \mathbb{E}[\xi \mid z]$.
When $\widetilde{q}_{\mathrm{v},\tau_{\mathrm{v}}} = q_{\mathrm{v},\tau_{\mathrm{v}}}$ (so $z = z_{\mathrm{clean}}$), this minimizer coincides with the clean-path optimum $\mathbb{E}[v^\star \mid z_{\mathrm{clean}}]$ if and only if $\mathbb{E}[\xi \mid z_{\mathrm{clean}}] = 0$ almost surely~\cite{lehtinen2018noise2noise}.
Under separate encoding ($\xi_{\mathrm{a}} \equiv 0$, $\xi_{\mathrm{v}} \equiv 0$), both $\widetilde{q}_{\mathrm{v},\tau_{\mathrm{v}}} = q_{\mathrm{v},\tau_{\mathrm{v}}}$ and $\mathbb{E}[\xi \mid z_{\mathrm{clean}}] = 0$ hold identically in both streams.
For the video stream ($s=\mathrm{v}$) under full-clip mixing or single-pass joint encoding, the same draw $\eta$ enters $\widetilde{c}(\eta)$, $\widetilde{q}_{\mathrm{v},\tau_{\mathrm{v}}}(\eta) = q_{\mathrm{v},\tau_{\mathrm{v}}} + (1-\tau_{\mathrm{v}})\xi_{\mathrm{v}}(\eta)$, and $\xi_{\mathrm{v}}(\eta)$ together.
For every $\tau_{\mathrm{v}} < 1$, the noisy future token $\widetilde{q}_{\mathrm{v},\tau_{\mathrm{v}}}(\eta)$ both leaks $\xi_{\mathrm{v}}(\eta)$ into $\mathbb{E}[\xi_{\mathrm{v}} \mid z]$ (preventing $\mathbb{E}[\xi_{\mathrm{v}} \mid z] = 0$ almost surely) and shifts the conditioning input $z$ off the clean anchor flow path $z_{\mathrm{clean}}$, biasing the learned video velocity field away from the clean-path optimum $\mathbb{E}[v_{\mathrm{v}}^\star \mid z_{\mathrm{clean}}]$.

\paragraph{Cross-Stream Propagation Through Joint Attention.}
Action targets stay donor-free ($\xi_{\mathrm{a}} \equiv 0$), so the action stream obeys \cref{eq:supp-donor-free}, while its prediction $\widehat{v}_{\mathrm{a}}(\eta) = v_{\theta,\mathrm{a}}(q_{\mathrm{a},\tau_{\mathrm{a}}}, \widetilde{q}_{\mathrm{v},\tau_{\mathrm{v}}}(\eta), \tau_{\mathrm{a}}, \tau_{\mathrm{v}}, h(\eta))$ attends to the video tokens at every joint-attention layer.
Under leaked video encoding ($\xi_{\mathrm{v}} \neq 0$), $\widetilde{q}_{\mathrm{v},\tau_{\mathrm{v}}}(\eta) = q_{\mathrm{v},\tau_{\mathrm{v}}} + (1-\tau_{\mathrm{v}})\xi_{\mathrm{v}}(\eta)$ injects donor-shifted future tokens directly into action denoising while video gradients push shared representations to track $-\xi_{\mathrm{v}}(\eta)$, introducing an extra $\eta$-dependent shift absent in unblended test rollouts.
Separate encoding enforces $\xi_{\mathrm{v}} \equiv 0$, keeping both the video targets and the noisy video context donor-free for both streams.

\section{Appearance Perturbation Hyperparameters and Pseudocode}
\label{sec:supp-appearance}

\begin{table}[!htbp]
    \centering
    \caption{\textbf{Visual perturbation taxonomy and exact hyperparameters.}
        Clip-coherent operators share sampled parameters across all $T=9$ frames of $\bar{X}_i$ to preserve temporal consistency, whereas cross-scene RGB mixing perturbs only the separately encoded current frame $\widetilde{x}_{i,0}$. All perturbations are disabled at evaluation.}
    \label{tab:supp-aug-params}
    \small
    \renewcommand{\arraystretch}{1.12}
    \setlength{\tabcolsep}{8pt}
    \begin{tabularx}{\textwidth}{@{}lX@{}}
        \toprule
        \textbf{Operator} & \textbf{Hyperparameters and scope}                                                                                                                                                                                                                                                                        \\
        \midrule
        Color jitter      & Brightness, contrast, saturation $0.2$, hue $0$ (clip-coherent baseline transform).                                                                                                                                                                                                                       \\[2.5pt]
        ClipAug           & Prob.\ $0.8$, uniform choice over \texttt{color\_only} (brightness/contrast/saturation $0.1$, hue $0.02$, gamma $[0.9,1.1]$, exposure $[-0.1,0.1]$\,EV), \texttt{corrupt\_only} (Gaussian noise std $0.01$ on $[0,1]$, crop $[0.95,1.0]$ resized, rotation $\pm 3^\circ$, fill $0.5$), and \texttt{both}. \\[2.5pt]
        Photo             & \texttt{timm} 1.0.29 \texttt{rand-m5-n2-p0.5} ($N{=}2$, $M{=}5$, op prob.\ $0.5$) over AutoContrast, Equalize, SharpnessIncreasing, PosterizeIncreasing, SolarizeIncreasing.                                                                                                                              \\[2.5pt]
        RGB mixing        & Local-microbatch cyclic shift $d(i)=(i-1)\bmod B$, unscheduled $\alpha_i\sim\mathcal{U}(0,0.4)$ shared across the 3-view current tile, separate VAE pass.                                                                                                                                                 \\[2.5pt]
        Cue-degrading     & Independent additions to RGB + ClipAug: Blur ($p{=}0.5$, $5{\times}5$, $\sigma\in[0.1,2.0]$), Erasing ($p{=}0.5$, area $[0.02,0.10]$, aspect $[0.3,3.3]$, fill $127$), Grayscale ($p{=}0.2$).                                                                                                             \\[2.5pt]
        Latent mixing     & Current-frame VAE latents, signed weight $[-0.4,0.4]$, 50\% patch mask decaying linearly from 10\% to 80\% of training.                                                                                                                                                                                   \\
        \bottomrule
    \end{tabularx}
\end{table}

\Cref{tab:supp-aug-params} lists every visual perturbation operator evaluated in \cref{tab:full50-appearance,tab:full50-supervision}, and \cref{fig:supp-pseudocode} outlines one ReCAST-WAM training step.
The pipeline separates two distinct perturbation roles.
Clip-coherent transforms (color jitter, ClipAug, and photometric RandAugment~\cite{cubuk2020randaugment}, \emph{Photo}) replay a single sampled parameter set across all $T=9$ frames of $\bar{X}_i$, diversifying illumination and color while preserving frame-to-frame motion cues.
Cross-scene RGB mixing acts solely on the current tiled frame $\bar{x}_{i,0}$ using the pre-mix donor $\bar{x}_{d(i),0}$ from the same GPU's local microbatch (\texttt{roll(1)} pairing) with weight $\alpha_i \sim \mathcal{U}(0, 0.4)$, introducing structured foreground clutter while preserving scaled anchor geometry.
Because future video latents come from the unmixed clip $\bar{X}_i$ and $\widetilde{x}_{i,0}$ passes through a separate frozen-VAE call (\cref{fig:supp-pseudocode}), future video targets, actions, proprioception, and masks stay invariant to donor blending with zero added parameters or test-time latency.

On OpenWAM (\cref{tab:full50-appearance}), cumulative stages retain baseline color jitter and add condition-only RGB mixing, ClipAug, and \emph{Photo} in sequence.
On Fast-WAM (\cref{tab:full50-supervision}), whose baseline applies only resize and normalization, RGB + ClipAug adds ClipAug and condition-only RGB mixing, while both full ReCAST-WAM (anchor targets) and the mixed-target ablation share the same color jitter, ClipAug, and \emph{Photo} chain and differ only in whether RGB mixing enters future video targets (applying frame-aligned full-clip mixing $\widetilde{X}_i$ while retaining the same single-frame condition latent $\widetilde{c}_i$, as detailed in \cref{sec:supp-variance}).
Across transfer setups, physical OpenWAM checkpoints replace standalone color jitter with ClipAug's built-in color/gamma/exposure branch alongside \emph{Photo} and condition-only RGB mixing (\cref{sec:supp-physical-attn}), whereas InternW0-$\Delta$ retains its native clip-level color, domain, and camera jitter before adding ClipAug, \emph{Photo}, and condition-only RGB mixing (\cref{sec:supp-protocol}).
Gaussian blur, random patch erasing, and grayscale conversion run as independent branches atop RGB + ClipAug, where each operator degrades fine edges, small targets, or color identity needed for manipulation, while latent-space mixing uses its full signed-coefficient and linear mask-decay schedule.

\begin{figure}[!htbp]
    \centering
    \begingroup
    \definecolor{CodeBg}{HTML}{F8FAFC}
    \definecolor{CodeRule}{HTML}{CBD5E1}
    \definecolor{CodeLn}{HTML}{94A3B8}
    \definecolor{CodeKw}{HTML}{5B2C8D}
    \definecolor{CodeFn}{HTML}{1B5E99}
    \definecolor{CodeCm}{HTML}{0E746D}
    \definecolor{CodeNum}{HTML}{B45309}
    \definecolor{CodeInk}{HTML}{0F172A}
    \newcommand{\ckw}[1]{\textcolor{CodeKw}{\textbf{#1}}}
    \newcommand{\cfn}[1]{\textcolor{CodeFn}{#1}}
    \newcommand{\ccm}[1]{\textcolor{CodeCm}{#1}}
    \newcommand{\cnum}[1]{\textcolor{CodeNum}{#1}}
    \newcommand{\cln}[1]{\textcolor{CodeLn}{#1}}
    \newcommand{\cind}{\hspace{2em}}
    \setlength{\fboxsep}{8pt}
    \setlength{\fboxrule}{0.6pt}
    \fcolorbox{CodeRule}{CodeBg}{%
        \begin{minipage}{\dimexpr\linewidth-2\fboxsep-2\fboxrule\relax}
            {\normalfont\small\color{CodeInk}\textbf{Input:} clip $X\,[B, T, 3, H_{\mathrm{img}}, W_{\mathrm{img}}]$, action chunk $U$, proprioception $p$, language $\ell$, masks $m_{\mathrm{img}}, m_{\mathrm{act}}$\par}
            \vspace{4pt}{\color{CodeRule}\hrule height 0.5pt}\vspace{5pt}
            \color{CodeInk}\small\fontencoding{T1}\fontfamily{zi4}\selectfont
            \renewcommand{\arraystretch}{1.20}
            \begin{tabular}{@{}r@{\hspace{9pt}}l@{\hspace{12pt}}l@{}}
                \cln{1}  & X\_bar = \cfn{clip\_aug}(X)                                                                        & \ccm{\# 1. ColorJitter, ClipAug, Photo (over T)}            \\[3pt]
                \cln{2}  & \ckw{with} torch.\cfn{no\_grad}():                                                                 & \ccm{\# \phantom{1. }Frozen causal 3D VAE encoding}         \\
                \cln{3}  & \cind Z\_plus = VAE.\cfn{encode}(X\_bar)[:, \cnum{1}:]                                             & \ccm{\# 2. Donor-free future video targets}                 \\[3pt]
                \cln{4}  & \cind x0 = X\_bar[:, \cnum{0}]                                                                     & \ccm{\# 3. Current tiled frame (unmixed anchor)}            \\
                \cln{5}  & \cind x0\_d = torch.\cfn{roll}(x0, shifts=\cnum{1}, dims=\cnum{0})                                 & \ccm{\# \phantom{1. }Cyclic local-microbatch donor pairing} \\
                \cln{6}  & \cind alpha = torch.\cfn{rand}(B, \cnum{1}, \cnum{1}, \cnum{1}) * \cnum{0.4} * \cfn{valid}(m\_img) & \ccm{\# \phantom{1. }Unscheduled U(0, 0.4), zero if padded} \\
                \cln{7}  & \cind x0\_mix = (\cnum{1.0} - alpha) * x0 + alpha * x0\_d                                          & \ccm{\# \phantom{1. }Condition-only RGB mixing on frame 0}  \\[3pt]
                \cln{8}  & \cind c\_tilde = VAE.\cfn{encode}(x0\_mix[:, \ckw{None}])                                          & \ccm{\# 4. Separate frame-0 pass (no leakage)}              \\[3pt]
                \cln{9}  & q\_a, v\_a\_gt = \cfn{flow\_noise}(\cfn{norm}(U), tau\_a, eps\_a)                                  & \ccm{\# 5. Anchor action flow state and velocity}           \\
                \cln{10} & q\_v, v\_v\_gt = \cfn{flow\_noise}(Z\_plus, tau\_v, eps\_v)                                        & \ccm{\# \phantom{1. }Anchor video flow state and velocity}  \\
                \cln{11} & v\_a, v\_v = \cfn{DiT}(q\_a, q\_v, tau\_a, tau\_v, c\_tilde, p, l)                                 & \ccm{\# \phantom{1. }Joint dual-stream velocity prediction} \\
                \cln{12} & loss = \cfn{mse}(v\_a, v\_a\_gt, m\_act) + \cfn{mse}(v\_v, v\_v\_gt)                               & \ccm{\# \phantom{1. }Equal-weight loss (w\_a = w\_v = 1.0)} \\
            \end{tabular}
        \end{minipage}%
    }
    \endgroup
    \caption{\textbf{One ReCAST-WAM training step in PyTorch-style pseudocode.}
        Donor-free future latents $Z^{+}$ are encoded from the unmixed clip $\bar{X}$ before a separate frozen-VAE pass encodes the donor-mixed current frame $\widetilde{x}_{0}$, preventing temporal leakage with zero test-time overhead. Here \texttt{valid(m\_img)} broadcasts to $[B,1,1,1]$ and zeroes $\alpha$ when $B{=}1$ or either anchor/donor frame~0 is padded, while \texttt{m\_act} masks inactive action channels and padded steps.}
    \label{fig:supp-pseudocode}
\end{figure}

\section{Additional Ablation Details, Compute Overhead, and Limitations}
\label{sec:supp-structural}

\paragraph{Scaled Beta Weight Parameterization.}
In \cref{tab:encoding-weight}, the \emph{scaled Beta} variant changes only the mixing-weight law via
\begin{equation}
    \rho\sim\mathcal{U}(0,1),\qquad
    \alpha=0.4\sin^2\!\left(\frac{\pi \rho}{2}\right),
    \label{eq:supp-scaled-beta}
\end{equation}
so that $\alpha/0.4\sim\mathrm{Beta}(0.5,0.5)$ with continuous density on $(0,0.4)$.
Both $\mathcal{U}(0,0.4)$ and \cref{eq:supp-scaled-beta} share support $[0,0.4]$ and mean $0.2$, yet $\mathrm{Beta}(0.5,0.5)$ concentrates samples near $0$ (nearly unmixed) and $0.4$ (heavy overlay), undersampling intermediate blending ratios where target and distractor textures coexist with intact object geometry.

\paragraph{Joint and Current-Only Prediction.}
In \cref{tab:full50-supervision}, the current-only variant removes future frame loading, future latent tokens, and the video flow loss, while action gradients still update the visual DiT through mutual attention and inference runs an action-only loop.
ReCAST-WAM improves randomized performance under both predictive setups, and task-wise comparison shows that joint video--action modeling produces larger random-scene gains on most tasks (31 of 50, with 1 tie).
This confirms that donor-free future video prediction provides dense spatiotemporal variance regularization to shared visual representations, reinforcing action learning beyond current-frame conditioning alone.

\paragraph{Mean-Calibrated Motion-Modulated Mixing.}
In \cref{tab:full50-supervision}, \emph{mean-calibrated mixing} samples $\alpha_i \sim \mathcal{U}(0, 0.4)$ and applies a per-camera, mean-preserving spatial modulation (strength 0.25) computed from start-to-end RGB differences within the anchor window.
Regions with larger pixel motion receive lower donor weight, while static pixels receive higher weight to hold the frame mean at $\alpha_i$.
Before contact, stationary receptacles, support surfaces, and ungrasped target objects show minimal pixel change.
Inverse-motion weighting therefore concentrates donor clutter on static task goals while under-regularizing active workspace regions, explaining why simple uniform scalar blending performs better under scene randomization ($+3.02\%$, 32/13/5, paired $t_{49}=2.82$, $p=6.8{\times}10^{-3}$).

\subsection{Limitations, Failure Modes, and Compute Overhead}
\label{sec:supp-limitations}
\begin{itemize}
    \item \emph{Measured training overhead and zero inference cost.} Separate frame-0 encoding adds one frozen single-frame VAE forward pass under \texttt{torch.no\_grad()} per microbatch. Across matched 8-GPU OpenWAM clean-50 runs, it adds $+3.8\%$--$4.2\%$ wall-clock training time ($19.53$--$19.61$\,h compared to $18.82$\,h for single-pass joint encoding) and zero peak VRAM overhead ($41.36$\,GiB in both), with no extra parameters or test-time latency.
    \item \emph{Clean-scene precision trade-offs and stage attribution.} Stage-by-stage breakdowns (\cref{tab:per-task-clean-primary,tab:per-task-random-primary}) show that our core \emph{condition-only RGB mixing} stage alone preserves nominal accuracy (88.44\%$\to$87.64\% clean, $+18.68\%$ random) and improves both modes on \texttt{place\_can\_basket} (65\%$\to$71\% clean, 35\%$\to$52\% random) and \texttt{open\_laptop} (94\%$\to$95\% clean, 38\%$\to$69\% random). Clean-mode drops arise instead in the optional downstream appearance stages: \emph{ClipAug}'s $[0.95,1.0]$ crop and $\pm 3^\circ$ rotation mildly perturb OpenWAM's 20-D absolute EEF alignment on \texttt{place\_can\_basket} (71\%$\to$47\%) and \texttt{open\_laptop} (95\%$\to$65\%), while \emph{Photo}'s high-contrast tonal operations (Posterize/Solarize) degrade thin edges and specular hinges on \texttt{place\_can\_basket} (47\%$\to$27\%, and 24\%$\to$12\% on Fast-WAM in \cref{tab:per-task-clean-additional}) and \texttt{open\_microwave} (49\%$\to$26\%, whereas Fast-WAM already drops 30\%$\to$0\% at \texttt{RGB+C}).
    \item \emph{Scope of ablations.} Mixing-ceiling ablations test $\alpha_{\max}\in\{0.1,0.2,0.3,0.4\}$, and the InternW0-$\Delta$ transfer evaluates the official released RoboTwin checkpoint under the matched 100-episode local protocol while applying minimal-invasion current-frame RGB mixing; extending consistent condition-only donor mixing to InternW0-$\Delta$'s historical memory frames (anchor/recent) and VLM stream---while keeping future targets donor-free---to further suppress static-background shortcuts remains a promising direction for future work.
\end{itemize}

\section{Physical and Attention Diagnostic Protocols}
\label{sec:supp-physical-attn}

\begin{table}[!htbp]
    \centering
    \caption{\textbf{Matched real-world fine-tuning protocol for OpenWAM and ReCAST-WAM.}
        On each platform, OpenWAM and ReCAST-WAM share identical initialization, multi-task splits, action parameterization, and training schedules, isolating visual augmentation as the sole difference.}
    \label{tab:supp-physical-train}
    \footnotesize
    \renewcommand{\arraystretch}{1.08}
    \setlength{\tabcolsep}{8pt}
    \begin{tabular}{lcc}
        \toprule
        \textbf{Parameter}                        & \textbf{Franka (single-arm)}          & \textbf{Dual-Piper (bimanual)}                   \\
        \midrule
        Initialization                            & OpenWAM-$\alpha$ (step 154,000)       & OpenWAM-$\alpha$ (step 154,000)                  \\
        Demo rate / train--val split              & 30\,Hz / $\approx$95\% train, 5\% val & 30\,Hz / $\approx$95\% train, 5\% val            \\
        Sampling strategy                         & Task-balanced ($\le$50 ep./task/pass) & Full-epoch shuffle                               \\
        Training budget / deployed ckpt.          & 20,000 upd.\ / final (20,000)         & 5 epochs (28,520 upd.) / final (28,520)          \\
        GPUs / microbatch / grad.\ accum.         & 8 / 16 / 1                            & 8 / 16 / 1                                       \\
        Effective global batch / random seed      & 128 / 42                              & 128 / 42                                         \\
        \midrule
        Optimizer / LR schedule                   & AdamW, $10^{-4}\!\to\!10^{-6}$ cosine & AdamW, $10^{-4}\!\to\!10^{-6}$ cosine            \\
        Linear warm-up / weight decay             & 5\% / 0.01                            & 5\% / 0.01                                       \\
        Adam ($\beta_1, \beta_2$) / max grad norm & (0.9, 0.95) / 1.0                     & (0.9, 0.95) / 1.0                                \\
        Flow loss weights / schedule shift        & 1.0 (video), 1.0 (action) / 5.0       & 1.0 (video), 1.0 (action) / 5.0                  \\
        Precision / distributed sharding          & BF16 / DeepSpeed ZeRO-2               & BF16 / DeepSpeed ZeRO-2                          \\
        \midrule
        Active DoF / 80-D indices                 & 8 DoF (7 joint + 1 gripper) / 0--7    & 14 DoF ($2{\times}6$ joint + 2 grippers) / 0--13 \\
        RGB views / tiled resolution              & 3 RGB views / $384\times 320$         & 3 RGB views / $384\times 320$ (depth unused)     \\
        Window (states / actions / frames)        & 33 / 32 (16 executed) / 9             & 33 / 32 (16 executed) / 9                        \\
        \bottomrule
    \end{tabular}
\end{table}

\begin{table}[!htbp]
    \centering
    \caption{\textbf{Evaluated real-world manipulation tasks, demonstration counts, and instructions.}
        Every prompt prepends the unified prefix ``\texttt{A video recorded from a robot's point of view executing the following instruction:}'' followed by a single space and the task instruction below.}
    \label{tab:supp-physical-prompts}
    \footnotesize
    \renewcommand{\arraystretch}{1.08}
    \setlength{\tabcolsep}{10pt}
    \begin{tabular}{lccl}
        \toprule
        \textbf{Task}                  & \textbf{Platform} & \textbf{Demos} & \textbf{Task instruction}                              \\
        \midrule
        Daikon (\emph{pick daikon})    & Franka            & 103            & \texttt{Pick up the daikon and place it on the plate.} \\
        Cube (\emph{stack cube})       & Franka            & 104            & \texttt{Stack one cube on top of another cube.}        \\
        Mouse (\emph{mouse placement}) & Dual-Piper        & 204            & \texttt{Place the mouse on the mouse pad.}             \\
        Trash (\emph{trash disposal})  & Dual-Piper        & 201            & \texttt{Put the trash into the bin.}                   \\
        \bottomrule
    \end{tabular}
\end{table}

\paragraph{Real-World Training, Prompts, and Augmentation Recipes.}
On both platforms, OpenWAM and ReCAST-WAM initialize from OpenWAM-$\alpha$ (step 154,000) and train as multi-task policies on 30\,Hz teleoperated demonstrations under identical architectures, splits, and optimization budgets (\cref{tab:supp-physical-train}), deploying the final checkpoint on each platform (step 20,000 on Franka and step 28,520 on Dual-Piper, with checkpoints saved every 2,000 updates).
All compared policies on each platform train on the same multi-task demonstration pool, which includes platform-specific auxiliary tasks that expand cross-scene visual diversity for in-batch donor mixing. On Franka, this covers 3 tasks totaling 257 demonstrations (the two evaluated tasks plus 50 demonstrations of an auxiliary \emph{erase X} task), and on Dual-Piper, 5 tasks totaling 1,002 demonstrations (the two evaluated tasks plus three 199-episode auxiliary tasks: \emph{put charger into basket}, \emph{put pen into pencil case}, and \emph{stack bowls}).
OpenWAM's training pipeline reserves roughly 5\% of episodes per task for validation under seed 42, leaving 97 training episodes for \emph{pick daikon}, 98 for \emph{stack cube} (and 47 for \emph{erase X}), 194 for \emph{mouse placement}, and 192 for \emph{trash disposal}.
Each real-world prompt concatenates the unified prefix ``\texttt{A video recorded from a robot's point of view executing the following instruction:}'' with a single space and the task instruction in \cref{tab:supp-physical-prompts}.

Both platforms tile three RGB views onto $384\times 320$ frames with 9 subsampled frames per 33-step window, leaving Dual-Piper depth channels unused.
Franka places the head camera across the top row and the wrist and side cameras in the bottom quadrants, whereas Dual-Piper places the head camera across the top row and the left and right wrist cameras in the bottom quadrants.
Franka maps 8-DoF joint positions and recorded joint-target/gripper controls to indices 0--7 of the 80-dimensional interface, while Dual-Piper maps 14-DoF bimanual joint positions and position-controlled gripper commands to indices 0--13.
Both apply dataset-level min--max normalization and mask inactive dimensions and tail padding.
On Franka, each pass samples up to 50 episodes per task without replacement to keep task frequencies balanced across frame windows, whereas Dual-Piper shuffles and traverses all training windows each epoch.
Physical OpenWAM baselines use standalone default color jitter ($0.2$ brightness, contrast, and saturation, hue $0$), whereas physical ReCAST-WAM checkpoints replace standalone color jitter with clip-coherent ClipAug (probability $0.8$, which incorporates its own color-jitter, gamma, and exposure branch), photometric RandAugment, and separately encoded condition-only RGB mixing ($\alpha_i\sim\mathcal{U}(0,0.4)$ via local-microbatch cyclic pairing).

\paragraph{$\pi_{0.5}$ Baseline Fine-Tuning.}
On both platforms, $\pi_{0.5}$~\cite{pmlr-v305-black25a} runs full-parameter BF16 fine-tuning from \texttt{pi05\_base} (PaliGemma-2B + Gemma-300M) on the same multi-task demonstrations under seed 42, using $224\times 224$ three-view RGB inputs, discrete state tokens, and 32-D q01--q99 quantile-normalized actions with the prompts in \cref{tab:supp-physical-prompts}.
Franka matches OpenWAM's task-balanced sampling, batch size 128, training budget, and AdamW cosine schedule (\cref{tab:supp-physical-train}), while Dual-Piper matches the 5-epoch full-shuffle budget under the official \texttt{pi05\_base} cosine schedule.
Both deploy 32-step action chunks, executing 16 steps over 10 denoising steps.

\paragraph{Real-World Evaluation Protocol.}
Physical evaluations cover single-arm Franka (\emph{pick daikon}, \emph{stack cube}) and bimanual Dual-Piper (\emph{mouse placement}, \emph{trash disposal}) with 10 rollouts per policy, task, and difficulty across OpenWAM, $\pi_{0.5}$~\cite{pmlr-v305-black25a}, and ReCAST-WAM (\cref{tab:physical,fig:realworld}). Hardware communication drops or safety stops, if any, are excluded before scoring and re-run from the matched reset.
All three policies predict 32-step action chunks (\texttt{action\_horizon=32}) over 10 denoising steps and execute the first 16 actions before re-observing.
Automated zero-pose resets and recorded three-view reference layouts align initial object and distractor placements across policies.
Easy trials use the nominal training tabletop and receptacle layouts with varied object poses (including standard multi-object produce present during \emph{pick daikon} demonstrations).
Hard trials introduce unseen foreground distractors, swapped receptacles, and altered support surfaces: a wood-grain tabletop, yellow plate, wooden blocks, trays, and denser produce around the daikon (\emph{pick daikon}), a red plate beneath the base cube with surrounding produce (\emph{stack cube}), crumpled paper balls around the mouse (\emph{mouse placement}), and a swapped bin paired with an added mouse pad near or beneath the trash (\emph{trash disposal}).
End-to-end completion requires stably placing the daikon on the plate, stacking the upper cube stably atop the base cube, placing the mouse onto the mouse pad, or depositing all five trash items inside the bin.
On Franka \emph{stack cube}, both ReCAST-WAM and $\pi_{0.5}$ score one trial (10\%) higher on Hard than Easy, within single-trial binomial variance over 10 rollouts. Visually, the added red plate increases contrast against the dark tabletop for ReCAST-WAM and $\pi_{0.5}$ while diverting OpenWAM's attention onto the rim.
For Dual-Piper stage progress (reported as percentages in \cref{tab:physical}), \emph{mouse placement} is a single-stage task with no partial credit (0\% or 100\% per trial, matching task completion), whereas \emph{trash disposal} awards 20\% for each of the five trash items placed into the bin (100\% upon full completion), averaged over the 10 trials.

\paragraph{Physical and Simulation Attention Diagnostics.}
\Cref{fig:real-attention} shows offline cross-modal attention overlays on recorded hard physical rollout frames for Franka (\emph{pick daikon}, \emph{stack cube}) and Dual-Piper (\emph{mouse placement}, \emph{trash disposal}), paired with each baseline failure outcome.
Both checkpoints receive identical three-view RGB observations, training instructions, raw all-zero reference proprioception (normalized with each checkpoint's training statistics), and generation seed 42. We extract post-RoPE attention from action queries 0--23 to all 120 current visual tokens at terminal denoising step~9 without per-view renormalization, using paired per-row linear color scales and matched (0-indexed) task-object heads: \emph{pick daikon} layer~29, head~12 (main top view), \emph{stack cube} layer~24, head~22 (side view), \emph{mouse placement} layer~23, head~20 (right-wrist view), and \emph{trash disposal} layer~6, head~13 (right-wrist view).
In \cref{fig:attention-paired}, both OpenWAM checkpoints receive identical replayed random-scene RGB observations, recorded proprioception, instructions, and generation seed 42 at chunk index 0 with history reset.
We visualize layer~7, head~14 at terminal denoising step 9 (averaged over action queries 0--23 and normalized over the 80 head-camera spatial tokens on the $8\times 10$ top-view grid), selected post-hoc on \texttt{lift\_pot} (seed 100007) and held fixed across \texttt{place\_dual\_shoes} (seed 100002) and \texttt{move\_can\_pot} (seed 100000).
All heatmaps share a single power-law display normalization ($\gamma = 1.65$, range $[0, 17.80\%]$).
Under identical observations and noise seeds, ReCAST-WAM concentrates 80\% of head-camera attention mass onto a tighter subset of the 80 head-camera tokens (\cref{tab:attention-support}), avoiding the distractor-induced stalls that cause OpenWAM to time out across all three matched cases.

\input{arxiv/data/attention_results}

\paragraph{Multi-Task Full-Head Simulation and Recorded-Proprioception Verification.}
To verify that the localization trends in \cref{fig:real-attention,fig:attention-paired} are neither head-selected nor artifacts of zero-state reference inputs, we run two full-network (all 30 layers $\times$ 24 heads $=$ 720 heads) quantitative audits (\cref{tab:supp-multitask-attn}).
First, in simulation, we collect 100 verified successful randomized episodes and 50 clean episodes across the ten representative tasks from \cref{tab:factors} (10 random and 5 clean seeds per task) together with pixel-exact RoboTwin~2.0 actor segmentation masks separating \emph{task objects}, \emph{robot arms}, \emph{clutter}, and \emph{background}.
Across all 720 heads and all 120 three-view tokens on the 100 randomized episodes, ReCAST-WAM reduces 80\%-mass support $K_{80}$ from $47.71$ to $44.49$ ($-3.23$ tokens, lower on 100/100 episodes, paired $t_{99}=-25.51$, $p=2.6{\times}10^{-45}$) and lowers spatial entropy from $3.678$ to $3.393$ nats ($-0.285$, 100/100 episodes, $t_{99}=-37.01$, $p=8.7{\times}10^{-60}$), keeping entropy invariant between clean ($3.395$) and randomized ($3.393$) scenes whereas OpenWAM degrades from $3.466$ to $3.678$.
On the 80 head-camera tokens, because Wan2.2 DiT concentrates a strong attention sink on the top-left token $(0,0)$ in middle and late layers, \cref{tab:supp-multitask-attn} reports both raw and sink-excluded distributions across all 720 heads, layer depth bands, and the fixed \cref{fig:attention-paired} probe head (\texttt{L7/H14}).
Excluding the sink token across all 720 heads, ReCAST-WAM raises task-object attention mass by $+36.1\%$ relative ($4.71\%\!\to\!6.41\%$, 97/100 episodes), raises foreground (robot $+$ object) mass on 100/100 episodes ($6.57\%\!\to\!8.80\%$), lowers clutter mass ($14.79\%\!\to\!13.45\%$, 90/100 episodes), and increases the area-normalized object-to-clutter attention density ratio from $1.00$ (no preference over clutter) to $1.52$ (90/96 episodes with visible head-camera clutter, $t_{95}=18.56$, $p=2.3{\times}10^{-33}$; foreground-to-clutter density rises from $1.19$ to $1.78$ on 96/96 episodes).
These gains persist across early (L0--L9), middle (L10--L19), and late (L20--L29) layers as well as on the fixed \cref{fig:attention-paired} head (\texttt{L7/H14}: object-to-clutter density $4.30$ vs.\ $1.41$, 91/96 episodes), confirming that \cref{fig:attention-paired} reflects a network-wide shift.
Second, on real-world Franka hard-scene frames, replacing the all-zero reference state with the exact recorded 8-DoF joint proprioception reproduces the full-720-head concentration on both tasks (\emph{pick daikon}: $K_{80}$ $48.46\!\to\!45.94$, entropy $3.811\!\to\!3.522$; \emph{stack cube}: $K_{80}$ $43.76\!\to\!41.24$, entropy $3.666\!\to\!3.396$).
Under true proprioception, the \cref{fig:real-attention} heads preserve a $4.28\times$ target-box ratio on \emph{pick daikon} (\texttt{L29/H12}: $2.99\%\!\to\!12.80\%$, cosine $0.877$ vs.\ zero-state) and $3.24\times$ on \emph{stack cube} (\texttt{L24/H22}: $0.043\%\!\to\!0.140\%$, while mid-grasp joint conditioning shifts peak side-view cube attention to \texttt{L28/H13} at $16.83\times$, $0.18\%\!\to\!3.09\%$).
Dual-Piper rollout archives logged RGB frames without proprioceptive traces; auditing all 720 heads under the zero-state reference confirms that ReCAST-WAM places higher target-region mass than OpenWAM on a majority of heads on both tasks (395/720 on \emph{mouse placement} and 424/720 on \emph{trash disposal}).

\begin{table}[!htbp]
    \centering
    \footnotesize
    \caption{\textbf{Full-network (all 720 heads) GT-mask attention audit across 100 matched randomized episodes (10 RoboTwin~2.0 tasks $\times$ 10 seeds).} Using pixel-exact simulator actor segmentation masks at $t=0$ (identical RGB, proprioception, prompt, and seed 42; terminal step~9), we report head-camera attention mass on target objects (\textbf{Obj.}), robot $+$ target foreground (\textbf{FG}), and tabletop distractors (\textbf{Clut.}), the area-normalized object-to-clutter density ratio (\textbf{Obj./Clut.}, over the 96 episodes with visible head-camera clutter), and 80\%-mass token support ($K_{80}$). \emph{No-sink} removes the top-left $(0,0)$ attention sink and renormalizes the remaining 79 head-camera tokens. Across every depth band and all 720 heads, ReCAST-WAM concentrates attention on task-relevant geometry while suppressing clutter (all bolded gains $p < 0.002$, and $p < 10^{-14}$ for all 720 no-sink heads and \texttt{L7/H14}, paired $t$-test).}
    \label{tab:supp-multitask-attn}
    \renewcommand{\arraystretch}{1.08}
    \setlength{\tabcolsep}{4.8pt}
    \begin{tabular}{lcccccccccc}
        \toprule
        & \multicolumn{2}{c}{\textbf{Obj.\ Mass (\%) $\uparrow$}} & \multicolumn{2}{c}{\textbf{FG Mass (\%) $\uparrow$}} & \multicolumn{2}{c}{\textbf{Clut.\ Mass (\%) $\downarrow$}} & \multicolumn{2}{c}{\textbf{Obj./Clut.\ $\uparrow$}} & \multicolumn{2}{c}{\textbf{$K_{80}$ $\downarrow$}} \\
        \cmidrule(lr){2-3}\cmidrule(lr){4-5}\cmidrule(lr){6-7}\cmidrule(lr){8-9}\cmidrule(l){10-11}
        \textbf{Head Scope (Random, $N{=}100$)} & \textbf{Base} & \textbf{Ours} & \textbf{Base} & \textbf{Ours} & \textbf{Base} & \textbf{Ours} & \textbf{Base} & \textbf{Ours} & \textbf{Base} & \textbf{Ours} \\
        \midrule
        All 720 heads (raw, 80 tok.)        & 3.45 & \textbf{4.04}  & 4.74 & \textbf{5.33}  & 15.95 & 15.96          & 0.76 & \textbf{0.96} & 32.71 & \textbf{30.47} \\
        \rowcolor{ReCASTMauveBg}
        All 720 heads (no-sink)             & 4.71 & \textbf{6.41}  & 6.57 & \textbf{8.80}  & 14.79 & \textbf{13.45} & 1.00 & \textbf{1.52} & 41.48 & \textbf{40.81} \\
        Early layers L0--L9 (no-sink)       & 4.99 & \textbf{5.79}  & 6.30 & \textbf{7.10}  & 15.95 & 15.84          & 0.95 & \textbf{1.12} & 46.81 & \textbf{46.64} \\
        Middle layers L10--L19 (no-sink)    & 4.46 & \textbf{6.55}  & 7.08 & \textbf{9.94}  & 13.67 & \textbf{11.95} & 1.07 & \textbf{1.88} & 35.91 & \textbf{34.65} \\
        Late layers L20--L29 (no-sink)      & 4.68 & \textbf{6.89}  & 6.32 & \textbf{9.36}  & 14.76 & \textbf{12.58} & 0.98 & \textbf{1.74} & 41.73 & \textbf{41.13} \\
        \midrule
        \Cref{fig:attention-paired} probe \texttt{L7/H14} (raw) & 7.84 & \textbf{14.47} & 9.74 & \textbf{15.94} & 17.47 & \textbf{11.93} & 1.41 & \textbf{4.30} & 42.22 & \textbf{35.13} \\
        \bottomrule
    \end{tabular}
\end{table}

\section{Scene-Factor Per-Task and Seed-Matched Results}
\label{sec:supp-factors}

Strict seed-matched filtering confirms the attribution trends across ten representative high-gap tasks spanning picking, placement, rotation, and tool-use families from \cref{tab:factors} (\cref{tab:factor-strict}).
Restricting the 200 rollouts per condition to pairs sharing task, shift factor, accepted simulator seed, instruction text, and initial poses retains 189 to 193 matched pairs per condition with the same factor profile (the 7--11 excluded episodes per condition arise from independent simulator seed rejection during scene generation and 0--3 stochastic instruction mismatches).
Across tasks (\cref{tab:factor-tasks}), lighting and height shifts stay near ceiling for both policies, showing that color jitter and multi-view geometry already handle illumination and vertical offsets.
Gains concentrate on background swaps, clutter, and combined shifts, especially on subtle targets (\texttt{rotate\_qrcode}, \texttt{move\_can\_pot}, \texttt{move\_stapler\_pad}, and \texttt{lift\_pot}) where OpenWAM degrades sharply while ReCAST-WAM stays reliable.

\input{arxiv/data/factor_strict_pairs}
\input{arxiv/data/factor_per_task}

\section{Real-World Rollout Comparisons}
\label{sec:supp-rollout-comparisons}

\begin{figure}[!htbp]
    \centering
    \includegraphics[width=\linewidth]{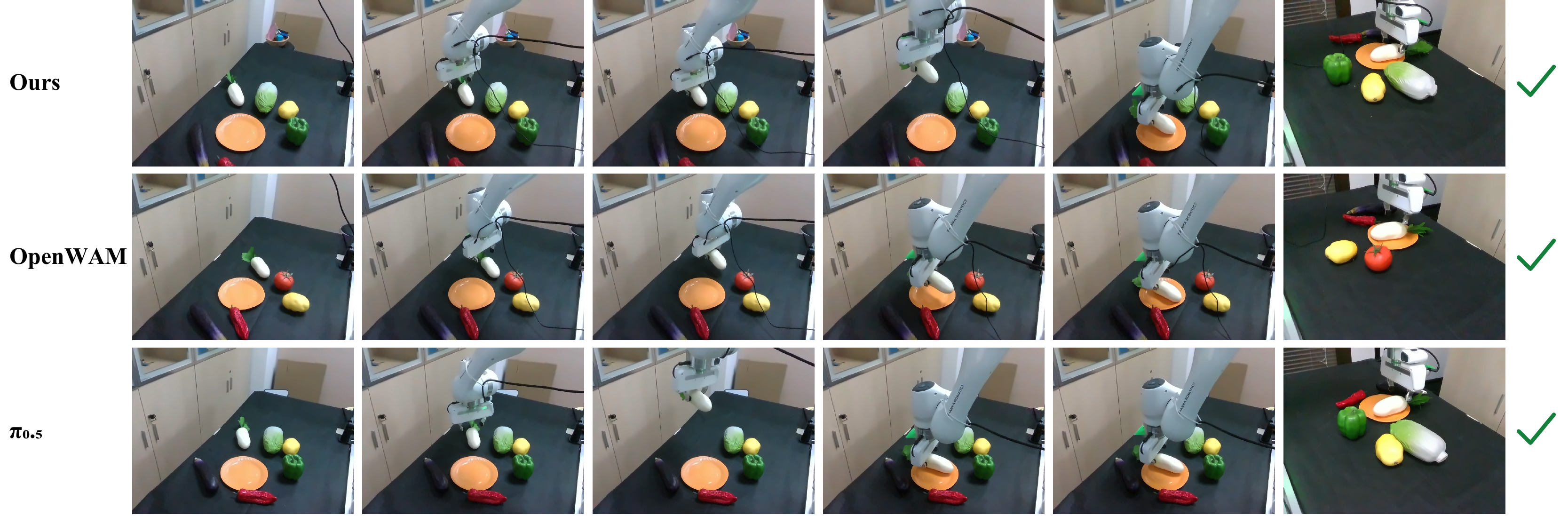}
    \caption{\textbf{Franka: pick daikon in easy scenes.} Independent rollouts read left to right across the three policies, with an alternate terminal view in the final column.}
    \label{fig:qual_franka_pick_daikon_easy}
\end{figure}

\begin{figure}[!htbp]
    \centering
    \includegraphics[width=\linewidth]{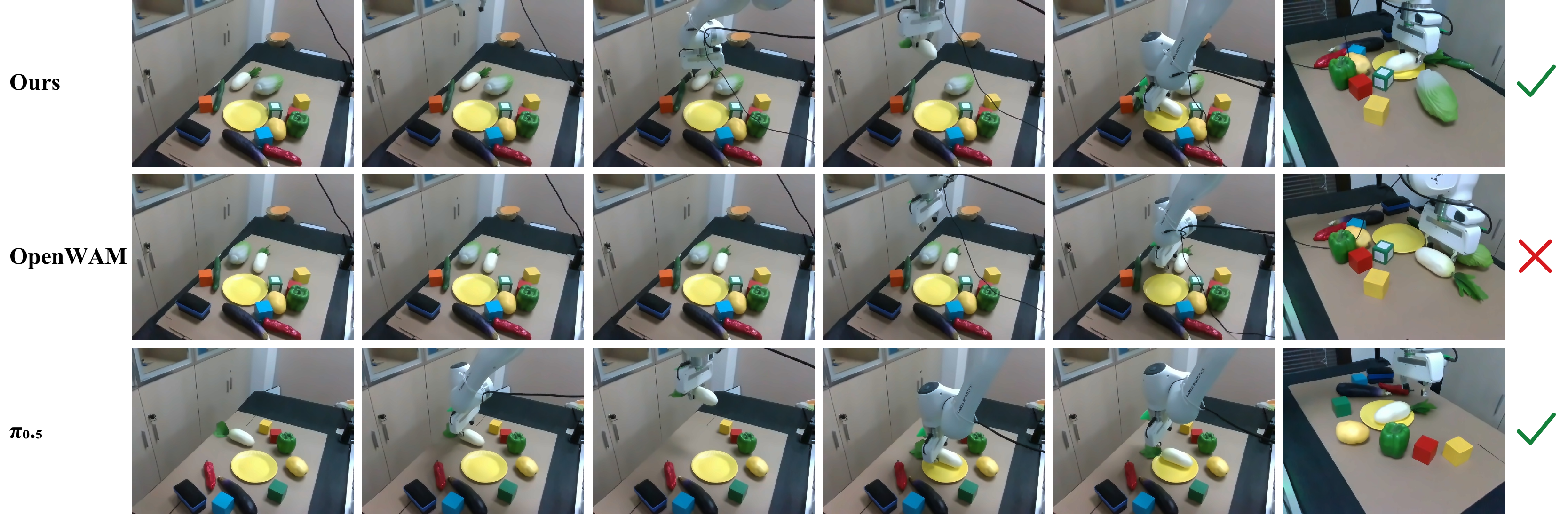}
    \caption{\textbf{Franka: pick daikon in hard scenes.} ReCAST-WAM tracks and places the daikon onto the swapped yellow plate amid surrounding produce, blocks, and an altered tabletop surface, with an alternate terminal view in the final column.}
    \label{fig:qual_franka_pick_daikon_hard}
\end{figure}

\begin{figure}[!htbp]
    \centering
    \includegraphics[width=\linewidth]{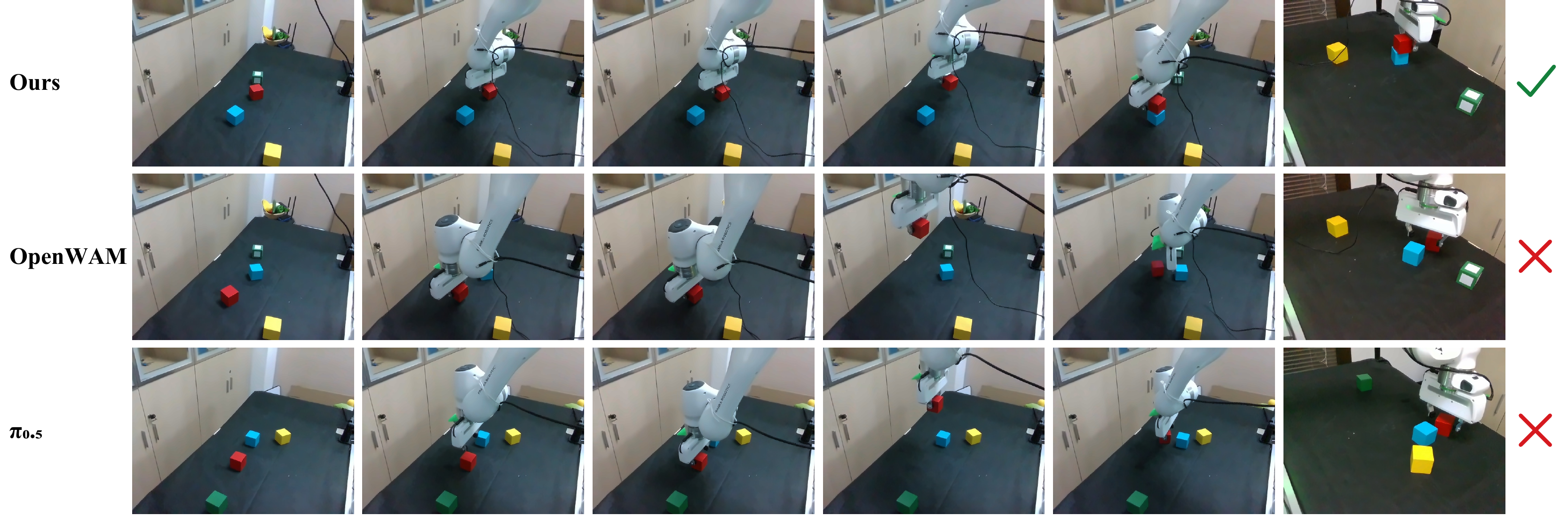}
    \caption{\textbf{Franka: stack cube in easy scenes.} Independent rollouts read left to right, with an alternate terminal view in the final column.}
    \label{fig:qual_franka_stack_cube_easy}
\end{figure}

\begin{figure}[!htbp]
    \centering
    \includegraphics[width=\linewidth]{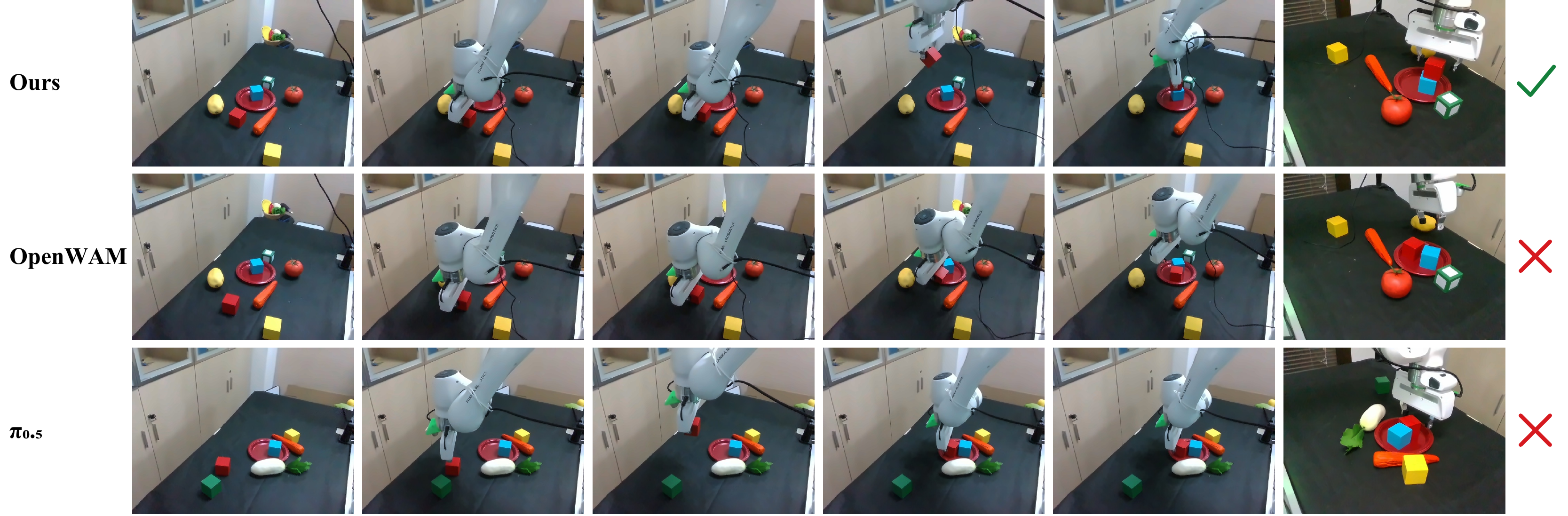}
    \caption{\textbf{Franka: stack cube in hard scenes.} ReCAST-WAM stacks the cube stably atop the base cube on the added red plate amid surrounding produce, with an alternate terminal view in the final column.}
    \label{fig:qual_franka_stack_cube_hard}
\end{figure}

\begin{figure}[!htbp]
    \centering
    \includegraphics[width=\linewidth]{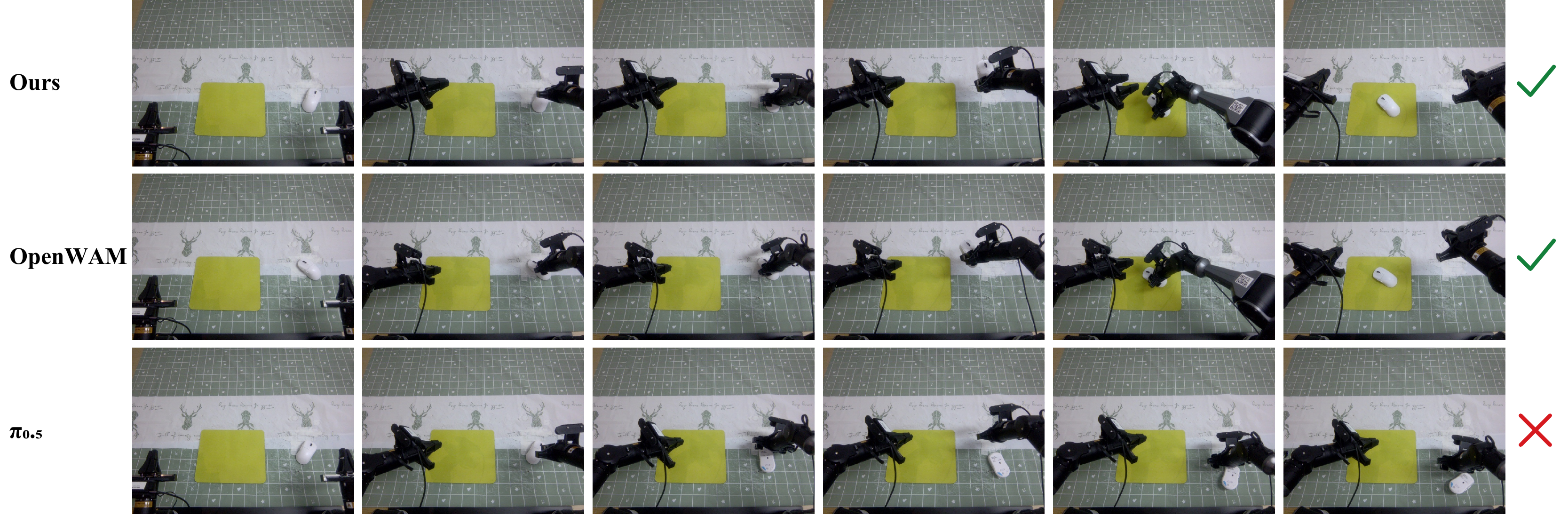}
    \caption{\textbf{Dual-Piper: mouse placement in easy scenes.} Independent rollouts read left to right across the three policies.}
    \label{fig:qual_piper_mouse_placement_easy}
\end{figure}

\begin{figure}[!htbp]
    \centering
    \includegraphics[width=\linewidth]{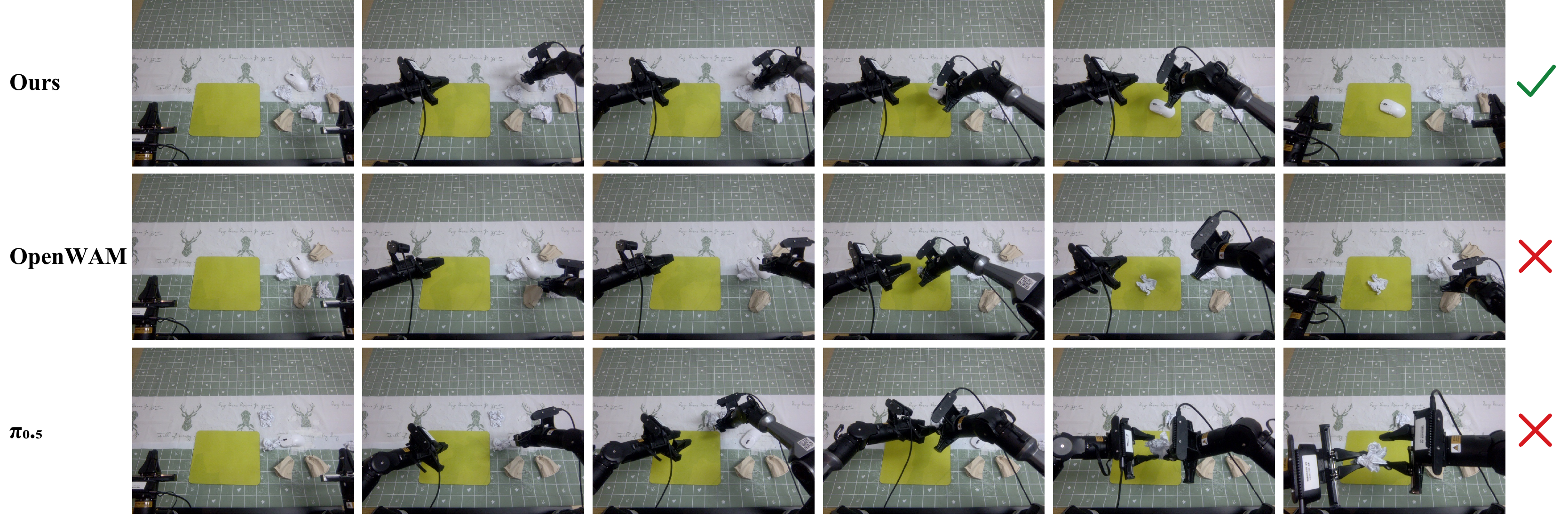}
    \caption{\textbf{Dual-Piper: mouse placement in hard scenes.} ReCAST-WAM isolates the mouse amid crumpled paper distractors.}
    \label{fig:qual_piper_mouse_placement_hard}
\end{figure}

\begin{figure}[!htbp]
    \centering
    \includegraphics[width=\linewidth]{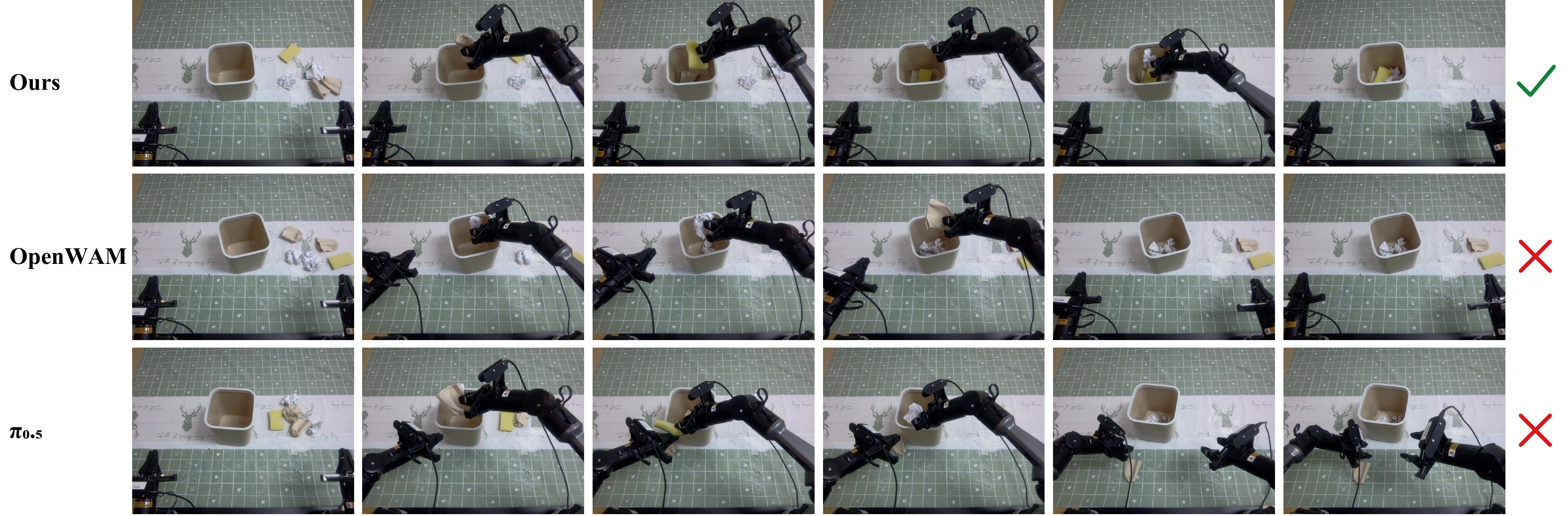}
    \caption{\textbf{Dual-Piper: trash disposal in easy scenes.} Independent rollouts read left to right across the three policies.}
    \label{fig:qual_piper_trash_disposal_easy}
\end{figure}

\begin{figure}[!htbp]
    \centering
    \includegraphics[width=\linewidth]{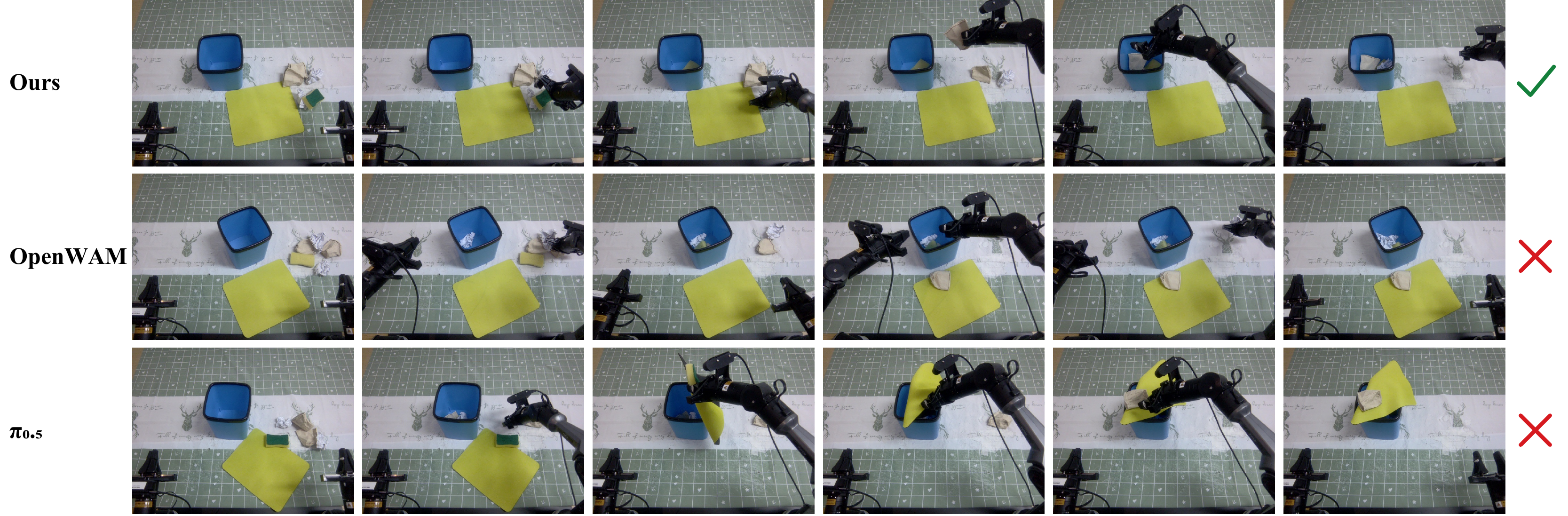}
    \caption{\textbf{Dual-Piper: trash disposal in hard scenes.} ReCAST-WAM clears the flattened cup trash despite the swapped bin and added mouse pad.}
    \label{fig:qual_piper_trash_disposal_hard}
\end{figure}

\Cref{fig:qual_franka_pick_daikon_easy,fig:qual_franka_pick_daikon_hard,fig:qual_franka_stack_cube_easy,fig:qual_franka_stack_cube_hard,fig:qual_piper_mouse_placement_easy,fig:qual_piper_mouse_placement_hard,fig:qual_piper_trash_disposal_easy,fig:qual_piper_trash_disposal_hard} show recorded real-world trajectories of ReCAST-WAM, OpenWAM, and $\pi_{0.5}$ across all Franka and Dual-Piper tasks under Easy and Hard settings, read left to right.
Each row shows a representative independent rollout from the same task and difficulty setting, with green checks and red crosses indicating task completion across the full recorded trial.
In Easy scenes, all three policies reach target objects accurately, while OpenWAM and $\pi_{0.5}$ can misalign during fine placement or miss an item during multi-item clearing.
In Hard scenes, OpenWAM and $\pi_{0.5}$ frequently divert toward nearby distractors or altered support surfaces (surrounding produce, the red plate rim, crumpled paper, or the added mouse pad), whereas ReCAST-WAM maintains grasp alignment on the target object through placement.


\section{Additional Rolling Predictions over Complete Episodes}
\label{sec:supp-episode-predictions}

\begin{figure}[!htbp]
    \centering
    \includegraphics[width=0.96\linewidth]{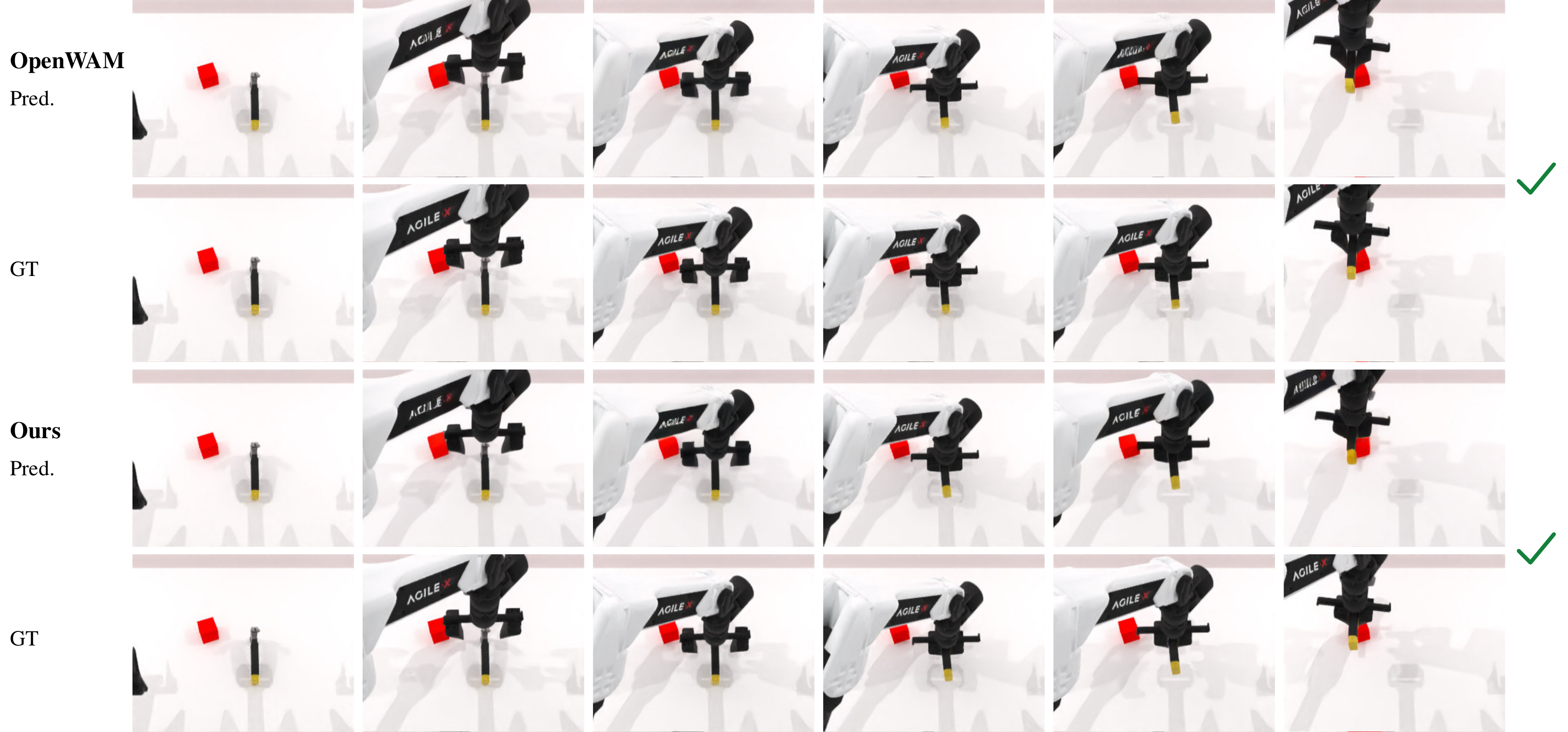}
    \caption{\textbf{Strike a block with a hammer, clean scene, seed 100000.} OpenWAM (114 steps) and ReCAST-WAM (111 steps) both forecast sharp, GT-aligned arm, hammer, and red-block trajectories through impact (contrasting with the randomized rollout in \cref{fig:main-future-hammer}). Target steps: $t_B=t_O=(4,36,44,76,84,108)$.}
    \label{fig:qual_future_clean_beat_block_hammer}
\end{figure}

\begin{figure}[!htbp]
    \centering
    \includegraphics[width=0.96\linewidth]{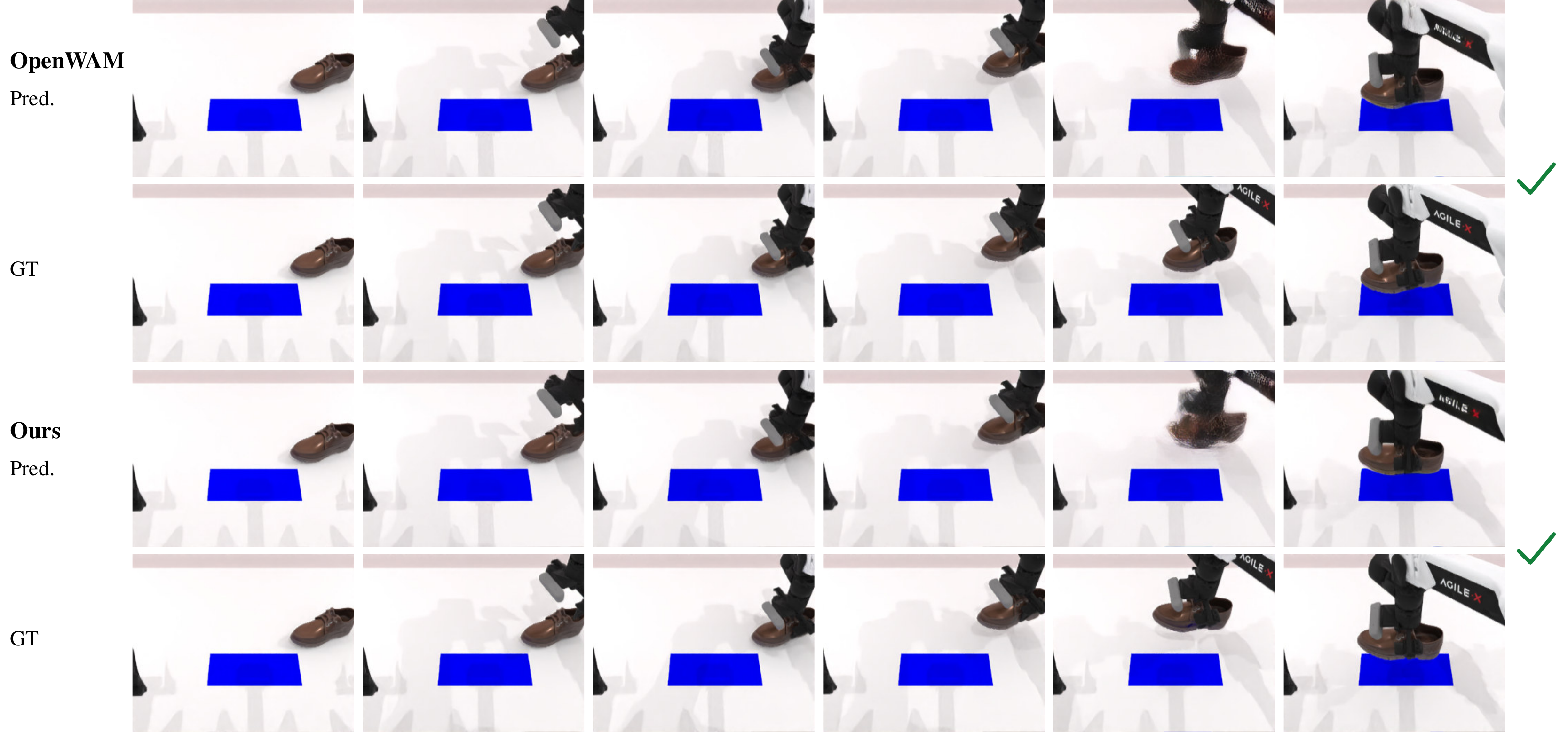}
    \caption{\textbf{Place a shoe, clean scene, seed 100000.} OpenWAM (154 steps) and ReCAST-WAM (155 steps) both accurately forecast grasping, lifting, and aligning the brown shoe onto the blue mat (contrasting with \cref{fig:main-future-shoe}). Target steps: $t_B=t_O=(4,36,68,100,108,132)$.}
    \label{fig:qual_future_clean_place_shoe}
\end{figure}

\begin{figure}[!htbp]
    \centering
    \includegraphics[width=0.96\linewidth]{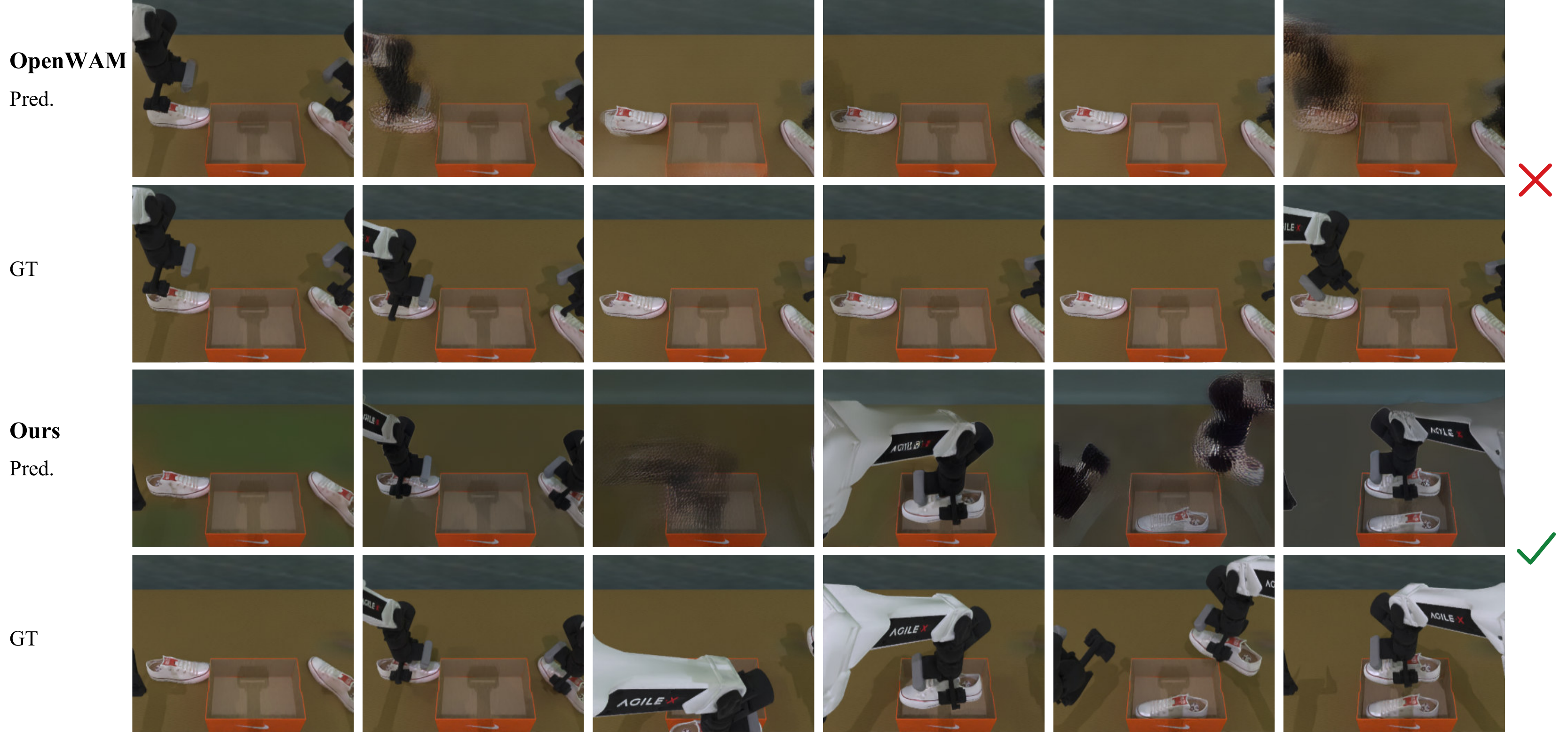}
    \caption{\textbf{Place two shoes, randomized scene, seed 100000.} ReCAST-WAM focuses predicted frames on the shoes and box while filtering background clutter, completing in 270 steps as OpenWAM stalls at 600. Target steps: $t_B=(28,132,236,364,492,588)$, $t_O=(4,60,116,172,228,252)$.}
    \label{fig:qual_future_randomized_place_dual_shoes}
\end{figure}

\begin{figure}[!htbp]
    \centering
    \includegraphics[width=0.96\linewidth]{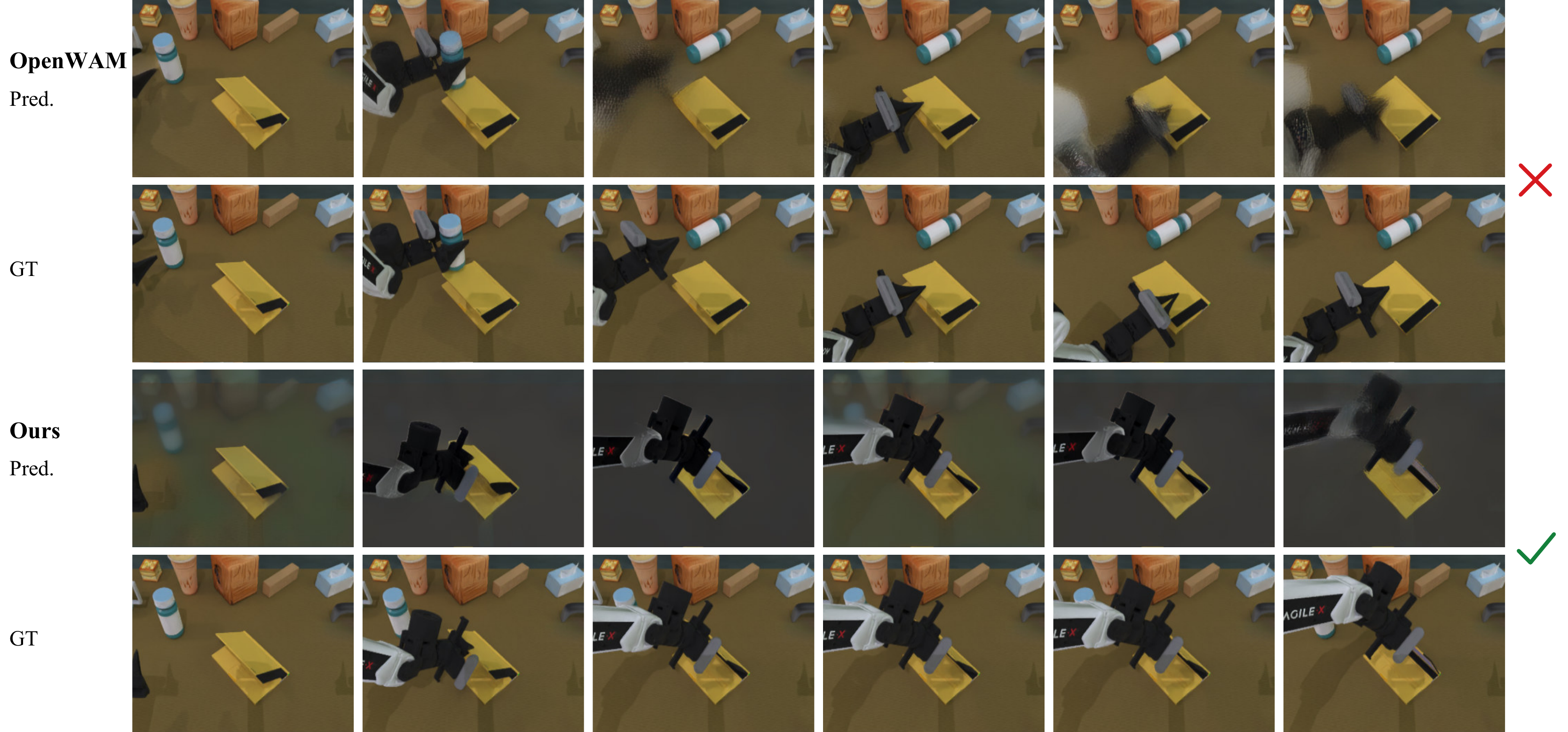}
    \caption{\textbf{Open a laptop, randomized scene, seed 100000.} ReCAST-WAM filters out surrounding containers and clutter to focus future frames on lid grasping and opening (420 steps, OpenWAM fails at 700). Target steps: $t_B=(28,132,284,412,564,684)$, $t_O=(4,84,164,244,324,396)$.}
    \label{fig:qual_future_randomized_open_laptop}
\end{figure}

\begin{figure}[!htbp]
    \centering
    \includegraphics[width=0.96\linewidth]{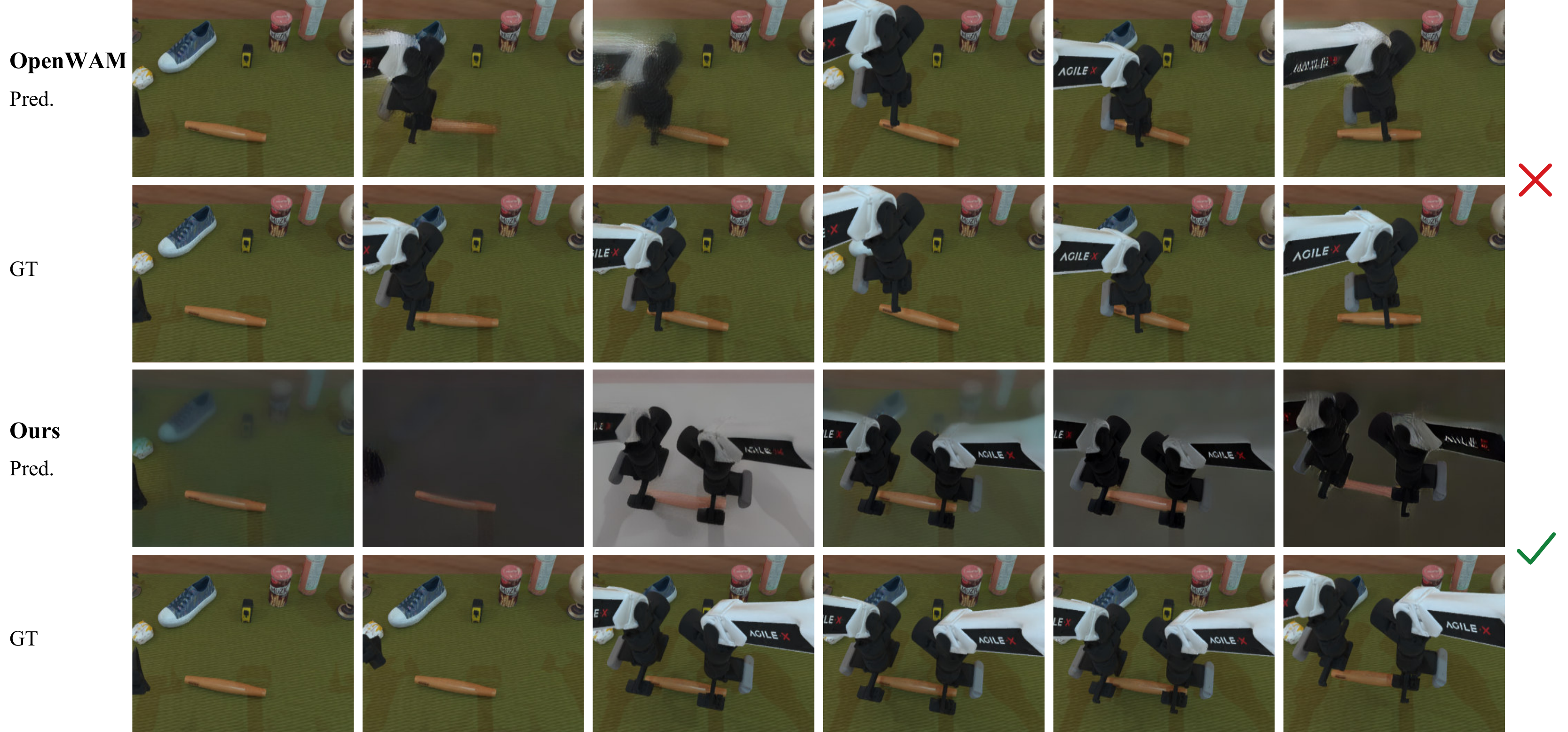}
    \caption{\textbf{Hold a roller with both arms, randomized scene, seed 100001.} ReCAST-WAM removes distracting background items such as the shoe and jars from its forecasts to render sharp dual-arm roller grasping (87 steps, OpenWAM fails at 400). Target steps: $t_B=(4,84,164,244,324,396)$, $t_O=(4,12,44,52,60,84)$.}
    \label{fig:qual_future_randomized_grab_roller}
\end{figure}

\begin{figure}[!htbp]
    \centering
    \includegraphics[width=0.96\linewidth]{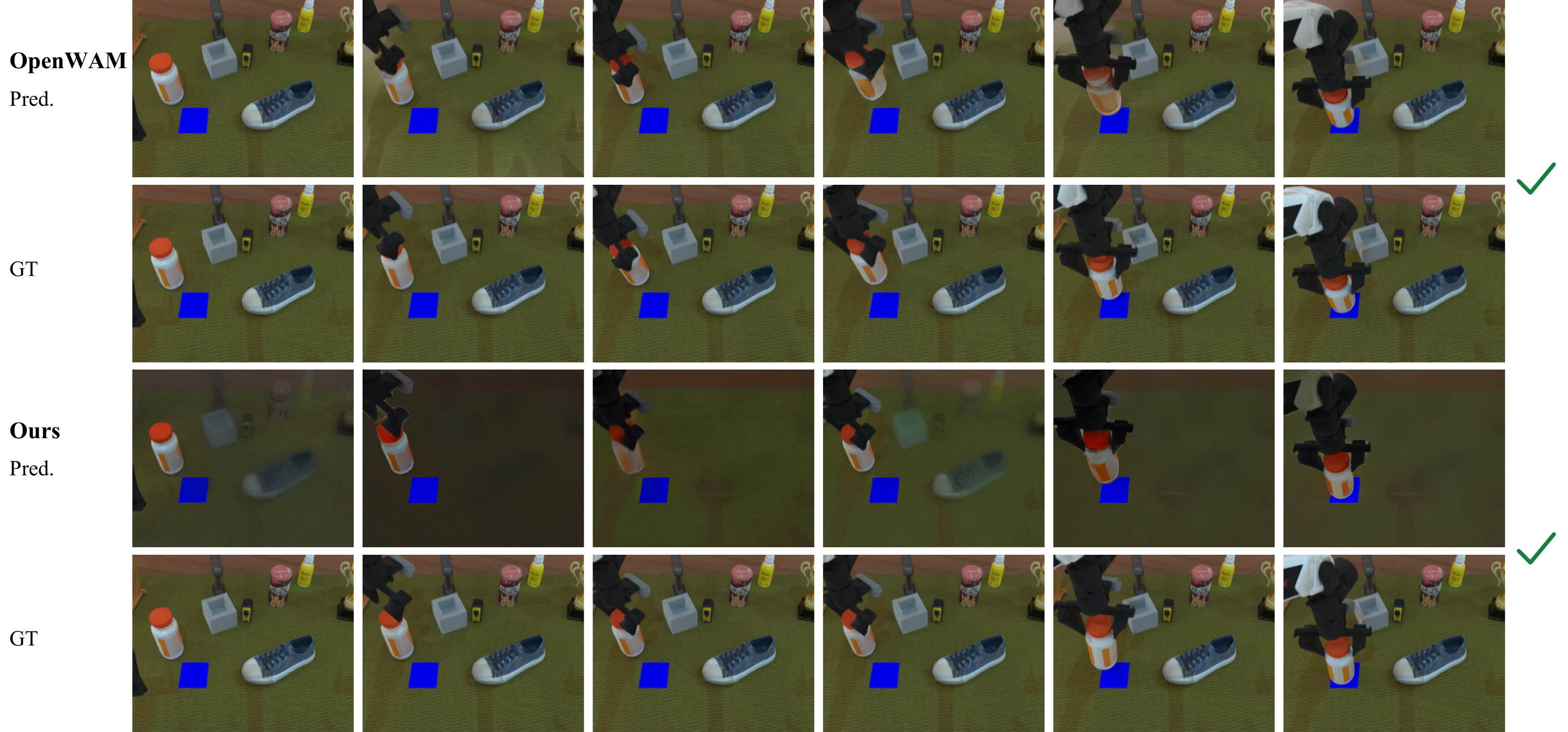}
    \caption{\textbf{Move a pill bottle to a pad, randomized scene, seed 100001.} ReCAST-WAM attenuates surrounding shoes, boxes, and jars to concentrate predictions on the pill bottle and blue pad, finishing in 140 steps (OpenWAM 147). Target steps: $t_B=(4,36,68,100,108,132)$, $t_O=(4,36,68,76,108,132)$.}
    \label{fig:qual_future_randomized_move_pillbottle_pad}
\end{figure}

Complementing the two randomized-scene rollouts and region-stratified quantitative audit in \cref{sec:vis-rollouts} (\cref{fig:main-future-hammer,fig:main-future-shoe,tab:video-metrics}), \cref{fig:qual_future_clean_beat_block_hammer,fig:qual_future_clean_place_shoe} provide the clean-scene reference rollouts for \emph{beat\_block\_hammer} and \emph{place\_shoe}, while \cref{fig:qual_future_randomized_place_dual_shoes,fig:qual_future_randomized_open_laptop,fig:qual_future_randomized_grab_roller,fig:qual_future_randomized_move_pillbottle_pad} present four additional randomized-scene episodes for OpenWAM ($B$) and ReCAST-WAM ($O$).
In all panels, predicted head-camera frames are paired with ground-truth (GT) rollout observations at target steps ($t = 24k + h$, with 24-step cycle index $k$ and 4-step-subsampled horizons $h=(4,12,20,4,12,12)$, using $h=12$ on the final panel before termination).
In clean scenes, both models forecast sharp, GT-aligned rollouts and finish in comparable steps; across randomized scenes, ReCAST-WAM consistently suppresses background mats, containers, and distractors while rendering sharp trajectories for the robot arms, target objects, and receptacles.

\clearpage
\section{Per-Task Clean Results (All 24 Evaluated Configurations)}
\label{sec:supp-clean}

\begingroup
\captionsetup{type=table}
\caption{\textbf{Per-task clean success rates (\%) for OpenWAM primary ablations (100 episodes per task).} Full ReCAST-WAM (shaded) reaches 86.08\% mean clean accuracy (baseline 88.44\%), differing mainly on articulated and fine-contact scenes. Columns: baseline (Base), latent mixing (Lat.), latent + ClipAug (Lat.+C), RGB mixing (RGB), RGB + ClipAug (RGB+C), +Blur (Blur), +Erasing (Erase), +Grayscale (Gray), full ReCAST-WAM (Full), current-only baseline (Cur.), and current-only + ReCAST-WAM (Cur.+A).}
\label{tab:per-task-clean-primary}
\par\vspace{2pt}
\input{arxiv/data/per_task_clean}
\endgroup

\clearpage
\begingroup
\captionsetup{type=table}
\caption{\textbf{Per-task clean success rates (\%) for OpenWAM additional ablations, Fast-WAM, and InternW0-$\Delta$ transfer.} OpenWAM and InternW0-$\Delta$ run 100 episodes per task, and Fast-WAM runs 50. Columns show OpenWAM mixed video targets (Mixed), mean-calibrated spatial mixing (Spatial), single-pass joint causal-VAE encoding (Joint), scaled $\mathrm{Beta}(0.5,0.5)$ weights (Beta), and uniform $\alpha_i\sim\mathcal{U}(0,0.1)$ / $\mathcal{U}(0,0.2)$ / $\mathcal{U}(0,0.3)$ ($\alpha{\le}0.1$, $\alpha{\le}0.2$, $\alpha{\le}0.3$), alongside Fast-WAM baseline (Base), RGB + ClipAug (RGB+C), mixed targets with Photo (Mix/P), and full ReCAST-WAM (Full, mauve), as well as InternW0-$\Delta$ official checkpoint evaluated locally (Base, 90.18\%) and InternW0-$\Delta$ + ReCAST-WAM (+Ours, blue, 92.14\%).}
\label{tab:per-task-clean-additional}
\par\vspace{2pt}
\input{arxiv/data/additional_per_task_clean}
\endgroup

\clearpage
\section{Per-Task Random Results (All 24 Evaluated Configurations)}
\label{sec:supp-random}

\begingroup
\captionsetup{type=table}
\caption{\textbf{Per-task randomized success rates (\%) for OpenWAM primary ablations (100 episodes per task).} Full ReCAST-WAM (shaded) improves over baseline on 43 of 50 tasks, while cue-degrading operators (Blur, Erase, Gray) and latent mixing trail RGB mixing across diverse task families. Column abbreviations match \cref{tab:per-task-clean-primary}.}
\label{tab:per-task-random-primary}
\par\vspace{2pt}
\input{arxiv/data/per_task_random}
\endgroup

\clearpage
\begingroup
\captionsetup{type=table}
\caption{\textbf{Per-task randomized success rates (\%) for OpenWAM additional ablations, Fast-WAM, and InternW0-$\Delta$ transfer.} ReCAST-WAM improves Fast-WAM over its near-zero baseline (4.20\% mean) on all 50 tasks and lifts InternW0-$\Delta$ from 72.50\% (Base, official checkpoint evaluated locally) to 80.88\% (+Ours, blue, winning on 38 of 50 tasks), while outperforming mixed targets, joint encoding, scaled Beta, and lower $\alpha_{\max}$ bounds on OpenWAM. Column abbreviations match \cref{tab:per-task-clean-additional}.}
\label{tab:per-task-random-additional}
\par\vspace{2pt}
\input{arxiv/data/additional_per_task_random}
\endgroup

%% file: arxiv/data/attention_results.tex
\begin{table}[!htbp]
\centering
\caption{\textbf{ReCAST-WAM concentrates cross-modal attention onto fewer head-camera tokens and resolves all three matched baseline failures.} At identical replayed random-scene states (layer~7, head~14, step~9), we report the minimum spatial tokens (out of 80 head-camera tokens on the $8\times 10$ top-view grid) covering 80\% of head-camera attention mass alongside each policy's independent episode result (task success or failure by horizon timeout, with total executed steps in parentheses).}
\label{tab:attention-support}
\footnotesize
\renewcommand{\arraystretch}{1.02}
\setlength{\tabcolsep}{11pt}
\begin{tabular}{lcccc}
\toprule
 & \multicolumn{2}{c}{\textbf{80\% Attn.\ Tokens $\downarrow$}} & \multicolumn{2}{c}{\textbf{Episode Result (Steps)}} \\
\cmidrule(lr){2-3}\cmidrule(lr){4-5}
\textbf{Task (Seed)} & \textbf{OpenWAM} & \textbf{Ours} & \textbf{OpenWAM} & \textbf{Ours} \\
\midrule
\texttt{lift\_pot} (100007) & 36 & \textbf{22} & Fail (timeout, 400) & \textbf{Success (136)} \\
\texttt{place\_dual\_shoes} (100002) & 43 & \textbf{37} & Fail (timeout, 600) & \textbf{Success (236)} \\
\texttt{move\_can\_pot} (100000) & 40 & \textbf{28} & Fail (timeout, 400) & \textbf{Success (147)} \\
\bottomrule
\end{tabular}
\end{table}

%% file: arxiv/data/factor_strict_pairs.tex
\begin{table}[!htbp]
\centering
\footnotesize
\caption{\textbf{Strictly seed-matched pairs confirm the scene-factor attribution gains.} Pairs share task, shift factor, accepted simulator seed, instruction text, and initial object poses, with pooled success rates (\%) and absolute gains ($\Delta$, computed from unrounded counts) over all matched pairs per condition. Higher success per row is \textbf{bolded}.}
\label{tab:factor-strict}
\renewcommand{\arraystretch}{1.00}
\setlength{\tabcolsep}{14pt}
\begin{tabular}{lcccc}
\toprule
\textbf{Condition} & \textbf{Pairs} & \textbf{Baseline (\%)} & \textbf{Ours (\%)} & $\boldsymbol{\Delta}$ \textbf{(\%)} \\
\midrule
Clean & 193 & 92.75 & \textbf{93.78} & +1.04 \\
Background & 193 & 79.79 & \textbf{91.19} & \textbf{+11.40} \\
Light & 192 & 93.23 & \textbf{93.75} & +0.52 \\
Clutter & 193 & 47.67 & \textbf{85.49} & \textbf{+37.82} \\
Height & 189 & \textbf{88.36} & 87.83 & $-$0.53 \\
\midrule
\rowcolor{ReCASTMauveBg}
Combined & 192 & 28.65 & \textbf{68.23} & \textbf{+39.58} \\
\bottomrule
\end{tabular}
\end{table}

%% file: arxiv/data/factor_per_task.tex
\begin{table}[!htbp]
\centering
\footnotesize
\caption{\textbf{Per-task scene-factor breakdown across ten RoboTwin 2.0 tasks.} Cells report OpenWAM / ReCAST-WAM successes out of 20 rollouts. Gains concentrate on background swaps, clutter, and combined shifts, while lighting and height shifts stay near ceiling.}
\label{tab:factor-tasks}
\renewcommand{\arraystretch}{0.95}
\setlength{\tabcolsep}{7pt}
\begin{tabular}{lcccccc}
\toprule
\textbf{Task} & \textbf{Clean} & \textbf{Background} & \textbf{Light} & \textbf{Clutter} & \textbf{Height} & \textbf{Combined} \\
\midrule
lift\_pot & 19 / 20 & 11 / 19 & 20 / 20 & 13 / 20 & 20 / 19 & 1 / 18 \\
move\_can\_pot & 19 / 20 & 20 / 18 & 20 / 20 & 6 / 18 & 16 / 18 & 2 / 17 \\
move\_pillbottle\_pad & 19 / 20 & 19 / 20 & 20 / 19 & 3 / 12 & 18 / 20 & 7 / 12 \\
rotate\_qrcode & 19 / 18 & 9 / 19 & 16 / 19 & 1 / 11 & 19 / 18 & 0 / 7 \\
grab\_roller & 20 / 20 & 19 / 20 & 20 / 20 & 20 / 20 & 17 / 18 & 7 / 18 \\
beat\_block\_hammer & 20 / 20 & 19 / 20 & 20 / 20 & 17 / 20 & 18 / 20 & 11 / 19 \\
move\_playingcard\_away & 20 / 20 & 20 / 19 & 20 / 20 & 10 / 20 & 20 / 19 & 10 / 15 \\
move\_stapler\_pad & 15 / 14 & 11 / 15 & 16 / 15 & 4 / 16 & 17 / 14 & 3 / 13 \\
stamp\_seal & 18 / 18 & 15 / 14 & 18 / 17 & 11 / 17 & 14 / 15 & 7 / 7 \\
place\_a2b\_right & 17 / 18 & 17 / 18 & 17 / 18 & 11 / 15 & 16 / 15 & 10 / 10 \\
\midrule
\rowcolor{ReCASTNavyBg}
\textbf{Ten-task mean (\%)} & 93.00 / \textbf{94.00} & 80.00 / \textbf{91.00} & 93.50 / \textbf{94.00} & 48.00 / \textbf{84.50} & 87.50 / \textbf{88.00} & 29.00 / \textbf{68.00} \\
\bottomrule
\end{tabular}
\end{table}

%% file: arxiv/data/per_task_clean.tex
\begingroup\footnotesize\linespread{1.0}\selectfont
\renewcommand{\arraystretch}{0.88}
\setlength{\tabcolsep}{3pt}
\begin{tabular*}{\textwidth}{@{\extracolsep{\fill}}lcccccccc>{\columncolor{ReCASTMauveBg}}ccc@{}}
\toprule
 & & \multicolumn{2}{c}{\textbf{Latent}} & \multicolumn{2}{c}{\textbf{RGB Mix}} & \multicolumn{3}{c}{\textbf{Cue-Degrading}} & \multicolumn{1}{c}{\textbf{Ours}} & \multicolumn{2}{c@{}}{\textbf{Current-Only}} \\
\cmidrule(lr){3-4}\cmidrule(lr){5-6}\cmidrule(lr){7-9}\cmidrule(lr){10-10}\cmidrule(l){11-12}
\textbf{Task} & \textbf{Base} & \textbf{Lat.} & \textbf{Lat.+C} & \textbf{RGB} & \textbf{RGB+C} & \textbf{Blur} & \textbf{Erase} & \textbf{Gray} & \textbf{Full} & \textbf{Cur.} & \textbf{Cur.+A} \\
\midrule
adjust\_bottle & 100 & 98 & 95 & 97 & 95 & 97 & 95 & 93 & 96 & 100 & 100 \\
beat\_block\_hammer & 99 & 99 & 97 & 99 & 100 & 98 & 100 & 98 & 98 & 93 & 94 \\
blocks\_ranking\_rgb & 99 & 100 & 99 & 98 & 99 & 93 & 98 & 93 & 92 & 93 & 89 \\
blocks\_ranking\_size & 63 & 60 & 58 & 50 & 57 & 60 & 61 & 63 & 66 & 33 & 45 \\
click\_alarmclock & 99 & 100 & 100 & 99 & 99 & 100 & 96 & 99 & 98 & 98 & 96 \\[1.5pt]
click\_bell & 100 & 100 & 100 & 100 & 100 & 100 & 100 & 100 & 100 & 100 & 100 \\
dump\_bin\_bigbin & 94 & 96 & 95 & 95 & 98 & 90 & 94 & 90 & 93 & 90 & 91 \\
grab\_roller & 100 & 100 & 100 & 100 & 99 & 99 & 100 & 100 & 100 & 100 & 100 \\
handover\_block & 86 & 88 & 94 & 89 & 99 & 95 & 87 & 93 & 91 & 74 & 88 \\
handover\_mic & 97 & 93 & 100 & 98 & 99 & 100 & 100 & 99 & 100 & 87 & 97 \\[1.5pt]
hanging\_mug & 40 & 42 & 47 & 44 & 42 & 28 & 33 & 39 & 30 & 24 & 27 \\
lift\_pot & 99 & 99 & 100 & 97 & 100 & 100 & 100 & 100 & 100 & 96 & 96 \\
move\_can\_pot & 100 & 97 & 97 & 97 & 99 & 98 & 100 & 97 & 98 & 85 & 76 \\
move\_pillbottle\_pad & 98 & 95 & 99 & 96 & 95 & 96 & 96 & 95 & 98 & 78 & 71 \\
move\_playingcard\_away & 98 & 98 & 100 & 98 & 99 & 100 & 100 & 97 & 99 & 97 & 94 \\[1.5pt]
move\_stapler\_pad & 79 & 83 & 78 & 77 & 73 & 69 & 74 & 74 & 86 & 42 & 51 \\
open\_laptop & 94 & 92 & 70 & 95 & 65 & 67 & 75 & 68 & 66 & 89 & 90 \\
open\_microwave & 44 & 40 & 10 & 38 & 49 & 29 & 42 & 36 & 26 & 48 & 30 \\
pick\_diverse\_bottles & 86 & 84 & 88 & 76 & 86 & 85 & 89 & 87 & 84 & 60 & 73 \\
pick\_dual\_bottles & 91 & 87 & 97 & 92 & 97 & 96 & 95 & 97 & 90 & 75 & 96 \\[1.5pt]
place\_a2b\_left & 86 & 91 & 96 & 90 & 94 & 91 & 92 & 91 & 90 & 79 & 76 \\
place\_a2b\_right & 85 & 86 & 89 & 87 & 94 & 92 & 90 & 91 & 89 & 72 & 70 \\
place\_bread\_basket & 97 & 91 & 95 & 88 & 93 & 87 & 94 & 91 & 89 & 86 & 84 \\
place\_bread\_skillet & 92 & 87 & 92 & 92 & 87 & 92 & 95 & 93 & 93 & 84 & 86 \\
place\_burger\_fries & 98 & 96 & 98 & 99 & 97 & 96 & 99 & 100 & 98 & 93 & 99 \\[1.5pt]
place\_can\_basket & 65 & 63 & 64 & 71 & 47 & 67 & 59 & 55 & 27 & 69 & 44 \\
place\_cans\_plasticbox & 100 & 100 & 100 & 99 & 100 & 100 & 99 & 99 & 99 & 98 & 92 \\
place\_container\_plate & 99 & 97 & 100 & 99 & 99 & 100 & 99 & 99 & 98 & 98 & 95 \\
place\_dual\_shoes & 90 & 88 & 87 & 88 & 87 & 93 & 90 & 81 & 85 & 79 & 66 \\
place\_empty\_cup & 100 & 100 & 100 & 100 & 100 & 100 & 100 & 100 & 100 & 95 & 96 \\[1.5pt]
place\_fan & 89 & 93 & 96 & 94 & 97 & 93 & 97 & 97 & 89 & 68 & 68 \\
place\_mouse\_pad & 91 & 92 & 85 & 95 & 82 & 86 & 83 & 84 & 84 & 60 & 44 \\
place\_object\_basket & 89 & 86 & 88 & 90 & 89 & 90 & 90 & 88 & 89 & 80 & 79 \\
place\_object\_scale & 96 & 93 & 96 & 92 & 90 & 96 & 92 & 96 & 92 & 61 & 54 \\
place\_object\_stand & 97 & 94 & 95 & 98 & 92 & 95 & 94 & 93 & 96 & 86 & 79 \\[1.5pt]
place\_phone\_stand & 82 & 81 & 82 & 87 & 91 & 89 & 86 & 91 & 83 & 83 & 79 \\
place\_shoe & 99 & 95 & 97 & 96 & 96 & 96 & 99 & 96 & 97 & 95 & 79 \\
press\_stapler & 79 & 78 & 77 & 64 & 82 & 52 & 69 & 74 & 64 & 93 & 77 \\
put\_bottles\_dustbin & 90 & 85 & 89 & 87 & 91 & 92 & 90 & 86 & 85 & 65 & 75 \\
put\_object\_cabinet & 39 & 41 & 38 & 39 & 39 & 38 & 43 & 37 & 37 & 44 & 40 \\[1.5pt]
rotate\_qrcode & 88 & 93 & 96 & 89 & 90 & 89 & 93 & 93 & 93 & 87 & 85 \\
scan\_object & 84 & 85 & 93 & 87 & 87 & 90 & 90 & 90 & 90 & 78 & 71 \\
shake\_bottle & 100 & 100 & 100 & 98 & 100 & 100 & 100 & 100 & 100 & 100 & 100 \\
shake\_bottle\_horizontally & 100 & 100 & 100 & 100 & 100 & 100 & 100 & 100 & 100 & 100 & 100 \\
stack\_blocks\_three & 92 & 91 & 96 & 93 & 95 & 95 & 98 & 97 & 97 & 35 & 74 \\[1.5pt]
stack\_blocks\_two & 100 & 100 & 100 & 100 & 100 & 100 & 99 & 100 & 100 & 93 & 93 \\
stack\_bowls\_three & 83 & 78 & 84 & 85 & 87 & 87 & 90 & 83 & 90 & 69 & 76 \\
stack\_bowls\_two & 95 & 95 & 98 & 97 & 96 & 98 & 99 & 98 & 99 & 94 & 91 \\
stamp\_seal & 93 & 91 & 89 & 92 & 87 & 92 & 83 & 88 & 88 & 42 & 49 \\
turn\_switch & 58 & 51 & 41 & 51 & 42 & 36 & 49 & 44 & 52 & 39 & 30 \\
\midrule
\textbf{Mean (\%)} & \textbf{88.44} & 87.44 & 87.70 & 87.64 & 87.62 & 86.64 & 87.92 & 87.06 & 86.08 & 77.74 & 77.10 \\
\bottomrule
\end{tabular*}
\endgroup

%% file: arxiv/data/additional_per_task_clean.tex
\begingroup\footnotesize\linespread{1.0}\selectfont
\renewcommand{\arraystretch}{0.88}
\setlength{\tabcolsep}{2.0pt}
\begin{tabular*}{\textwidth}{@{\extracolsep{\fill}}lcccccccccc>{\columncolor{ReCASTMauveBg}}cc>{\columncolor{ReCASTNavyBg}[2.5pt][2.5pt]}c@{\extracolsep{0pt}\hspace{2.5pt}}}
\toprule
 & \multicolumn{7}{c}{\textbf{OpenWAM Additional Ablations}} & \multicolumn{4}{c}{\textbf{Fast-WAM}} & \multicolumn{2}{c@{\extracolsep{0pt}\hspace{2.5pt}}}{\textbf{InternW0-$\Delta$}} \\
\cmidrule(lr){2-8}\cmidrule(lr){9-12}\cmidrule(l){13-14}
\textbf{Task} & \textbf{Mixed} & \textbf{Spatial} & \textbf{Joint} & \textbf{Beta} & $\boldsymbol{\alpha{\le}0.1}$ & $\boldsymbol{\alpha{\le}0.2}$ & $\boldsymbol{\alpha{\le}0.3}$ & \textbf{Base} & \textbf{RGB+C} & \textbf{Mix/P} & \textbf{Full} & \textbf{Base} & \textbf{+Ours} \\
\midrule
adjust\_bottle & 95 & 99 & 99 & 94 & 100 & 99 & 93 & 100 & 100 & 98 & 100 & 100 & 100 \\
beat\_block\_hammer & 98 & 97 & 98 & 98 & 98 & 99 & 100 & 76 & 96 & 96 & 92 & 100 & 100 \\
blocks\_ranking\_rgb & 84 & 96 & 98 & 95 & 95 & 97 & 99 & 86 & 100 & 96 & 100 & 92 & 100 \\
blocks\_ranking\_size & 55 & 69 & 67 & 59 & 63 & 66 & 62 & 48 & 54 & 40 & 46 & 72 & 92 \\
click\_alarmclock & 97 & 98 & 100 & 100 & 97 & 99 & 98 & 96 & 98 & 100 & 100 & 100 & 100 \\[1.5pt]
click\_bell & 100 & 100 & 100 & 100 & 100 & 100 & 100 & 98 & 100 & 100 & 100 & 100 & 100 \\
dump\_bin\_bigbin & 89 & 92 & 91 & 91 & 96 & 95 & 89 & 98 & 98 & 94 & 100 & 94 & 96 \\
grab\_roller & 100 & 100 & 99 & 99 & 100 & 100 & 100 & 100 & 100 & 96 & 98 & 100 & 100 \\
handover\_block & 81 & 86 & 93 & 93 & 91 & 94 & 93 & 72 & 74 & 86 & 80 & 97 & 98 \\
handover\_mic & 99 & 99 & 99 & 100 & 100 & 99 & 100 & 98 & 94 & 100 & 96 & 100 & 98 \\[1.5pt]
hanging\_mug & 34 & 41 & 33 & 40 & 42 & 37 & 39 & 30 & 40 & 26 & 40 & 65 & 67 \\
lift\_pot & 100 & 100 & 100 & 100 & 99 & 100 & 99 & 90 & 84 & 62 & 84 & 100 & 99 \\
move\_can\_pot & 100 & 99 & 93 & 97 & 100 & 96 & 100 & 82 & 80 & 56 & 66 & 99 & 99 \\
move\_pillbottle\_pad & 89 & 97 & 94 & 95 & 99 & 94 & 99 & 82 & 92 & 74 & 94 & 100 & 100 \\
move\_playingcard\_away & 98 & 100 & 99 & 99 & 100 & 100 & 100 & 98 & 98 & 96 & 100 & 100 & 100 \\[1.5pt]
move\_stapler\_pad & 67 & 75 & 78 & 69 & 85 & 82 & 76 & 8 & 30 & 38 & 36 & 66 & 62 \\
open\_laptop & 88 & 60 & 67 & 55 & 67 & 79 & 76 & 96 & 92 & 86 & 86 & 97 & 96 \\
open\_microwave & 41 & 22 & 18 & 15 & 41 & 21 & 22 & 30 & 0 & 0 & 0 & 41 & 75 \\
pick\_diverse\_bottles & 74 & 85 & 89 & 84 & 86 & 85 & 85 & 48 & 58 & 72 & 72 & 90 & 90 \\
pick\_dual\_bottles & 86 & 91 & 100 & 99 & 94 & 91 & 95 & 74 & 90 & 100 & 96 & 100 & 100 \\[1.5pt]
place\_a2b\_left & 88 & 90 & 92 & 90 & 96 & 93 & 95 & 54 & 82 & 76 & 86 & 91 & 95 \\
place\_a2b\_right & 85 & 92 & 88 & 90 & 90 & 88 & 87 & 62 & 84 & 82 & 90 & 91 & 94 \\
place\_bread\_basket & 92 & 91 & 92 & 94 & 92 & 87 & 92 & 82 & 92 & 90 & 84 & 93 & 94 \\
place\_bread\_skillet & 92 & 93 & 92 & 93 & 92 & 93 & 94 & 76 & 94 & 88 & 92 & 99 & 96 \\
place\_burger\_fries & 100 & 100 & 99 & 96 & 98 & 97 & 100 & 96 & 98 & 96 & 94 & 99 & 100 \\[1.5pt]
place\_can\_basket & 58 & 45 & 48 & 56 & 55 & 55 & 55 & 20 & 24 & 4 & 12 & 75 & 70 \\
place\_cans\_plasticbox & 97 & 100 & 100 & 100 & 97 & 100 & 100 & 98 & 96 & 100 & 100 & 99 & 100 \\
place\_container\_plate & 98 & 100 & 100 & 96 & 97 & 99 & 100 & 100 & 100 & 100 & 98 & 98 & 99 \\
place\_dual\_shoes & 81 & 86 & 85 & 92 & 83 & 83 & 88 & 48 & 68 & 50 & 64 & 74 & 79 \\
place\_empty\_cup & 100 & 100 & 100 & 100 & 100 & 100 & 100 & 94 & 100 & 100 & 98 & 100 & 100 \\[1.5pt]
place\_fan & 86 & 90 & 94 & 90 & 88 & 96 & 92 & 56 & 82 & 74 & 76 & 94 & 95 \\
place\_mouse\_pad & 75 & 78 & 83 & 79 & 83 & 83 & 84 & 52 & 36 & 40 & 46 & 88 & 86 \\
place\_object\_basket & 83 & 85 & 88 & 88 & 85 & 87 & 89 & 68 & 90 & 82 & 90 & 88 & 89 \\
place\_object\_scale & 88 & 89 & 94 & 94 & 95 & 90 & 94 & 40 & 76 & 74 & 70 & 98 & 99 \\
place\_object\_stand & 93 & 98 & 97 & 98 & 98 & 97 & 98 & 92 & 92 & 92 & 94 & 99 & 99 \\[1.5pt]
place\_phone\_stand & 86 & 82 & 89 & 81 & 88 & 87 & 91 & 86 & 96 & 84 & 88 & 95 & 95 \\
place\_shoe & 96 & 92 & 97 & 96 & 97 & 92 & 94 & 86 & 92 & 86 & 94 & 82 & 85 \\
press\_stapler & 55 & 59 & 71 & 47 & 69 & 67 & 73 & 68 & 90 & 64 & 80 & 94 & 95 \\
put\_bottles\_dustbin & 88 & 87 & 91 & 94 & 92 & 91 & 91 & 46 & 76 & 76 & 80 & 70 & 95 \\
put\_object\_cabinet & 45 & 35 & 42 & 36 & 36 & 38 & 43 & 48 & 50 & 52 & 54 & 49 & 50 \\[1.5pt]
rotate\_qrcode & 92 & 87 & 88 & 93 & 94 & 95 & 95 & 66 & 84 & 78 & 84 & 92 & 90 \\
scan\_object & 88 & 89 & 91 & 90 & 93 & 87 & 94 & 58 & 60 & 68 & 78 & 93 & 86 \\
shake\_bottle & 100 & 100 & 100 & 100 & 100 & 100 & 99 & 100 & 100 & 98 & 100 & 100 & 100 \\
shake\_bottle\_horizontally & 100 & 99 & 100 & 100 & 100 & 100 & 99 & 100 & 100 & 98 & 100 & 100 & 100 \\
stack\_blocks\_three & 91 & 95 & 93 & 97 & 97 & 95 & 98 & 72 & 84 & 92 & 84 & 100 & 100 \\[1.5pt]
stack\_blocks\_two & 100 & 100 & 100 & 100 & 100 & 99 & 100 & 100 & 98 & 96 & 96 & 100 & 100 \\
stack\_bowls\_three & 80 & 87 & 76 & 84 & 77 & 84 & 84 & 64 & 66 & 84 & 82 & 66 & 92 \\
stack\_bowls\_two & 96 & 99 & 94 & 96 & 100 & 97 & 95 & 88 & 98 & 98 & 92 & 90 & 93 \\
stamp\_seal & 89 & 87 & 90 & 93 & 94 & 90 & 88 & 34 & 66 & 60 & 52 & 95 & 94 \\
turn\_switch & 42 & 57 & 47 & 51 & 56 & 51 & 45 & 28 & 40 & 36 & 48 & 84 & 65 \\
\midrule
\textbf{Mean (\%)} & 84.78 & 85.96 & 86.72 & 85.92 & \textbf{87.90} & 87.08 & 87.64 & 71.84 & \textbf{79.84} & 76.68 & \textbf{79.84} & 90.18 & \textbf{92.14} \\
\bottomrule
\end{tabular*}
\endgroup

%% file: arxiv/data/per_task_random.tex
\begingroup\footnotesize\linespread{1.0}\selectfont
\renewcommand{\arraystretch}{0.88}
\setlength{\tabcolsep}{3pt}
\begin{tabular*}{\textwidth}{@{\extracolsep{\fill}}lcccccccc>{\columncolor{ReCASTMauveBg}}ccc@{}}
\toprule
 & & \multicolumn{2}{c}{\textbf{Latent}} & \multicolumn{2}{c}{\textbf{RGB Mix}} & \multicolumn{3}{c}{\textbf{Cue-Degrading}} & \multicolumn{1}{c}{\textbf{Ours}} & \multicolumn{2}{c@{}}{\textbf{Current-Only}} \\
\cmidrule(lr){3-4}\cmidrule(lr){5-6}\cmidrule(lr){7-9}\cmidrule(lr){10-10}\cmidrule(l){11-12}
\textbf{Task} & \textbf{Base} & \textbf{Lat.} & \textbf{Lat.+C} & \textbf{RGB} & \textbf{RGB+C} & \textbf{Blur} & \textbf{Erase} & \textbf{Gray} & \textbf{Full} & \textbf{Cur.} & \textbf{Cur.+A} \\
\midrule
adjust\_bottle & 41 & 32 & 38 & 69 & 70 & 33 & 40 & 49 & 66 & 22 & 55 \\
beat\_block\_hammer & 48 & 47 & 62 & 76 & 90 & 74 & 84 & 86 & 83 & 30 & 43 \\
blocks\_ranking\_rgb & 48 & 56 & 70 & 90 & 88 & 90 & 96 & 86 & 88 & 35 & 75 \\
blocks\_ranking\_size & 11 & 16 & 28 & 30 & 36 & 27 & 48 & 36 & 61 & 6 & 27 \\
click\_alarmclock & 77 & 84 & 91 & 96 & 97 & 92 & 90 & 93 & 94 & 52 & 57 \\[1.5pt]
click\_bell & 81 & 86 & 84 & 97 & 100 & 97 & 97 & 97 & 99 & 35 & 64 \\
dump\_bin\_bigbin & 68 & 84 & 69 & 86 & 82 & 82 & 85 & 83 & 82 & 46 & 58 \\
grab\_roller & 43 & 59 & 45 & 80 & 75 & 74 & 82 & 81 & 88 & 22 & 58 \\
handover\_block & 52 & 51 & 72 & 82 & 81 & 85 & 85 & 81 & 86 & 4 & 33 \\
handover\_mic & 43 & 33 & 41 & 57 & 61 & 54 & 50 & 56 & 63 & 6 & 46 \\[1.5pt]
hanging\_mug & 9 & 8 & 13 & 19 & 34 & 27 & 22 & 32 & 38 & 3 & 11 \\
lift\_pot & 3 & 6 & 40 & 71 & 86 & 94 & 93 & 79 & 91 & 0 & 43 \\
move\_can\_pot & 31 & 31 & 44 & 81 & 75 & 73 & 78 & 67 & 87 & 29 & 57 \\
move\_pillbottle\_pad & 26 & 39 & 68 & 60 & 65 & 67 & 67 & 70 & 81 & 13 & 38 \\
move\_playingcard\_away & 48 & 55 & 64 & 65 & 65 & 73 & 73 & 74 & 82 & 30 & 44 \\[1.5pt]
move\_stapler\_pad & 28 & 22 & 34 & 56 & 53 & 48 & 50 & 53 & 60 & 7 & 25 \\
open\_laptop & 38 & 40 & 40 & 69 & 64 & 63 & 62 & 61 & 62 & 55 & 66 \\
open\_microwave & 5 & 3 & 5 & 5 & 5 & 2 & 1 & 2 & 3 & 1 & 12 \\
pick\_diverse\_bottles & 69 & 60 & 67 & 72 & 76 & 74 & 67 & 69 & 67 & 28 & 42 \\
pick\_dual\_bottles & 81 & 74 & 83 & 89 & 91 & 89 & 85 & 84 & 76 & 41 & 45 \\[1.5pt]
place\_a2b\_left & 45 & 43 & 51 & 49 & 48 & 47 & 56 & 55 & 56 & 13 & 37 \\
place\_a2b\_right & 36 & 34 & 44 & 42 & 48 & 50 & 51 & 53 & 65 & 17 & 26 \\
place\_bread\_basket & 83 & 83 & 84 & 86 & 86 & 91 & 85 & 90 & 88 & 42 & 62 \\
place\_bread\_skillet & 57 & 63 & 71 & 67 & 73 & 73 & 75 & 77 & 71 & 20 & 52 \\
place\_burger\_fries & 88 & 92 & 83 & 81 & 81 & 81 & 76 & 84 & 84 & 35 & 62 \\[1.5pt]
place\_can\_basket & 35 & 23 & 22 & 52 & 50 & 33 & 39 & 42 & 29 & 29 & 27 \\
place\_cans\_plasticbox & 86 & 87 & 94 & 91 & 92 & 87 & 89 & 91 & 98 & 44 & 73 \\
place\_container\_plate & 70 & 82 & 85 & 90 & 94 & 84 & 92 & 94 & 94 & 70 & 71 \\
place\_dual\_shoes & 6 & 22 & 37 & 63 & 62 & 70 & 72 & 61 & 86 & 18 & 27 \\
place\_empty\_cup & 62 & 76 & 94 & 88 & 87 & 81 & 63 & 93 & 94 & 40 & 65 \\[1.5pt]
place\_fan & 44 & 50 & 51 & 63 & 62 & 57 & 54 & 55 & 69 & 22 & 43 \\
place\_mouse\_pad & 33 & 35 & 38 & 37 & 43 & 42 & 39 & 43 & 45 & 4 & 8 \\
place\_object\_basket & 37 & 45 & 62 & 70 & 76 & 76 & 74 & 67 & 77 & 14 & 45 \\
place\_object\_scale & 44 & 43 & 36 & 54 & 56 & 55 & 59 & 55 & 58 & 14 & 24 \\
place\_object\_stand & 67 & 72 & 80 & 81 & 76 & 75 & 76 & 75 & 72 & 37 & 45 \\[1.5pt]
place\_phone\_stand & 27 & 31 & 29 & 46 & 44 & 41 & 42 & 38 & 51 & 11 & 23 \\
place\_shoe & 55 & 57 & 76 & 82 & 76 & 78 & 79 & 85 & 93 & 38 & 49 \\
press\_stapler & 20 & 35 & 32 & 31 & 54 & 21 & 26 & 35 & 32 & 25 & 35 \\
put\_bottles\_dustbin & 62 & 56 & 89 & 85 & 83 & 88 & 82 & 73 & 80 & 19 & 27 \\
put\_object\_cabinet & 23 & 15 & 31 & 29 & 42 & 47 & 44 & 33 & 36 & 14 & 33 \\[1.5pt]
rotate\_qrcode & 6 & 5 & 21 & 29 & 19 & 26 & 20 & 30 & 52 & 13 & 38 \\
scan\_object & 68 & 56 & 72 & 55 & 60 & 65 & 67 & 60 & 72 & 44 & 34 \\
shake\_bottle & 92 & 92 & 94 & 89 & 90 & 86 & 86 & 89 & 88 & 76 & 81 \\
shake\_bottle\_horizontally & 87 & 92 & 94 & 86 & 90 & 88 & 83 & 89 & 92 & 80 & 84 \\
stack\_blocks\_three & 59 & 60 & 87 & 94 & 96 & 98 & 95 & 95 & 87 & 9 & 69 \\[1.5pt]
stack\_blocks\_two & 87 & 92 & 99 & 98 & 100 & 100 & 99 & 100 & 99 & 45 & 74 \\
stack\_bowls\_three & 70 & 71 & 75 & 84 & 77 & 83 & 74 & 78 & 80 & 52 & 65 \\
stack\_bowls\_two & 70 & 81 & 83 & 90 & 89 & 93 & 91 & 90 & 90 & 77 & 79 \\
stamp\_seal & 27 & 34 & 47 & 51 & 43 & 40 & 51 & 49 & 58 & 10 & 21 \\
turn\_switch & 43 & 39 & 32 & 60 & 46 & 50 & 40 & 33 & 42 & 29 & 24 \\
\midrule
\textbf{Mean (\%)} & 48.78 & 51.04 & 59.02 & 67.46 & 68.74 & 66.48 & 66.68 & 67.02 & \textbf{71.90} & 28.52 & 46.04 \\
\bottomrule
\end{tabular*}
\endgroup

%% file: arxiv/data/additional_per_task_random.tex
\begingroup\footnotesize\linespread{1.0}\selectfont
\renewcommand{\arraystretch}{0.88}
\setlength{\tabcolsep}{2.0pt}
\begin{tabular*}{\textwidth}{@{\extracolsep{\fill}}lcccccccccc>{\columncolor{ReCASTMauveBg}}cc>{\columncolor{ReCASTNavyBg}[2.5pt][2.5pt]}c@{\extracolsep{0pt}\hspace{2.5pt}}}
\toprule
 & \multicolumn{7}{c}{\textbf{OpenWAM Additional Ablations}} & \multicolumn{4}{c}{\textbf{Fast-WAM}} & \multicolumn{2}{c@{\extracolsep{0pt}\hspace{2.5pt}}}{\textbf{InternW0-$\Delta$}} \\
\cmidrule(lr){2-8}\cmidrule(lr){9-12}\cmidrule(l){13-14}
\textbf{Task} & \textbf{Mixed} & \textbf{Spatial} & \textbf{Joint} & \textbf{Beta} & $\boldsymbol{\alpha{\le}0.1}$ & $\boldsymbol{\alpha{\le}0.2}$ & $\boldsymbol{\alpha{\le}0.3}$ & \textbf{Base} & \textbf{RGB+C} & \textbf{Mix/P} & \textbf{Full} & \textbf{Base} & \textbf{+Ours} \\
\midrule
adjust\_bottle & 56 & 39 & 27 & 61 & 33 & 29 & 21 & 0 & 60 & 70 & 76 & 91 & 94 \\
beat\_block\_hammer & 82 & 74 & 88 & 85 & 74 & 76 & 82 & 0 & 38 & 48 & 38 & 75 & 65 \\
blocks\_ranking\_rgb & 88 & 89 & 91 & 88 & 81 & 80 & 92 & 0 & 58 & 82 & 80 & 57 & 87 \\
blocks\_ranking\_size & 47 & 48 & 47 & 46 & 43 & 36 & 37 & 0 & 18 & 20 & 12 & 37 & 68 \\
click\_alarmclock & 83 & 90 & 93 & 91 & 87 & 68 & 80 & 34 & 74 & 50 & 64 & 88 & 97 \\[1.5pt]
click\_bell & 97 & 99 & 96 & 98 & 96 & 99 & 98 & 24 & 68 & 70 & 80 & 99 & 100 \\
dump\_bin\_bigbin & 82 & 92 & 87 & 87 & 86 & 85 & 90 & 0 & 72 & 76 & 70 & 95 & 84 \\
grab\_roller & 82 & 93 & 87 & 90 & 81 & 89 & 92 & 0 & 82 & 100 & 96 & 81 & 96 \\
handover\_block & 71 & 85 & 84 & 88 & 77 & 77 & 88 & 0 & 50 & 48 & 70 & 57 & 74 \\
handover\_mic & 61 & 52 & 60 & 70 & 40 & 52 & 45 & 0 & 68 & 64 & 86 & 44 & 60 \\[1.5pt]
hanging\_mug & 22 & 35 & 32 & 34 & 35 & 41 & 36 & 0 & 14 & 22 & 30 & 32 & 50 \\
lift\_pot & 82 & 88 & 85 & 93 & 79 & 74 & 86 & 0 & 22 & 14 & 28 & 86 & 88 \\
move\_can\_pot & 64 & 78 & 72 & 83 & 59 & 59 & 79 & 0 & 18 & 36 & 56 & 54 & 74 \\
move\_pillbottle\_pad & 79 & 75 & 77 & 78 & 58 & 65 & 79 & 2 & 26 & 60 & 66 & 65 & 70 \\
move\_playingcard\_away & 81 & 71 & 76 & 76 & 70 & 75 & 75 & 0 & 48 & 72 & 74 & 90 & 95 \\[1.5pt]
move\_stapler\_pad & 47 & 58 & 59 & 46 & 49 & 40 & 54 & 0 & 4 & 12 & 22 & 34 & 51 \\
open\_laptop & 66 & 56 & 63 & 52 & 53 & 62 & 60 & 8 & 30 & 54 & 68 & 89 & 93 \\
open\_microwave & 4 & 1 & 0 & 1 & 4 & 1 & 2 & 0 & 0 & 4 & 2 & 16 & 34 \\
pick\_diverse\_bottles & 65 & 69 & 77 & 66 & 73 & 68 & 65 & 2 & 52 & 40 & 50 & 74 & 77 \\
pick\_dual\_bottles & 75 & 76 & 86 & 77 & 78 & 62 & 65 & 4 & 46 & 42 & 44 & 81 & 88 \\[1.5pt]
place\_a2b\_left & 53 & 52 & 47 & 55 & 45 & 44 & 46 & 0 & 24 & 32 & 54 & 72 & 78 \\
place\_a2b\_right & 54 & 51 & 53 & 62 & 45 & 44 & 46 & 0 & 14 & 26 & 32 & 70 & 83 \\
place\_bread\_basket & 87 & 87 & 91 & 91 & 83 & 88 & 91 & 0 & 50 & 62 & 66 & 85 & 89 \\
place\_bread\_skillet & 78 & 78 & 75 & 77 & 69 & 73 & 74 & 0 & 40 & 44 & 62 & 88 & 85 \\
place\_burger\_fries & 82 & 77 & 83 & 76 & 80 & 87 & 81 & 0 & 50 & 78 & 76 & 99 & 97 \\[1.5pt]
place\_can\_basket & 37 & 44 & 38 & 40 & 26 & 40 & 39 & 0 & 0 & 14 & 4 & 59 & 66 \\
place\_cans\_plasticbox & 89 & 89 & 94 & 89 & 98 & 89 & 90 & 2 & 52 & 70 & 74 & 94 & 88 \\
place\_container\_plate & 88 & 95 & 90 & 92 & 88 & 81 & 81 & 12 & 80 & 80 & 84 & 80 & 95 \\
place\_dual\_shoes & 66 & 82 & 83 & 84 & 68 & 76 & 72 & 0 & 36 & 42 & 54 & 32 & 69 \\
place\_empty\_cup & 93 & 94 & 96 & 88 & 94 & 92 & 91 & 6 & 64 & 84 & 76 & 78 & 94 \\[1.5pt]
place\_fan & 80 & 74 & 71 & 72 & 73 & 67 & 76 & 0 & 24 & 48 & 60 & 74 & 81 \\
place\_mouse\_pad & 38 & 43 & 39 & 45 & 32 & 23 & 21 & 0 & 2 & 12 & 18 & 76 & 72 \\
place\_object\_basket & 63 & 67 & 77 & 74 & 69 & 57 & 66 & 0 & 46 & 58 & 66 & 68 & 79 \\
place\_object\_scale & 57 & 54 & 57 & 68 & 49 & 48 & 46 & 0 & 20 & 26 & 38 & 89 & 91 \\
place\_object\_stand & 72 & 68 & 78 & 72 & 80 & 56 & 64 & 2 & 40 & 44 & 52 & 90 & 91 \\[1.5pt]
place\_phone\_stand & 41 & 49 & 48 & 44 & 37 & 32 & 37 & 0 & 32 & 48 & 56 & 74 & 88 \\
place\_shoe & 83 & 90 & 89 & 92 & 92 & 84 & 90 & 2 & 52 & 64 & 66 & 76 & 77 \\
press\_stapler & 32 & 18 & 27 & 21 & 31 & 16 & 26 & 18 & 34 & 30 & 48 & 92 & 92 \\
put\_bottles\_dustbin & 78 & 79 & 79 & 77 & 88 & 75 & 78 & 0 & 24 & 36 & 42 & 76 & 91 \\
put\_object\_cabinet & 32 & 38 & 36 & 28 & 39 & 36 & 37 & 0 & 20 & 30 & 36 & 25 & 38 \\[1.5pt]
rotate\_qrcode & 49 & 36 & 60 & 49 & 20 & 46 & 31 & 2 & 2 & 26 & 26 & 34 & 60 \\
scan\_object & 44 & 59 & 71 & 74 & 70 & 58 & 33 & 0 & 30 & 32 & 28 & 81 & 79 \\
shake\_bottle & 93 & 92 & 87 & 92 & 94 & 92 & 83 & 38 & 78 & 92 & 90 & 100 & 100 \\
shake\_bottle\_horizontally & 93 & 90 & 89 & 93 & 94 & 92 & 81 & 44 & 78 & 88 & 92 & 99 & 99 \\
stack\_blocks\_three & 93 & 92 & 91 & 90 & 90 & 72 & 87 & 0 & 46 & 66 & 72 & 86 & 98 \\[1.5pt]
stack\_blocks\_two & 99 & 99 & 99 & 99 & 99 & 98 & 100 & 0 & 64 & 76 & 74 & 95 & 100 \\
stack\_bowls\_three & 70 & 80 & 75 & 68 & 81 & 85 & 81 & 2 & 62 & 74 & 64 & 71 & 84 \\
stack\_bowls\_two & 94 & 91 & 94 & 91 & 85 & 85 & 90 & 2 & 84 & 94 & 92 & 72 & 92 \\
stamp\_seal & 47 & 52 & 49 & 53 & 55 & 38 & 49 & 0 & 14 & 12 & 26 & 74 & 74 \\
turn\_switch & 43 & 56 & 38 & 41 & 56 & 44 & 31 & 6 & 22 & 24 & 24 & 71 & 69 \\
\midrule
\textbf{Mean (\%)} & 67.24 & 68.88 & 69.82 & \textbf{70.14} & 65.72 & 63.12 & 64.88 & 4.20 & 40.64 & 49.92 & \textbf{55.28} & 72.50 & \textbf{80.88} \\
\bottomrule
\end{tabular*}
\endgroup